\documentclass[conference]{IEEEtran}
\usepackage[T1]{fontenc}
\usepackage{times}
\usepackage[numbers,sort&compress]{natbib}
\usepackage{amsmath,amssymb}
\usepackage{graphicx}
\usepackage{booktabs,tabularx,array}
\usepackage[table]{xcolor}
\usepackage[bookmarks=true,hidelinks]{hyperref}
\usepackage{etoc}
\usepackage{xcolor}
\definecolor{runpei-orange}{HTML}{F35F27}

\hypersetup{
  pdftitle={Playing to Their Strengths: Matching Task Objectives to Humanoid Motion-Tracker Capabilities},
  pdfauthor={Xialin He, Runpei Dong, Wentao Ni, Saurabh Gupta, Ruihan Yang, C. Karen Liu},
  pdfsubject={Humanoid control and hierarchical reinforcement learning},
  pdfkeywords={humanoid, motion tracking, policy composition, task objectives}
}
\newcommand{\w}{\mathbf{w}}
\newcommand{\leadpara}[1]{\par\noindent\textbf{#1.}\enspace}
\newcolumntype{Y}{>{\centering\arraybackslash}X}
\newcolumntype{L}{>{\raggedright\arraybackslash}X}
\newcolumntype{N}{>{\raggedleft\arraybackslash}X}
\definecolor{tablerefbg}{HTML}{E6EFF8}
\newcommand{\comparisonstyle}{%
  \small
  \setlength{\tabcolsep}{3.5pt}%
  \renewcommand{\arraystretch}{1.06}}
\newcommand{\tablepanel}[2]{%
  \multicolumn{#1}{l}{\footnotesize\textbf{#2}}\\[2pt]}
\newcommand{\tablegroup}[2]{%
  \multicolumn{#1}{@{}l@{}}{\footnotesize\textbf{#2}}\\[2pt]}
\newcommand{\referencerow}{\rowcolor{tablerefbg}}
\newcommand{\sig}{\makebox[0.36em][l]{\kern-0.1em$^{*}$}}
\newcommand{\nosig}{\makebox[0.36em][l]{}}

\newcommand{\repeatedcell}[1]{\textcolor{black!50}{#1}}
\newcommand{\origobj}[1]{{\itshape #1}}

\makeatletter
\let\originalmakecaption\@makecaption
\long\def\@makecaption#1#2{%
  \ifx\@captype\@IEEEtablestring
    \begingroup\footnotesize\raggedright
    \textbf{Table~\thetable.}\enspace#2\par\endgroup
    \vskip 6pt
  \else
    \@IEEEfigurecaptionsepspace
    \setbox\@tempboxa\hbox{\normalfont\footnotesize\textbf{#1.}\enspace #2}%
    \ifdim\wd\@tempboxa>\hsize
      \setbox\@tempboxa\hbox{\normalfont\footnotesize\textbf{#1.}\enspace}%
      \parbox[t]{\hsize}{\normalfont\footnotesize\noindent\unhbox\@tempboxa#2}%
    \else
      \hbox to\hsize{\normalfont\footnotesize\hfil\box\@tempboxa\hfil}%
    \fi
  \fi}
\newcommand{\inlinefigurecaption}[2]{%
  \begingroup\def\@captype{figure}\caption{#1}\label{#2}\endgroup}
\makeatother
\IEEEoverridecommandlockouts
\IEEEaftertitletext{\begin{minipage}{\textwidth}
\centering
\includegraphics[width=0.98\linewidth]{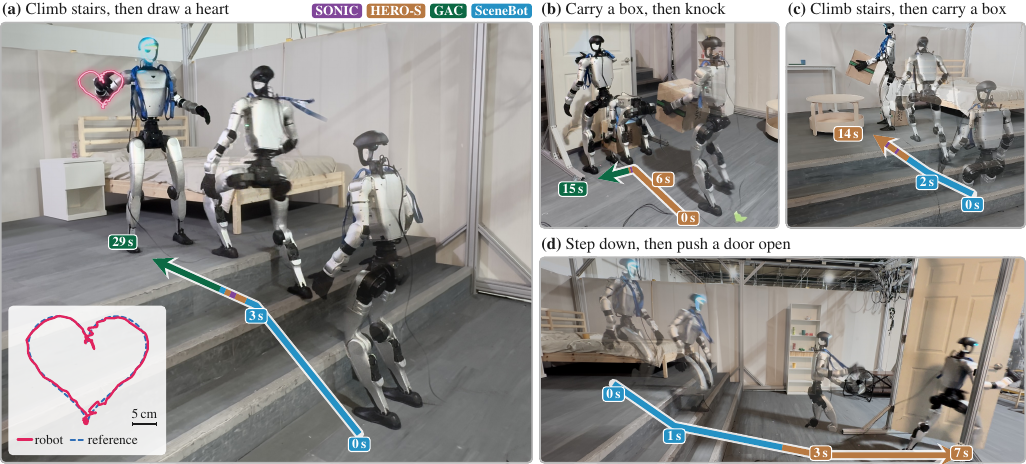}
\inlinefigurecaption{Temporal composites of four long-horizon motions tracked online on the G1 under MATCHA, which hands control among frozen trackers as the motion changes; path and tag colors mark the tracker in control. MATCHA calls on the capability each moment needs: in (a), precise foot placement to climb stairs, then accurate wrist tracking to draw a heart, traced by a virtual pen tip;
(b)~carry a box, then knock; (c)~climb stairs, then carry a box; (d)~step
down, then push a door open.}{fig:teaser}
\end{minipage}
\vspace{1em}}
\newif\ifincludeappendix
\includeappendixtrue

\begin{document}
\etocdepthtag.toc{mainmatter}
\title{Playing to Their Strengths:\\ Matching Task Objectives to Humanoid\\ Motion-Tracker Capabilities}
 \author{\authorblockN{Xialin He\textsuperscript{1,2}\qquad Runpei Dong\textsuperscript{1,2}\qquad Wentao Ni\textsuperscript{3}\\
Saurabh Gupta\textsuperscript{2\dag}\qquad Ruihan Yang\textsuperscript{1\dag}\qquad C. Karen Liu\textsuperscript{1,4\dag}\vspace{0.05in}}
\authorblockA{\textsuperscript{1}Amazon FAR (Frontier AI \& Robotics)\\
\textsuperscript{2}UIUC\qquad
\textsuperscript{3}UCSD\qquad
\textsuperscript{4}Stanford University\qquad
\textsuperscript{\dag}Co-advising}}
\maketitle
\pagestyle{plain}
\begin{abstract}
Long-horizon humanoid tasks need diverse capabilities, such as
accurate wrist tracking for manipulation, whole-body interaction to carry
large objects, and precise foot placement on stairs. Many pretrained motion
trackers exist, but each excels at only some. We introduce MATCHA, a
scheduler that takes the best of existing trackers to finish a task as the
user wants. A user or an LLM agent states what matters as weights over
four objectives (world-frame body position, posture, wrist pose, box
position and tilt), without naming a tracker. Because handovers between trackers
succeed only from suitable states and disturbances can leave the robot
behind its reference, MATCHA learns to pick, from the robot's state, which
frozen tracker to run and where in the reference to start, rewinding it
when the robot lags. On long tasks from clips unused in MATCHA's training,
it completes 84.1\% in IsaacSim and 68.5\% in MuJoCo, 37.6 and 27.7
points above the strongest single tracker, and exceeds three adapted
scheduling methods and a hand-written switch told where each activity
begins. An LLM agent completes more tasks by stating weights than by
picking trackers. On tabletop hand motion in simulation and on a
real Unitree~G1, the weights steer tracker selection and trade wrist
against world-frame accuracy. Rewinding raises completion under strong
backward pushes for all six training seeds. On the real G1, MATCHA
completes 28 of 30 online runs, against 14 for the hand-written switch.
Project page: \href{https://matcha-humanoid.github.io/}{\textcolor{blue}{here}}.
\end{abstract}

\section{Introduction}
\label{sec:introduction}
\begin{figure*}[t]
\centering
\includegraphics[width=\linewidth]{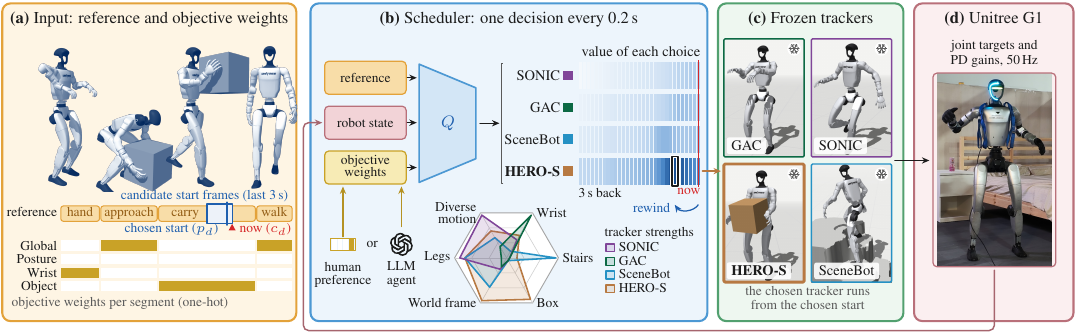}
\caption{System overview. (a)~Input: reference motion with one-hot weights over
the four objectives per segment; the shaded box marks the candidate start
frames that (b) scores. (b)~Every 0.2\,s,
MATCHA feeds the reference, robot state, and objective weights (from human preference or
an LLM agent) to a Q-network, which scores all 124 tracker/start-frame pairs, including
rewinds up to 3\,s; the best pair runs until the next decision,
and an earlier start frame rewinds the reference. The hexagon sketches each
tracker's strengths. (c)~The chosen tracker sends
joint targets and PD gains to (d)~the G1.}
\label{fig:overview}
\end{figure*}

How can a humanoid carry out long-horizon tasks, such as
tidying a home or moving goods through a building? Such tasks need
different capabilities at different moments: precise foot placement on
terrain such as stairs, whole-body contact to move large objects, accurate
wrist tracking to manipulate small ones, and faithful posture for
expressive motion such as gestures or dance. At any point, one fall or one
dropped object fails the whole task.

Many pretrained controllers exist, each with its own specialty. Learned
whole-body controllers can now imitate reference motion~\citep{peng2018deepmimic}, follow kinematic poses for
teleoperation~\citep{he2024omnih2o}, get up after
falls~\citep{he2025humanup}, track contact
commands~\citep{li2026contactmimic}, and combine locomotion with
manipulation~\citep{he2026ultra}, each excelling at what its data,
training objective, and command interface emphasize. We study a library
of motion trackers: pretrained controllers that turn a reference motion
into joint targets.
SONIC~\citep{luo2026sonic} tracks diverse whole-body motion such as dance
but drifts in the world frame; \mbox{HERO-S}~\citep{anon2026simon} tracks
accurately in the world frame and handles whole-body object interaction but
rarely climbs stairs; GAC~\citep{seo2026resgac} places the wrists precisely
(Sec.~\ref{sec:weight_results}) but does not follow the reference leg
motion; and SceneBot~\citep{chen2026scenebot} climbs stairs but fails at
object interaction. None of them reliably completes such a task alone
(Tables~\ref{tab:ho_single} and~\ref{tab:activity_capability}). Retraining a
tracker for every new long-horizon task is costly and can erode other
skills~\citep{ji2026exbody2,li2026telegate}; composing existing trackers,
by passing control among them, is simpler (Fig.~\ref{fig:teaser}).

But how should trackers be composed? A long task is given as a reference
motion that chains segments, each covering one activity such as walking, stairs, box
carrying, dance, or tabletop hand motion. The obvious answer is a
privileged hand-written switch (hard switch), which is told every
segment's activity and boundaries and, at each boundary, hands control to
a fixed tracker for the next activity. Even this switch completes more long tasks
than the strongest single tracker (Sec.~\ref{sec:composition}), but it
faces two difficulties.
First, a handover from one tracker to another succeeds only if the
incoming tracker can continue from the motion it inherits, so the choice
must depend on the robot's state. Even within one activity, the best
tracker can depend on what the user cares about: precise wrist motion and
whole-body posture can favor different trackers.

Second, the robot can fall out of step with the reference: after a push or
a slip, the reference keeps advancing in time while the robot is still at
an earlier pose and position, so any tracker, even a suitable one, must
chase a target that is too far ahead and can thus fail. Restarting from an
earlier point of the reference motion can bring the commanded motion back
within reach.

We introduce MATCHA (\textbf{MA}tching \textbf{T}ask Objectives to the \textbf{C}apabilities of \textbf{H}umanoid Motion Tr\textbf{A}ckers), a scheduler that takes the best of existing trackers
to finish a task as the user wants. For each segment, a user or an LLM
agent states how much each of four tracking objectives matters, without
naming a tracker: world-frame positions of the pelvis, feet, and wrists
(Global), joint posture (Posture), wrist pose (Wrist), and box position
and tilt (Object). These objective weights are nonnegative and sum to
one. Unless noted, our experiments give each segment one-hot weights,
all on its activity's objective (Fig.~\ref{fig:overview}a).
At 5\,Hz, MATCHA uses the weights and the robot's state to choose
which frozen tracker runs and its start frame, the time step of the
reference motion from which that tracker begins (Fig.~\ref{fig:overview}).
Keeping the current tracker continues execution, and choosing another
hands control over to it; an earlier start frame, up to 3\,s back, rewinds
the reference, not the robot, so that a lagging robot can catch up.

MATCHA learns from branched rollouts, which restart from a saved
simulator state and keep the tracker, hand over, or rewind; their
outcomes show which choices still complete the task and, among those,
which best track the weighted objectives. Although MATCHA
trains only in IsaacSim on two-segment references from training clips,
it runs unchanged on chains of up to eight segments in IsaacSim and
MuJoCo and online on a real Unitree~G1, including on motion-capture
recordings of whole tasks (Fig.~\ref{fig:teaser}b--d).

Our main test uses long tasks of five or six segments chained from
held-out clips, motion clips never used to train MATCHA. A task counts as
completed if the robot passes each segment's check, such as placing the
box or arriving at the goal, and reaches the end of the reference without
a fall, box drop, stall, or timeout.
Learning which tracker to run, when to hand over, and where to start
improves completion over the hard switch, which never rewinds
(Sec.~\ref{sec:hard_switch}): MATCHA completes 84.1\% of these
tasks in IsaacSim, against 46.5\% for the strongest single tracker and
67.3\% for the hard switch, with the same ordering in MuJoCo
(Tables~\ref{tab:ho_single} and~\ref{tab:ho_baselines}). In both
tables, the Box and Stairs columns cover chains that include box carrying
or stairs, and the Handover column covers episodes with one designated
handover each.

\begin{table*}[t]
\centering
\caption{Whole-task completion of each tracker alone on new chains of held-out clips (\%, $\uparrow$).}
\label{tab:ho_single}
\comparisonstyle
\setlength{\tabcolsep}{3pt}
\begin{tabularx}{\textwidth}{p{1.62in}*{4}{N}p{0pt}*{4}{N}}
\toprule
\textbf{Method / Task set} &
\multicolumn{4}{c}{\textbf{IsaacSim}} & &
\multicolumn{4}{c}{\textbf{MuJoCo}} \\
\cmidrule(lr){2-5}\cmidrule(l){7-10}
& \footnotesize Long & \footnotesize Handover & \footnotesize Box & \footnotesize Stairs & &
\footnotesize Long & \footnotesize Handover & \footnotesize Box & \footnotesize Stairs \\
\midrule
SONIC only & 8.3\,{\footnotesize\textpm0.1} & 16.0\,{\footnotesize\textpm0.1} & 0.1\,{\footnotesize\textpm0.1} & 0.0\,{\footnotesize\textpm0.0} &  & 7.2\,{\footnotesize\textpm0.2} & 17.1\,{\footnotesize\textpm0.1} & 0.1\,{\footnotesize\textpm0.1} & 0.0\,{\footnotesize\textpm0.0} \\
HERO-S only & 21.9\,{\footnotesize\textpm0.1} & 32.5\,{\footnotesize\textpm0.7} & 64.0\,{\footnotesize\textpm0.4} & 5.0\,{\footnotesize\textpm0.9} &  & 21.7\,{\footnotesize\textpm0.6} & 33.6\,{\footnotesize\textpm0.3} & 50.1\,{\footnotesize\textpm0.8} & 3.3\,{\footnotesize\textpm0.3} \\
GAC only & 2.9\,{\footnotesize\textpm0.4} & 10.7\,{\footnotesize\textpm1.0} & 0.0\,{\footnotesize\textpm0.0} & 0.0\,{\footnotesize\textpm0.0} &  & 3.4\,{\footnotesize\textpm0.4} & 8.5\,{\footnotesize\textpm0.7} & 0.0\,{\footnotesize\textpm0.0} & 0.0\,{\footnotesize\textpm0.0} \\
SceneBot only & 46.5\,{\footnotesize\textpm0.8} & 66.5\,{\footnotesize\textpm1.1} & 0.0\,{\footnotesize\textpm0.0} & 39.0\,{\footnotesize\textpm2.4} &  & 40.8\,{\footnotesize\textpm0.5} & 63.2\,{\footnotesize\textpm1.0} & 0.0\,{\footnotesize\textpm0.0} & 45.2\,{\footnotesize\textpm1.3} \\
\addlinespace[2pt]
\referencerow
MATCHA & \textbf{84.1}\,{\footnotesize\textpm0.4} & \textbf{87.7}\,{\footnotesize\textpm0.8} & \textbf{92.0}\,{\footnotesize\textpm0.9} & \textbf{84.5}\,{\footnotesize\textpm0.6} &  & \textbf{68.5}\,{\footnotesize\textpm0.8} & \textbf{77.7}\,{\footnotesize\textpm0.3} & \textbf{66.7}\,{\footnotesize\textpm0.6} & \textbf{76.5}\,{\footnotesize\textpm1.8} \\
\bottomrule
\end{tabularx}
\par\vspace{4pt}
\parbox{\textwidth}{\footnotesize
No chain appears in any test set of Table~\ref{tab:nopush}; no pushes. One-hot weights per segment. On long tasks, MATCHA clearly beats every single tracker in both simulators (Appendix~\ref{app:selection}). Shading marks MATCHA; bold marks each column's best value. Means $\pm$ sample standard deviations over three evaluation seeds. Table~\ref{tab:ho_full} adds random weights and the no-weight-randomization ablation.}
\end{table*}

Prior work learns to switch among frozen
controllers~\citep{baek2026bat,li2026telegate}, to schedule short pieces
of reference motion for a single controller~\citep{liu2017scheduler}, or
to select policies using objective weights~\citep{barreto2017successor}.
MATCHA combines the three: one decision, conditioned on the objective
weights and the robot's state, picks both the tracker and its start frame.

Our contributions are as follows.
\begin{itemize}
\item We introduce MATCHA, which learns from branched rollouts which
  frozen tracker to run and when to rewind, conditioned on objective
  weights.
\item We show that, in two simulators, MATCHA completes more long tasks
  from held-out clips than any single tracker, the hard switch, and three
  adapted scheduling methods~\citep{baek2026bat,liu2017scheduler,barreto2017successor},
  and that rewinding improves completion after strong backward pushes.
\item We show that, in simulated tabletop hand motion, objective
  weights steer tracker selection and trade wrist against world-frame
  accuracy, and that an LLM agent completes more tasks by stating weights
  than by picking trackers.
\item We run MATCHA online on the real G1: it completes 28 of 30 runs over
  ten references, against 14 for the hard switch, and, as in
  simulation, the weights steer tracker selection and trade wrist against
  world-frame accuracy.
\end{itemize}

\section{Related Work}
\label{sec:related}

\subsection{Whole-Body Motion Trackers}
Physics-based motion tracking has grown from single
clips~\citep{peng2018deepmimic} to thousands of clips in
simulation~\citep{luo2023phc} and diverse human motion on humanoid
robots~\citep{he2024omnih2o,ji2026exbody2,chen2025gmt,luo2026sonic}.
This broader coverage still involves tradeoffs: fine-tuning
ExBody2~\citep{ji2026exbody2} on a few motions improves them at the expense
of others. Specialized controllers emphasize contact-conditioned
interaction~\citep{li2026contactmimic,chen2026scenebot}, precise
end-effector poses~\citep{seo2026resgac,dong2026hero}, low-drift
teleoperation~\citep{li2025clone}, terrain traversal~\citep{lai2023tert},
walking~\citep{chen2025lcp}, getting up~\citep{he2025humanup}, or visual
manipulation~\citep{he2024legs,ze2025idp3}.

Unified controllers combine command modes, tasks, or interactions in one
network~\citep{he2025hover,tessler2024maskedmimic,he2026ultra,liao2026beyondmimic,li2026bfmzero,xu2026interprior},
although distilling experts can degrade dynamic
motions~\citep{li2026telegate}. MATCHA preserves independently trained
trackers and learns how to compose them through their existing command
interfaces.

\subsection{Composing Trackers and Adapting Reference Time}
Controller composition depends on the states from which each controller
can succeed. Options specify initiation sets~\citep{sutton1999options},
sequential composition uses domains of
attraction~\citep{burridge1999sequential}, and composable character
controllers learn preconditions~\citep{faloutsos2001composable}. Character
controllers also blend trajectory trackers by
state~\citep{muico2011composite}, match database
frames~\citep{holden2020lmm}, and combine primitives
multiplicatively~\citep{peng2019mcp}.

On robots, ANYmal Parkour~\citep{hoeller2024parkour} selects quadruped
skills while accounting for their capabilities. Humanoid systems switch
whole-body controllers~\citep{baek2026bat}, gate expert
trackers~\citep{li2026telegate}, blend skills~\citep{kuang2025skillblender},
search a skill graph~\citep{lau2026switch}, or chain meta-skills through
contact flow~\citep{yu2026omnicontact}. Humanoid
Hanoi~\citep{kim2026hanoi} identifies handovers as a substantial source of
composition loss for non-shared controllers. Transition policies address
this problem by steering toward states accepted by the next
skill~\citep{lee2019transition}.

Reference adaptation addresses a related timing problem. Movement
primitives pause their phase under perturbation~\citep{ijspeert2002attractor};
Liu and Hodgins~\citep{liu2017scheduler} schedule control fragments out of
sequence; AdaMimic~\citep{huang2025adamimic} adjusts tracking speed; and
Heracles~\citep{tao2026heracles} synthesizes recovery references. Like
DeepMimic's composite policy~\citep{peng2018deepmimic} and the
Liu--Hodgins scheduler, MATCHA selects actions by learned value. Its
actions jointly specify a heterogeneous frozen tracker and its reference
start frame, allowing one decision to adjust both controller choice and
reference timing.

\subsection{Task-Level Commands and Objectives}
Hierarchical vision-language-action models pass latent goals or subtasks
from a slow vision-language model to a fast
policy~\citep{nvidia2025gr00t,figure2025helix,shi2025hirobot,black2025pi05},
including whole-body controllers on
humanoids~\citep{xue2025leverb,figure2026helix02}. Skill-based planners
also account for executability: SayCan~\citep{ahn2022saycan} combines
language scores with learned skill values;
HomeBody~\citep{huh2026homebody} reports skill failures to the planner;
Being-0~\citep{yuan2025being0} grounds plans through a vision-language
connector; and REA~\citep{zhou2026rea} routes among policies using success
measured ahead of time.

An alternative interface specifies objectives. LLMs can write reward
parameters~\citep{yu2023l2r}, Promptable
Behaviors~\citep{hwang2024promptable} infers objective weights from
preferences, and AMOR~\citep{alegre2025amor} sets a tracker's reward
weights. Successor features with generalized policy
improvement~\citep{barreto2017successor} and weight-conditioned
Q-learning~\citep{abels2019dynamic,yang2019envelope} evaluate behaviors
under such weights. In MATCHA, the weights condition the choice of tracker
and start frame while the trackers remain frozen. This lets a user specify tracking priorities
without choosing a controller or its reference start frame.

\section{Matching Task Objectives to Tracker Capabilities}
\label{sec:method}

\subsection{Inputs, Outputs, and Objective Weights}
\label{sec:library}
Every 0.2\,s, MATCHA maps a reference motion, the robot's state, and
objective weights to an action: which tracker in a frozen library $\Pi$
runs, and from which reference frame it starts (Fig.~\ref{fig:overview}).
The chosen tracker runs from that frame until the next decision; an earlier
start rewinds the reference so that a lagging robot can resume. MATCHA
scores these choices with learned action values. Training prioritizes task
completion while rewarding the tracking objectives specified by the
weights.

The reference is a 50\,Hz sequence
$\{(\mathbf{q}^{*}_c,\mathbf{g}^{*}_c)\}_{c\geq0}$ of the 29 G1 joint
angles $\mathbf{q}^{*}_c\in\mathbb{R}^{29}$ and the world-frame pelvis pose
$\mathbf{g}^{*}_c\in SE(3)$, plus the box pose in box tasks; each time step
$c$ is a reference frame (not a coordinate frame). The reference chains
segments, each covering a single activity such as walking, an approach
to a box, box carrying, stairs, dance, or tabletop hand motion.

\begin{table}[t]
\centering
\caption{Completion (\%) and step score per activity on the held-out
collections. Single trackers run the whole reference; MATCHA uses one-hot
weights. Completion: segment pass rate (Box: held-out Box episodes). Step
score: the term of $\mathbf{T}$ (Sec.~\ref{sec:reward}) for the activity's
one-hot objective (Walk, Stairs: Global; Dance: Posture; Tabletop: Wrist;
Box: Object), with positions in the world frame, summed over every executed
control step, including revisits after a rewind, and divided by the
activity's reference frames, so unreached frames score zero (Box:
lifted-box frames only). Shading marks
MATCHA; bold marks the best value in each column of each panel. Means
$\pm$ sample standard deviations over three evaluation seeds.}
\label{tab:activity_capability}
\footnotesize
\setlength{\tabcolsep}{3.5pt}%
\renewcommand{\arraystretch}{1.10}%
\newcommand{\pmc}[1]{\,{\scriptsize\textpm#1}}%
\begin{tabularx}{\columnwidth}{l*{5}{N}}
\toprule
\textbf{Method} & \textbf{Walk} & \textbf{Stairs} & \textbf{Dance} & \textbf{Tabletop} & \textbf{Box} \\
\midrule
\tablepanel{6}{(a) Completion (\%), IsaacSim}
SONIC & 58.2\pmc{0.1} & 0.1\pmc{0.1} & 75.3\pmc{0.1} & 57.1\pmc{0.1} & 0.1\pmc{0.1} \\
HERO-S & 66.5\pmc{0.5} & 5.7\pmc{0.0} & 69.5\pmc{0.2} & 63.7\pmc{0.2} & 64.0\pmc{0.4} \\
GAC & 45.2\pmc{0.2} & 0.0\pmc{0.0} & 51.6\pmc{0.4} & 44.2\pmc{0.3} & 0.0\pmc{0.0} \\
SceneBot & 81.2\pmc{0.5} & 59.6\pmc{0.9} & 84.6\pmc{0.2} & 80.1\pmc{0.3} & 0.0\pmc{0.0} \\
\referencerow
MATCHA & \textbf{92.8}\pmc{0.4} & \textbf{86.6}\pmc{0.7} & \textbf{92.6}\pmc{0.4} & \textbf{93.3}\pmc{0.6} & \textbf{92.0}\pmc{0.9} \\
\addlinespace[3pt]
\tablepanel{6}{(b) Completion (\%), MuJoCo}
SONIC & 58.2\pmc{0.1} & 0.2\pmc{0.1} & 75.3\pmc{0.1} & 57.2\pmc{0.0} & 0.1\pmc{0.1} \\
HERO-S & 65.1\pmc{0.4} & 5.7\pmc{0.4} & 70.1\pmc{0.1} & 63.4\pmc{0.7} & 50.1\pmc{0.8} \\
GAC & 45.9\pmc{0.6} & 0.0\pmc{0.0} & 53.0\pmc{1.2} & 44.5\pmc{0.7} & 0.0\pmc{0.0} \\
SceneBot & 78.7\pmc{0.4} & 55.9\pmc{0.7} & 81.3\pmc{0.6} & 76.8\pmc{0.1} & 0.0\pmc{0.0} \\
\referencerow
MATCHA & \textbf{86.0}\pmc{0.1} & \textbf{74.2}\pmc{0.5} & \textbf{86.2}\pmc{0.5} & \textbf{86.6}\pmc{1.4} & \textbf{66.7}\pmc{0.6} \\
\addlinespace[3pt]
\tablepanel{6}{(c) Step score $\times$100, IsaacSim}
SONIC & 22.8\pmc{0.2} & 11.1\pmc{0.0} & 37.1\pmc{0.0} & 1.6\pmc{0.1} & 1.0\pmc{0.1} \\
HERO-S & 58.1\pmc{0.4} & 23.1\pmc{0.3} & 40.1\pmc{0.1} & 29.5\pmc{0.1} & 23.1\pmc{0.4} \\
GAC & 7.3\pmc{0.0} & 5.8\pmc{0.2} & 10.8\pmc{0.1} & 15.5\pmc{0.4} & 0.8\pmc{0.0} \\
SceneBot & 51.1\pmc{0.2} & 47.6\pmc{0.1} & 31.8\pmc{0.1} & 2.7\pmc{0.0} & 1.1\pmc{0.0} \\
\referencerow
MATCHA & \textbf{79.5}\pmc{0.3} & \textbf{67.2}\pmc{0.2} & \textbf{49.1}\pmc{0.1} & \textbf{62.8}\pmc{0.4} & \textbf{31.5}\pmc{0.2} \\
\bottomrule
\end{tabularx}
\end{table}

\leadpara{Tracker library}
The library $\Pi$ holds four frozen, pretrained trackers whose command
interfaces shape what each does well. SONIC~\citep{luo2026sonic} tracks
diverse whole-body motion such as dance; we command it with joint and
root-orientation references but no root position, so it drifts in the
world frame. \mbox{HERO-S}~\citep{anon2026simon}, a SONIC-style tracker
that adds a world-frame root anchor, stays accurate in the world frame and
handles whole-body object interaction, carrying a box without object
observations, but rarely climbs stairs. GAC~\citep{seo2026resgac} tracks
wrist poses with geometric admittance control and a learned residual. We
derive GAC's wrist targets by forward kinematics and command a walking
velocity toward the reference pelvis, so GAC does not follow the reference
legs. SceneBot~\citep{chen2026scenebot} climbs stairs without perceiving
the terrain, guided by contact labels computed offline, but in our library
it completes no box task. Each tracker outputs joint-position targets,
which PD control turns into torques.
SONIC also runs, its output discarded, while another tracker is in control, so its
history stays current; the other trackers start with an empty history at
each takeover (Appendix~\ref{app:adapters}).

\leadpara{Objective weights}\phantomsection\label{sec:task_interface}%
For each segment, the weights state how much each objective matters. What
matters differs across activities: stairs need the feet and pelvis to land
in the right place, a dance needs the right posture, tabletop hand motion
needs accurate wrists, and a box must stay lifted and level. At frame $c$,
four nonnegative weights sum to one,
\begin{equation}
  \w(c)=(w_{\mathrm{G}},w_{\mathrm{P}},w_{\mathrm{W}},w_{\mathrm{O}}),
  \qquad w_k\geq 0,\quad \sum_k w_k=1,
  \label{eq:weights}
\end{equation}
and weight the world-frame positions of the pelvis, feet, and wrists
(\emph{Global}), the joint configuration (\emph{Posture}), wrist position
and orientation (\emph{Wrist}), and box position and tilt
(\emph{Object}). The weights enter only MATCHA's observation and tracking
reward. They name no tracker. Unless noted, our experiments give each segment one-hot
weights from its semantics: Global for walking, approaches to a box, and
stairs; Posture for dance; Wrist for tabletop hand motion; and Object for
box carrying (Fig.~\ref{fig:overview}a). An LLM agent can also supply
continuous weights from segment semantics (Sec.~\ref{sec:language}).

\subsection{Choosing a Tracker and a Start Frame}
\label{sec:scheduler}
\begin{table*}[t]
\centering
\caption{Whole-task completion of the comparison methods on new chains of held-out clips (\%, $\uparrow$).}
\label{tab:ho_baselines}
\comparisonstyle
\setlength{\tabcolsep}{3pt}
\begin{tabularx}{\textwidth}{p{1.62in}*{4}{N}p{0pt}*{4}{N}}
\toprule
\textbf{Method / Task set} &
\multicolumn{4}{c}{\textbf{IsaacSim}} & &
\multicolumn{4}{c}{\textbf{MuJoCo}} \\
\cmidrule(lr){2-5}\cmidrule(l){7-10}
& \footnotesize Long & \footnotesize Handover & \footnotesize Box & \footnotesize Stairs & &
\footnotesize Long & \footnotesize Handover & \footnotesize Box & \footnotesize Stairs \\
\midrule
Privileged hard switch & 67.3\,{\footnotesize\textpm1.3} & 70.0\,{\footnotesize\textpm0.6} & 78.3\,{\footnotesize\textpm1.0} & 43.8\,{\footnotesize\textpm0.5} &  & 60.9\,{\footnotesize\textpm1.1} & 69.0\,{\footnotesize\textpm0.8} & 64.4\,{\footnotesize\textpm1.3} & 56.8\,{\footnotesize\textpm1.2} \\
Privileged weight blend & 71.2\,{\footnotesize\textpm1.0} & 66.8\,{\footnotesize\textpm0.8} & 78.8\,{\footnotesize\textpm0.5} & 43.3\,{\footnotesize\textpm0.7} &  & 60.6\,{\footnotesize\textpm0.8} & 68.3\,{\footnotesize\textpm0.5} & \textbf{68.1}\,{\footnotesize\textpm0.6} & 55.6\,{\footnotesize\textpm1.1} \\
\addlinespace[2pt]
BAT~\citep{baek2026bat} + weights & 55.8\,{\footnotesize\textpm1.2} & 52.1\,{\footnotesize\textpm0.4} & 68.3\,{\footnotesize\textpm1.2} & 26.1\,{\footnotesize\textpm1.6} &  & 49.2\,{\footnotesize\textpm0.6} & 51.1\,{\footnotesize\textpm1.4} & 57.4\,{\footnotesize\textpm2.2} & 24.7\,{\footnotesize\textpm0.5} \\
SF + GPI~\citep{barreto2017successor} & 57.8\,{\footnotesize\textpm0.9} & 69.2\,{\footnotesize\textpm2.2} & 73.5\,{\footnotesize\textpm1.8} & 56.9\,{\footnotesize\textpm1.1} &  & 41.1\,{\footnotesize\textpm0.6} & 59.6\,{\footnotesize\textpm0.5} & 18.5\,{\footnotesize\textpm1.8} & 48.8\,{\footnotesize\textpm2.8} \\
Liu \& Hodgins~\citep{liu2017scheduler} & 34.7\,{\footnotesize\textpm0.2} & 56.9\,{\footnotesize\textpm1.4} & 0.0\,{\footnotesize\textpm0.0} & 33.8\,{\footnotesize\textpm1.0} &  & 30.3\,{\footnotesize\textpm1.0} & 53.6\,{\footnotesize\textpm0.6} & 0.0\,{\footnotesize\textpm0.0} & 41.5\,{\footnotesize\textpm1.3} \\
\addlinespace[2pt]
\referencerow
MATCHA & \textbf{84.1}\,{\footnotesize\textpm0.4} & \textbf{87.7}\,{\footnotesize\textpm0.8} & \textbf{92.0}\,{\footnotesize\textpm0.9} & \textbf{84.5}\,{\footnotesize\textpm0.6} &  & \textbf{68.5}\,{\footnotesize\textpm0.8} & \textbf{77.7}\,{\footnotesize\textpm0.3} & 66.7\,{\footnotesize\textpm0.6} & \textbf{76.5}\,{\footnotesize\textpm1.8} \\
\bottomrule
\end{tabularx}
\par\vspace{4pt}
\parbox{\textwidth}{\footnotesize
No chain appears in any test set of Table~\ref{tab:nopush}; no pushes. One-hot weights per segment. On long tasks, MATCHA clearly beats the privileged hard switch and weight blend, BAT + weights, and SF + GPI in both simulators (Appendix~\ref{app:selection}). Shading marks MATCHA; bold marks each column's best value. Means $\pm$ sample standard deviations over three evaluation seeds. Table~\ref{tab:ho_full} adds random weights and the no-weight-randomization ablation. Liu \& Hodgins runs SceneBot alone, the one of its four single-tracker versions with the highest long-task completion; Table~\ref{tab:nopush_full} gives all four.}
\end{table*}

MATCHA decides every ten control steps. Let $c_d$ be the current
reference frame (\emph{now} in Fig.~\ref{fig:overview}a), the frame the robot would execute next. MATCHA
chooses a tracker $\pi_d$ and a rewind $\rho_d$ in frames (up to 3\,s),
\begin{equation}
  a_d=(\pi_d,\rho_d),\qquad
  \pi_d\in\Pi,\quad
  \rho_d\in\{0,5,\ldots,150\},
  \label{eq:scheduler_action}
\end{equation}
and the tracker starts from frame
\begin{equation}
  p_d=\max(c_d-\rho_d,0),
  \label{eq:start_frame}
\end{equation}
giving $4\times31=124$ actions (Fig.~\ref{fig:overview}b). Until the
next decision, the executed frame $p_t$ advances by one per control step.
A rewind moves the reference back, not the robot: when the robot has
fallen behind, the tracker can resume from a point of the motion that
matches where the robot actually is. A handover and a rewind can happen in
the same decision. MATCHA may retain its tracker, so handover timing
emerges from successive decisions.

A Q-function learned from branched rollouts (Sec.~\ref{sec:training})
scores all 124 actions at once from MATCHA's observation $\mathbf{z}_d$,
and MATCHA runs the best one,
\begin{equation}
  a_d=\arg\max_a\,Q(\mathbf{z}_d,a),
  \label{eq:deploy}
\end{equation}
where $\mathbf{z}_d$ has 197 dimensions in four parts,
\begin{equation}
  \mathbf{z}_d=\bigl[\,\mathbf{z}^{\mathrm{ref}}_d,\ \mathbf{z}^{\mathrm{w}}_d,\
  \mathbf{z}^{\mathrm{robot}}_d,\ \mathbf{z}^{\mathrm{sched}}_d\,\bigr]:
  \label{eq:obs}
\end{equation}
the reference root relative to the robot over the next second and at each
candidate start frame; the objective weights now, 0.2, 0.5, and 1\,s
ahead, and the last different weights; the robot's recent tracking errors,
its lag behind the reference, the gravity direction, and angular velocity;
and the active tracker with its recent handovers and rewinds
(Appendix~\ref{app:observation}). It contains no joint angles or velocities, base
linear velocity, contacts, object state, terrain, time index, or segment label.
MATCHA keeps the current tracker without a rewind whenever that action
ties for the maximum in Eq.~\eqref{eq:deploy}.
No dwell time or switching threshold is imposed; handover costs enter only
through the reward (Eq.~\eqref{eq:reward}).

\subsection{Learning Tracker Capabilities from Branched Rollouts}
\label{sec:training}
We train MATCHA only in IsaacSim on two-segment units from training clips,
covering every feasible ordered pair of segment types. Short pose blends
join the segments instead of a connecting walk, and pelvis offsets sampled
from measured SONIC drift vary the handover state
(Appendix~\ref{app:collection}). Chains of up to eight
segments (Sec.~\ref{sec:protocol}) and references on the real G1
(Sec.~\ref{sec:hardware}) appear only in evaluation.

To explore actions that a greedy scheduler may miss, we use branched
rollouts. A branched rollout restarts a recorded episode from a saved
simulator state and tries another action: keep the tracker, switch,
rewind, or switch and rewind; each branch then continues as its own
episode. Branches that succeed or fail from the same state show which
actions preserve completion (Appendix~\ref{app:branched}). Some source
rollouts follow the hard switch.

\leadpara{Reward}\phantomsection\label{sec:reward}%
After control step $t$, the scores $\mathbf{T}_t\in[0,1]^4$ measure
Global, Posture, Wrist, and Object tracking against the executed frame
$p_t$, each decaying exponentially with its error
(Appendix~\ref{app:reward}). The reward is
\begin{equation}
\begin{aligned}
  r_t ={}& \nu_t\,\w(p_t)^\top\mathbf{T}_t - 0.1
           - 20\,\mathbb{I}^{\mathrm{sw}}_t
           - \mathbb{I}^{\mathrm{rw}}_t\,(2+0.02\,\Delta_t)\\
         &- 100\,\mathbb{I}^{\mathrm{tip}}_t
           - \mathbb{I}^{\mathrm{fail}}_t\,(300+U_t),
\end{aligned}
\label{eq:reward}
\end{equation}
where 0.1 is a cost per control step, $\nu_t$ marks the first visit to
frame $p_t$, and the indicators mark a handover, a rewind of $\Delta_t$
frames ($c_d-p_d$ for the decision $d$ made at step $t$), a newly tipped
box, and a failure; $U_t$ counts the reference frames left
unreached. Falls, box drops, failed segment checks, stalls, and timeouts
(the 4,000-step cap) all end the episode with the failure term and
$\nu_t=0$; completing the task ends it without a bonus.

First-visit credit prevents rewinding from earning the same tracking
reward twice. A rewind must therefore compensate for its cost by
improving subsequent progress or tracking. The return is undiscounted
($\gamma=1$), and failure both forfeits future tracking reward and costs at
least 300. This design strongly favors completion while allowing weighted
tracking and action costs to distinguish successful behaviors. MATCHA
learns these tradeoffs from returns, so its choice can change with both
the robot's state and the objective weights.

\leadpara{Learning $Q$}
Branched rollouts supply offline pretraining and fixed shares of every
online batch, alongside new rollouts of the current scheduler; the final
rounds add random pushes of 0.3--2.0\,m/s in any horizontal direction.
We implement $Q$ as the mean of two networks, $Q_1$ and $Q_2$. Both
minimize a Huber loss on clipped double-Q
targets~\citep{vanhasselt2016double,fujimoto2018td3} over up to five
decisions. Bootstrapped values are capped at 0.9 per unvisited frame, the
most such a frame can add, so revisits cannot inflate them. A
conservative penalty~\citep{kumar2020cql} limits overestimation of rarely
taken actions, and during offline pretraining only, a margin
term~\citep{hester2018dqfd} favors the first actions of successful
branches and the hard switch's handovers in successful episodes
(Appendix~\ref{app:learner}).

Objective weights are randomized during collection with a bias toward
each segment's objective and redrawn for every sampled transition. Since
weights affect neither the trackers nor the physics, redrawing changes only
a transition's weighted tracking return and weight features, so each
recorded continuation teaches MATCHA about several objective preferences
(Appendix~\ref{app:weights}).

\section{Experiments}
\label{sec:experiments}

We evaluate six aspects of MATCHA in simulation: the benefit of combining
trackers, learned handovers versus fixed assignments, ablations and the
decision period, control through objective weights, the interface to an LLM
agent, and recovery through rewinding.
Hardware experiments then test composition, objective changes, and
rewinding on a real Unitree~G1.

\subsection{Experimental Setup}
\label{sec:protocol}
\begin{table*}[t]
\centering
\caption{Whole-task completion of MATCHA ablations on new chains of held-out clips (\%, $\uparrow$).}
\label{tab:ho_ablations}
\comparisonstyle
\setlength{\tabcolsep}{3pt}
\begin{tabularx}{\textwidth}{p{1.62in}*{4}{N}p{0pt}*{4}{N}}
\toprule
\textbf{Method / Task set} &
\multicolumn{4}{c}{\textbf{IsaacSim}} & &
\multicolumn{4}{c}{\textbf{MuJoCo}} \\
\cmidrule(lr){2-5}\cmidrule(l){7-10}
& \footnotesize Long & \footnotesize Handover & \footnotesize Box & \footnotesize Stairs & &
\footnotesize Long & \footnotesize Handover & \footnotesize Box & \footnotesize Stairs \\
\midrule
No rewind & 75.4\,{\footnotesize\textpm0.6} & 83.6\,{\footnotesize\textpm1.5} & 87.5\,{\footnotesize\textpm2.1} & 76.3\,{\footnotesize\textpm0.1} &  & 58.9\,{\footnotesize\textpm0.6} & 76.0\,{\footnotesize\textpm0.1} & 65.9\,{\footnotesize\textpm0.4} & 68.5\,{\footnotesize\textpm1.4} \\
No future/lag features & 68.4\,{\footnotesize\textpm0.7} & 74.4\,{\footnotesize\textpm1.5} & 73.6\,{\footnotesize\textpm1.1} & 39.9\,{\footnotesize\textpm1.0} &  & 60.0\,{\footnotesize\textpm1.3} & 74.0\,{\footnotesize\textpm1.1} & 57.9\,{\footnotesize\textpm0.4} & 39.4\,{\footnotesize\textpm1.8} \\
No branched rollouts & 75.5\,{\footnotesize\textpm0.8} & 81.9\,{\footnotesize\textpm1.0} & 89.1\,{\footnotesize\textpm1.4} & 77.4\,{\footnotesize\textpm0.7} &  & 59.6\,{\footnotesize\textpm0.9} & 75.5\,{\footnotesize\textpm0.8} & \textbf{67.7}\,{\footnotesize\textpm1.5} & 71.6\,{\footnotesize\textpm0.7} \\
\addlinespace[2pt]
\referencerow
MATCHA & \textbf{84.1}\,{\footnotesize\textpm0.4} & \textbf{87.7}\,{\footnotesize\textpm0.8} & \textbf{92.0}\,{\footnotesize\textpm0.9} & \textbf{84.5}\,{\footnotesize\textpm0.6} &  & \textbf{68.5}\,{\footnotesize\textpm0.8} & \textbf{77.7}\,{\footnotesize\textpm0.3} & 66.7\,{\footnotesize\textpm0.6} & \textbf{76.5}\,{\footnotesize\textpm1.8} \\
\bottomrule
\end{tabularx}
\par\vspace{4pt}
\parbox{\textwidth}{\footnotesize
No chain appears in any test set of Table~\ref{tab:nopush}; no pushes. One-hot weights per segment. Shading marks MATCHA; bold marks each column's best value. Means $\pm$ sample standard deviations over three evaluation seeds. Table~\ref{tab:ho_full} adds random weights and the no-weight-randomization ablation.}
\end{table*}

We train only in IsaacSim. We test in IsaacSim and MuJoCo with the same
checkpoint, references, starts, and success criteria. Handovers take effect
immediately, without blending.
The \emph{held-out collections} use only clips from held-out sources: 184
long-task chains of five or six segments and 123 Box and 124 Stairs chains,
each from four perturbed starts, and 535 Handover episodes, each with one
designated handover (Tables~\ref{tab:ho_single}, \ref{tab:ho_baselines},
\ref{tab:ho_ablations}, and~\ref{tab:activity_capability}). The
\emph{standard collections} mix held-out clips with new combinations of training clips, including 1,140 long tasks
of four to eight segments (Appendix~\ref{app:datasets}); push evaluations
are described in Appendix~\ref{app:push}. Pairs of numbers give IsaacSim
first and MuJoCo second.

The primary metric is whole-task completion: reaching the last reference
frame after passing every segment check (stairs: pelvis-height error
within 0.2\,m; box: lifted and placed; final walk: arrival within 0.25\,m
and $20^\circ$; Appendix~\ref{app:reward}), without a fall, box drop,
stall, or timeout. Because completion does not check dance or hand
accuracy, we also compare tracking errors on segments completed under all
compared conditions (Appendix~\ref{app:metrics}).

Each single tracker runs the entire reference. The \emph{privileged hard
switch} is given the true segment types and boundaries and, at each
boundary, hands over by a hand-written capability table
(Table~\ref{tab:capability}) that assigns \mbox{HERO-S} to walking and box segments,
SceneBot to stairs, SONIC to dance, and GAC to tabletop hand motion. A
\emph{privileged weight blend} mixes the trackers' PD torques by the
objective weights that the same table routes to each. We also adapt
BAT-style switching with objective-weight input (BAT +
weights)~\citep{baek2026bat}, successor features with generalized policy
improvement (SF + GPI)~\citep{barreto2017successor}, and Liu--Hodgins-style
reference scheduling~\citep{liu2017scheduler}
(Appendix~\ref{app:external_baselines}). Learned baselines share MATCHA's
two-segment training units and 0.2\,s decision period. Except for
Liu--Hodgins-style scheduling, which shifts the reference of a single
tracker, none of the baselines rewinds. Ablations retrain MATCHA without
rewinding, branched rollouts, the future-reference and lag features, or
weight randomization (Tables~\ref{tab:ho_ablations} and~\ref{tab:ho_full});
test-time controls change one setting of the same frozen network on the
standard collections and the push sets (Tables~\ref{tab:tt_main},
\ref{tab:tt_nopush}, and~\ref{tab:tt_push}).
Each method uses one fixed checkpoint, evaluated under three shared seeds
of start perturbations and noise; a completion difference is clear when an
exact paired test gives $p<0.001$ in every seed
(Appendix~\ref{app:selection}).

\subsection{Composing Complementary Trackers}
\label{sec:composition}
\begin{figure}[t]
\centering
\includegraphics[width=\linewidth]{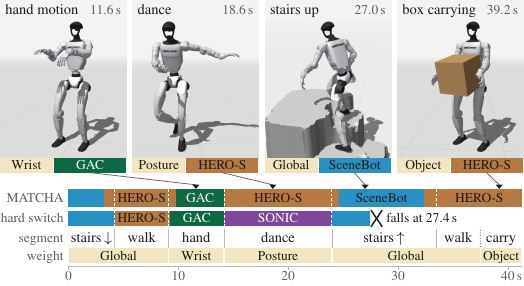}
\caption{A long task. Frames and top bar: the trackers MATCHA runs, which complete the task. Second bar: the privileged hard
switch from the same start, which falls.}
\label{fig:composition_rollout}
\end{figure}

MATCHA both climbs stairs and carries boxes, which no single tracker does
reliably: it completes most stair segments and Box episodes in both
simulators (Table~\ref{tab:activity_capability}). Each capability comes
from one tracker: on the standard collections, removing \mbox{HERO-S} at
test time drops Box completion to 0.5\% and 0.1\%, and removing SceneBot
drops Stairs completion to 2.8\% and 1.2\% (Table~\ref{tab:tt_main}).
Removing SONIC clearly lowers long-task completion only in MuJoCo. Removing
GAC does not clearly change completion, but reduces wrist accuracy, as
Sec.~\ref{sec:weight_results} shows.

Combining trackers substantially improves long-task completion on the
held-out collections. MATCHA completes 84.1\% and 68.5\% of episodes,
compared with 46.5\% and 40.8\% for the strongest single tracker,
SceneBot, and 67.3\% and 60.9\% for the privileged hard switch
(Tables~\ref{tab:ho_single} and~\ref{tab:ho_baselines}).
MATCHA completes more held-out long tasks than every baseline
in both simulators, including the privileged weight blend (71.2\% and
60.6\%) and the three adapted scheduling methods;
Fig.~\ref{fig:composition_rollout} shows an example execution.

\subsection{Learned versus Hand-Written Assignment}
\label{sec:hard_switch}
\begin{table*}[t]
\centering
\caption{Completion (\%) on the standard evaluation collections
(Table~\ref{tab:nopush}): the privileged hard switch for reference, direct
tracker selection by an LLM agent, execution of its tracker plan with
limited adjustments by MATCHA, and MATCHA under four weight sources.}
\label{tab:planner}
\comparisonstyle
\setlength{\tabcolsep}{3pt}
\begin{tabularx}{\textwidth}{>{\raggedright\arraybackslash\hangindent=0.5em}p{2.05in}*{4}{N}p{0pt}*{4}{N}}
\toprule
\textbf{Method / Task set} &
\multicolumn{4}{c}{\textbf{IsaacSim}} & &
\multicolumn{4}{c}{\textbf{MuJoCo}} \\
\cmidrule(lr){2-5}\cmidrule(l){7-10}
& \footnotesize Long & \footnotesize Handover & \footnotesize Box & \footnotesize Stairs & & \footnotesize Long & \footnotesize Handover & \footnotesize Box & \footnotesize Stairs \\
\midrule
Privileged hard switch & 58.1\,{\footnotesize\textpm0.2} & 73.4\,{\footnotesize\textpm1.2} & 69.3\,{\footnotesize\textpm0.2} & 42.5\,{\footnotesize\textpm1.3} & & 54.3\,{\footnotesize\textpm0.2} & 64.7\,{\footnotesize\textpm0.9} & 62.2\,{\footnotesize\textpm1.9} & 53.5\,{\footnotesize\textpm0.7} \\
\addlinespace[3pt]
LLM agent picks trackers & 54.1\,{\footnotesize\textpm0.2} & 66.8\,{\footnotesize\textpm0.1} & 62.8\,{\footnotesize\textpm1.7} & 39.9\,{\footnotesize\textpm1.5} & & 50.1\,{\footnotesize\textpm0.3} & 57.6\,{\footnotesize\textpm0.5} & 60.7\,{\footnotesize\textpm1.5} & 49.9\,{\footnotesize\textpm1.1} \\
LLM agent picks, MATCHA rewinds & 55.8\,{\footnotesize\textpm1.2} & 73.3\,{\footnotesize\textpm1.6} & 78.9\,{\footnotesize\textpm0.8} & 61.9\,{\footnotesize\textpm1.7} & & 48.6\,{\footnotesize\textpm0.1} & 57.4\,{\footnotesize\textpm0.6} & 63.0\,{\footnotesize\textpm1.3} & 59.7\,{\footnotesize\textpm0.9} \\
\addlinespace[3pt]
Fully random weights & 77.4\,{\footnotesize\textpm1.2} & 85.9\,{\footnotesize\textpm1.7} & 80.5\,{\footnotesize\textpm1.2} & 72.3\,{\footnotesize\textpm0.8} & & 64.2\,{\footnotesize\textpm2.7} & 81.3\,{\footnotesize\textpm1.6} & 62.7\,{\footnotesize\textpm2.2} & 67.5\,{\footnotesize\textpm0.7} \\
Uniform weights (0.25 each) & 77.3\,{\footnotesize\textpm1.0} & 86.5\,{\footnotesize\textpm0.3} & 80.8\,{\footnotesize\textpm0.5} & 72.4\,{\footnotesize\textpm0.2} & & 64.0\,{\footnotesize\textpm1.2} & 82.5\,{\footnotesize\textpm1.5} & 63.2\,{\footnotesize\textpm0.7} & 67.2\,{\footnotesize\textpm0.8} \\
Per-segment one-hot weights & 77.8\,{\footnotesize\textpm0.2} & \textbf{87.8}\,{\footnotesize\textpm0.8} & 82.6\,{\footnotesize\textpm1.7} & 73.5\,{\footnotesize\textpm1.0} & & \textbf{67.2}\,{\footnotesize\textpm0.4} & \textbf{84.6}\,{\footnotesize\textpm0.4} & \textbf{66.8}\,{\footnotesize\textpm3.3} & \textbf{69.5}\,{\footnotesize\textpm1.0} \\
\referencerow
Weights from the LLM agent & \textbf{78.4}\,{\footnotesize\textpm0.2} & 86.3\,{\footnotesize\textpm1.0} & \textbf{82.7}\,{\footnotesize\textpm0.6} & \textbf{73.8}\,{\footnotesize\textpm0.6} & & 66.5\,{\footnotesize\textpm0.8} & 84.2\,{\footnotesize\textpm0.3} & 64.8\,{\footnotesize\textpm1.6} & 67.7\,{\footnotesize\textpm0.3} \\
\bottomrule
\end{tabularx}
\par\vspace{4pt}
\parbox{\textwidth}{\footnotesize
The hard switch ignores the weights; its row repeats Table~\ref{tab:nopush}.
In the ``LLM agent picks, MATCHA rewinds'' row, MATCHA uses uniform weights, may choose either planned
tracker within 1\,s of a plan change, and may use any rewind up to 3\,s.
Shading marks the weights from the LLM agent; bold marks each column's best value. Means $\pm$ sample standard deviations over three evaluation seeds.}
\end{table*}

MATCHA's lead over the hard switch is largest on held-out Stairs chains:
it completes 84.5\% and 76.5\%, 40.7 and 19.7 points more. It leads
by 17.7 and 8.7 points on Handover episodes and by 13.7 and 2.3 points on
Box chains (Table~\ref{tab:ho_baselines}).
The advantage over a fixed assignment persists when outcomes are paired
by starting state. On the held-out long tasks, MATCHA completes on average
168 and 139 episodes per seed that the hard switch fails, while the
reverse occurs in 45 and 83 episodes, a clear difference in both
simulators (Appendix~\ref{app:selection}).

Segment information in the weights is not necessary for this advantage.
With fully random weights, MATCHA completes 85.5\% and
79.3\% of held-out Handover episodes, compared with 70.0\% and 69.0\% for
the hard switch (Table~\ref{tab:ho_full}). With uniform weights, which mark
no activity boundaries, it completes 77.3\% and 64.0\% of standard long
tasks, against 58.1\% and 54.3\% for the hard switch
(Tables~\ref{tab:planner} and~\ref{tab:nopush}). Thus, MATCHA can select
trackers without activity labels encoded in the weights.

Choosing trackers beyond a hand-written assignment helps. A test-time
tracker mask limits MATCHA to trackers that the hard switch assigns to some
frame within 1\,s of the candidate start frame; near a boundary, either
neighbor stays allowed, and MATCHA still uses the robot's state and can
rewind. With this hand-written tracker mask, standard long-task completion
falls from 77.8\% and 67.2\% to 62.9\% and 58.3\%
(Table~\ref{tab:tt_nopush}).

\subsection{Ablations and Decision Period}
\label{sec:ablations}
Retraining without branched rollouts, weight randomization, or the
future-reference and lag features lowers held-out long-task completion
(Tables~\ref{tab:ho_ablations} and~\ref{tab:ho_full}). Replacing all branched
transitions with ordinary rollouts of the same training units lowers it to 75.5\% and
59.6\%, a loss of 8.6 and 8.9 points. Without the future-reference and lag
features, it falls to 68.4\% and 60.0\%. Without weight randomization in
training, completion on held-out Handover episodes with random weights
falls from 85.5\% and 79.3\% to 58.8\% and 55.3\% (Table~\ref{tab:ho_full}).
Section~\ref{sec:rewind} reports retraining without rewinding.

Deciding every 1.0\,s instead of every 0.2\,s lowers standard long-task
completion to 65.1\% and 57.0\%, while 0.1 and 0.4\,s make no clear
difference (Tables~\ref{tab:tt_main} and~\ref{tab:tt_nopush}). Across the
22 test-time settings (five unpushed and six pushed test sets per
simulator), 1.0\,s decisions cost 4.0--15.6 points, with a clear loss in
16 of them (Appendix~\ref{app:testtime}).

\subsection{Steering MATCHA with Objective Weights}
\label{sec:weight_results}
\begin{figure}[t]
\centering
\includegraphics[width=0.92\columnwidth,trim=0 8bp 0 0,clip]{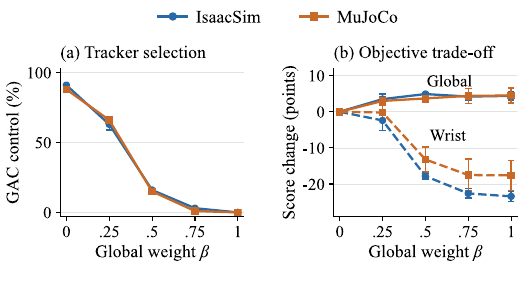}
\caption{Weights change (a)~tracker selection and (b)~objective scores
($\times$100; solid Global, dashed Wrist; change from $\beta=0$) on 40
tabletop targets (Global weight $\beta$, Wrist weight $1-\beta$).
Means $\pm$ s.d.\ over three evaluation seeds (Table~\ref{tab:weight_sweep}).}
\label{fig:weight_sweep}
\end{figure}

Objective weights steer tracker selection, and thereby the tradeoffs among
objectives. In simulation, without retraining MATCHA, we change the
weights of one target segment in each standard Handover episode (including
40 tabletop and 250 dance targets; Appendix~\ref{app:metrics}) and count
every attempt, failures included. Each objective is scored by its term of
$\mathbf{T}$ (Sec.~\ref{sec:reward}) summed over the target's
first-visited frames and divided by the segment's reference frames, so
unreached frames score zero (Eq.~\eqref{eq:intervention_score};
Appendix~\ref{app:weight_interventions}). Assigning Wrist instead of Global
to the tabletop targets raises GAC's share of their control steps from
0\% to 91\% and 88\%. The wrist score rises from 0.386 and 0.340 to 0.620
and 0.516 (Table~\ref{tab:weight_sweep}). No tabletop target fails within
its segment under any tested weight (Tables~\ref{tab:segment_failures}
and~\ref{tab:weight_sweep}). Between these extremes, with a share $\beta$ for Global and the rest for Wrist,
raising $\beta$ shifts control from GAC toward
\mbox{HERO-S}, improving Global tracking at the expense of Wrist accuracy
(Fig.~\ref{fig:weight_sweep}).

Wrist accuracy comes from GAC, whose contribution is precision rather than
completion. In the first evaluation seed, removing GAC at test time hands
99\% of the control steps of 1,718 tabletop segments per simulator to
\mbox{HERO-S}. On the 1,580 and 1,499 of these segments completed in both
runs, wrist orientation error rises from $3.2^\circ$ to $7.9^\circ$ and
from $3.4^\circ$ to $7.9^\circ$ (Appendix~\ref{app:testtime}).

The effect of weights depends on the activity. \mbox{HERO-S} executes
98--100\% of box-carrying control steps under every one-hot objective. Weights steer dance as well.
Requesting Posture instead of Global keeps 69\% and 70\% of dance control
with SONIC, against 45\% in both simulators, and lowers mean failures within the
target segment from 6.0 and 16.0 to 1.0 and 2.7 of 250 attempts
(Table~\ref{tab:weight_sweep}).

\subsection{Weights or Direct Tracker Selection by an LLM Agent}
\label{sec:language}
\begin{figure}[t]
\centering
\includegraphics[width=\linewidth]{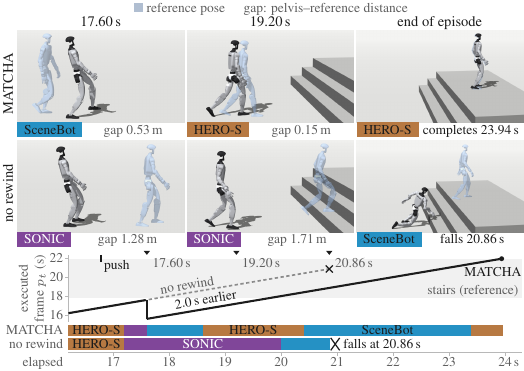}
\caption{Recovery after a backward push. From the same start and push, MATCHA hands over to SceneBot, rewinds the reference by 2.0\,s, and
completes the task; the separately trained no-rewind scheduler lags and
falls.}
\label{fig:rewind_comparison}
\end{figure}

Stating objectives through an LLM agent completes more tasks than letting
it pick trackers. The agent (\mbox{GPT-6} Astra) writes a fixed weight
schedule before execution from segment descriptions, event times, and
definitions of the four objectives; its prompt suggests objectives for
activities but gives no tracker information. A direct-selection prompt
also supplies tracker names and control-task descriptions, and that plan
runs without feedback or rewinding (Appendix~\ref{app:weight_source}).
With the agent's weights, MATCHA completes 78.4\% and 66.5\% of standard
long tasks, against 54.1\% and 50.1\% for direct selection
(Table~\ref{tab:planner}).

On long tasks, the gap persists with feedback and rewinding: when MATCHA
runs the agent's tracker plan under uniform weights, choosing either
planned tracker within 1\,s of a switch and any rewind up to 3\,s, it
completes 55.8\% and 48.6\% (Table~\ref{tab:planner}).

The agent's weights yield similar completion to random weights while
improving wrist tracking on tabletop hand motion. On MuJoCo tabletop
segments completed under all four weight sources, wrist orientation error
falls from $6.85^\circ$ with random weights to $3.41^\circ$ with the
agent's weights, close to $3.14^\circ$ with one-hot weights
(Table~\ref{tab:source_errors}). In IsaacSim's first evaluation seed,
the agent's weights assign GAC 77\% of tabletop control steps,
compared with 15\% for random weights and 84\% for one-hot weights.

\subsection{When Rewinding Helps}
\label{sec:rewind}
\begin{figure*}[t]
\centering
\includegraphics[width=\textwidth]{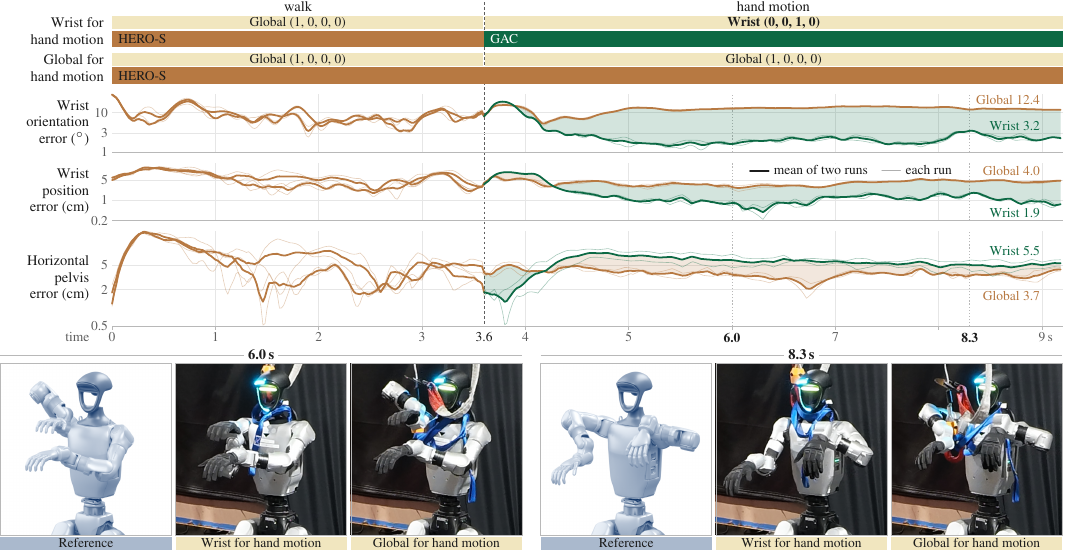}
\caption{Online G1 runs that request Global for the walk and Wrist or Global
for the hand motion. Top: requested weights over (Global, Posture, Wrist,
Object) and tracker in control. Middle: tracking errors over time on a log
scale (thick: mean of two runs per request; thin: individual runs), colored
by the tracker in control; shading marks the gap between the
two requests during the hand motion, and the numbers give their hand-motion
means. Dashed line: start of the hand motion, where requesting Wrist hands
control to GAC. Bottom: reference pose and both requests at the marked times.}
\label{fig:hardware_weights}
\end{figure*}

Even without external disturbances, retraining without rewinding lowers
held-out long-task completion from 84.1\% and 68.5\% to 75.4\% and 58.9\%
(Table~\ref{tab:ho_ablations}). Rewinding also helps against pushes,
which leave the robot behind its reference. For six training
seeds, we train one scheduler with and one without rewinding from scratch,
both without online push training (Appendix~\ref{app:push_seeds}). Under strong backward
pushes before stairs, pooled over five settings with 2.0--3.0\,m/s
impulses or mixed pose and velocity disturbances, the one with rewinding
completes more episodes for every seed in both simulators, by
$5.12\pm0.57$ points in IsaacSim and $4.17\pm0.69$ in MuJoCo on average
($\pm$ standard error across training seeds).

MATCHA's rewinds follow the pushes: 0.88 and 0.93 per episode in the
3\,s after a push, against 0.04 in both simulators in the 3\,s before. More than half of
these keep the current tracker (Table~\ref{tab:push_rewinds}), and
Fig.~\ref{fig:rewind_comparison} shows a recovery. Capping rewinds at
1\,s leaves undisturbed completion within one point but lowers completion
by 3.1--6.8 points in each of the six pushed test sets per simulator,
clearly in the two with 2.5\,m/s pushes before stairs
(Table~\ref{tab:tt_push}). On the original chains
(Appendix~\ref{app:push_sets}), with before-stairs pushes extended to
0--3.0\,m/s, the cap costs at most 0.9 points up to 1.5\,m/s but clearly
5.2--6.8 points at 2.5 and 3.0\,m/s, beyond the 0.3--2.0\,m/s training
pushes (Fig.~\ref{fig:push_sweep}). None of the
tested coarser rewind grids produces a clear completion change
(Appendix~\ref{app:testtime}).

\subsection{Online Execution on a Unitree G1}
\label{sec:hardware}
On the real G1, the MATCHA network of the simulation tables runs online,
unchanged, with LiDAR odometry~\citep{zhao2021superodometry} and forward
kinematics. We report a
repeated comparison with the hard switch, followed by demonstrations of
objective changes and rewinding. Appendix~\ref{app:hardware}
gives the settings for each group.

\leadpara{Repeated task execution}
Across ten short references, each attempted three times, MATCHA completes
28 of 30 online runs, against 14 for the hard switch
(Table~\ref{tab:hardware_runs}). It improves on seven of the ten
references and is worse on none (Table~\ref{tab:hardware_refs}). Both
methods use one-hot weights, identical starts and safety guards, and no handover smoothing; falls or
tracking/object errors above 0.5\,m fail a run. These references combine
several activities, including stairs, carrying, and tabletop hand motion.
Separate demonstrations in Fig.~\ref{fig:teaser}(a)--(c) use weights
supplied by the LLM agent.

\leadpara{Changing the requested objective}
The real G1 shows the tradeoff of Sec.~\ref{sec:weight_results} with two
one-hot requests (Fig.~\ref{fig:hardware_weights}). On a
walk--hand reference, two online runs per request use Global while walking,
so \mbox{HERO-S} walks in both. For the hand motion, requesting Wrist
instead of Global hands control to GAC. Mean wrist error falls from 4.0 to
1.9\,cm in position and from $12.4^\circ$ to $3.2^\circ$ in orientation.
In exchange, horizontal pelvis error rises from 3.7 to 5.5\,cm and
joint-angle error from 0.077 to 0.375\,rad. In a dance, requesting Wrist
instead of Posture removes SONIC from control and lowers world-frame wrist
position error from 8.35 to 5.93\,cm without raising the joint-angle error
(0.152 and 0.145\,rad under Posture and Wrist;
Appendix~\ref{app:hardware}).

\begin{table}[t]
\vspace{-0.5\baselineskip}
\centering
\begin{minipage}[c]{0.37\columnwidth}
\caption{Online runs on the Unitree G1: successful runs over ten short references, three runs each.}
\label{tab:hardware_runs}
\end{minipage}\hfill
\begin{minipage}[c]{0.61\columnwidth}
\centering
\comparisonstyle
\begin{tabular}{@{}lc@{}}
\toprule
\textbf{Method} & \textbf{Successful runs} \\
\midrule
MATCHA & 28/30 \\
Privileged hard switch & 14/30 \\
\bottomrule
\end{tabular}
\end{minipage}
\vspace{-1.0\baselineskip}
\end{table}

\leadpara{Rewinding under hold-back}
Two further online runs compare MATCHA with rewinding enabled and disabled
while a person holds the robot back for the first two seconds of a
dance-to-walk reference. Both runs disable the two distance guards
described in Appendix~\ref{app:holdback}. With rewinding, moving the
reference back by about 1.5\,s reduces the measured lag from 51.6 to
10.9\,cm.
Lag builds up again under SONIC, and the robot reaches the handover to
\mbox{HERO-S} 51.3\,cm behind and completes the task. Without rewinding,
it reaches that handover 130\,cm
behind and a tilt guard stops the run.

\par\penalty0
\begin{samepage}
\section{Limitations}
\label{sec:limitations}

MATCHA is limited by the capabilities of its tracker library. Adding a
tracker requires new branched rollouts and retraining MATCHA, and the
scope for trading tracking objectives depends on which trackers can
perform the activity. The method also assumes a supplied reference motion.

\end{samepage}

\section{Conclusion}
\label{sec:conclusion}

MATCHA composes frozen motion trackers by learning which tracker to run,
when to hand over, and where to resume the reference. Objective weights let
a user or an LLM agent state priorities without naming a tracker, while
MATCHA selects trackers in closed loop. On held-out clips in two
simulators, this joint decision completes more long tasks than individual
trackers, the privileged hard switch, and three adapted scheduling
methods. Weight interventions show how preferences change tracker
selection and tracking accuracy, and rewinding improves recovery from strong backward pushes for
each of six training seeds. On a real Unitree~G1, MATCHA completes 28 of
30 online runs across ten references, against 14 for the hard switch.
Together, these results support learning both tracker choice and
reference timing to compose complementary controllers.

\bibliographystyle{unsrtnat}
\bibliography{references}

\ifincludeappendix
  \clearpage
  \onecolumn
  \appendices
  \setcounter{table}{0}
  \setcounter{figure}{0}
  \renewcommand{\thetable}{A\arabic{table}}
  \renewcommand{\thefigure}{A\arabic{figure}}
  \renewcommand{\theHtable}{appendix.\arabic{table}}
  \renewcommand{\theHfigure}{appendix.\arabic{figure}}
  \etocdepthtag.toc{appendixmatter}
  \etocsettagdepth{mainmatter}{none}
  \etocsettagdepth{appendixmatter}{subsection}
  \etocsettocstyle{\section*{Contents of the Appendix}}{}
  \tableofcontents
\makeatletter
\let\appmethodSavedTextBottom\@textbottom
\let\appmethodSavedTextTop\@texttop
\makeatother
\raggedbottom

\section{Method and Implementation Details}
\label{app:method}

\subsection{Observation}
\label{app:observation}
In Table~\ref{tab:observation}, $c$ is the reference pointer, the next
reference frame of the active tracker, and $H$ is the largest frame index
executed so far; the revisit length
$\min(\max(H-c+1,0),300)$ counts the executed frames ahead of the pointer.
Reference positions and headings are relative to the current pelvis in
the robot's heading frame, except for the tracking offsets noted in the
table. Every input is standardized with fixed training statistics
(standard-deviation floor 0.1) and clipped to $[-5,5]$.

\begin{table}[htbp]
\centering
\caption{MATCHA's observation. Distances are in meters, angles in
radians, and temporal quantities in 50\,Hz control steps or reference
frames.}
\label{tab:observation}
\small
\begin{tabularx}{\textwidth}{@{}l r X@{}}
\toprule
Group & Size & Definition\\
\midrule
Future reference & 12 &
Root $(x,y,z,\psi)$ at $c+10,c+25,c+50$, clamped to the final frame.\\
Future weights & 12 &
The four weights at each of those three future frames.\\
Current and previous weights & 9 &
Current weights, previous different weights, and frames since the
current weights began (capped at 150).\\
Reference lag & 8 &
Nearest reference root in horizontal position within $[c-300,c+50]$,
reported as signed frame lag and arc-length lag, now and 10, 25,
and 50 steps earlier.\\
Pelvis and proprioception & 10 &
Pelvis offset from the current reference in the reference heading
frame, yaw error, base-frame gravity, and angular velocity.\\
Previous tracking errors & 14 &
Five world-frame body-position errors, two wrist-orientation errors,
pelvis horizontal, height, and orientation errors, one aggregate
root-relative error over feet and wrists, mean joint-angle error,
torso-tilt deviation, and a validity flag.\\
Active tracker & 4 &
One-hot tracker identity.\\
Progress and history & 8 &
Steps since the last handover and rewind (each capped at 250), revisit length
(capped at 300), frames available for rewinding (capped at 150), number
and total length of rewinds in the last 500 steps, stall counter
(capped at 200), and unvisited frames in the previous 150 frames.\\
Past reference & 120 &
Root $(x,y,z,\psi)$ at $\max(c-\rho,0)$ for $\rho=5,10,\ldots,150$, the
30 candidate start frames.\\
\bottomrule
\end{tabularx}
\end{table}

\subsection{Tracking Scores and Termination}
\label{app:reward}
The four scores of Eq.~\eqref{eq:reward} are, with all positions in the
world frame and $\mathcal{B}$ the pelvis, both foot contact points, and
both wrist links,
\begin{align}
T_{\mathrm{G}} &=
 \exp\!\left(-\frac{\frac{1}{5}\sum_{b\in\mathcal{B}}
 \|\mathbf{x}_{b}-\mathbf{x}^{*}_{b}\|_2}{0.3\,\mathrm{m}}\right),\\
T_{\mathrm{P}} &=
 \exp\!\left(-\frac{\frac{1}{29}\sum_{j=1}^{29}
 |q_j-q^{*}_j|}{0.2\,\mathrm{rad}}\right),\\
T_{\mathrm{W}} &=
 \frac{1}{2}\sum_{h\in\{\mathrm{L},\mathrm{R}\}}
 \exp\!\left(-\frac{e_{h,\mathrm{pos}}}{0.05\,\mathrm{m}}
             -\frac{e_{h,\mathrm{ori}}}{0.3\,\mathrm{rad}}\right),\\
T_{\mathrm{O}} &=
 \exp\!\left(-\frac{e_{\mathrm{box}}}{0.3\,\mathrm{m}}
             -\frac{\theta_{\mathrm{sym}}}{20^\circ}\right),
\end{align}
where $e_{h,\mathrm{pos}}$ and $e_{h,\mathrm{ori}}$ are the position and
orientation errors of wrist $h$, $e_{\mathrm{box}}$ is the box position
error, and the tilt proxy $\theta_{\mathrm{sym}}=\min(\theta\bmod
90^\circ,90^\circ-(\theta\bmod 90^\circ))$ uses the angle $\theta$
between the up axes of the box and the reference box; in references without a box,
$T_{\mathrm{O}}=1$. Frames skipped by
progress perturbations (jumps of the reference pointer that skip frames) in offline branched episodes are excused from the
coverage checks and the missing-frame penalty but can still earn
first-visit reward. The first tracker selection of an episode is not
charged as a handover, and a box resting stably on another face does not
count as tipped.

Every frame of every segment must be executed at least once. On stairs,
the pelvis-height error must stay within 0.20\,m at every frame, judged on
the last visit. A box-lift segment requires at least 0.15\,m of lift for
100 consecutive control steps within the reference carry window, and a
drop occurs if the reference box is lifted while the actual box stays
below 0.05\,m of lift for ten steps. A placement passes with the box
within 0.30\,m and $30^\circ$ of the specified pose or, on a different
face, still (linear speed at most 0.05\,m/s, angular speed at most
0.5\,rad/s) for 0.5\,s within a 2\,s waiting interval; the final segment
allows at most 15 extra control steps for this check. A final walking
segment requires a horizontal pelvis error of at most 0.25\,m and a yaw
error of at most $20^\circ$. A stall occurs when the largest executed
frame has not increased for 200 control steps, and a timeout occurs at the
4,000-step cap. A fall occurs if any of five torso points is less
than 0.22\,m above the terrain; if the pelvis is less than 0.185\,m above
it or less than 0.40\,m above the lowest terrain beneath the pelvis and
feet (near the box, with the pelvis above the feet, the smaller of
0.40\,m and the reference's minimum height minus 0.10\,m); if the pelvis
is more than 0.42\,m horizontally from the feet while below 0.60\,m; or
if, away from the box, the torso tilts above $60^\circ$ with the pelvis
below 0.52\,m.

\subsection{Branched Rollouts}
\label{app:branched}
Besides the long-switch set, the pretraining buffer holds twelve
branched sets with 1,135,978 transitions: the handover-matrix and dance-handover sets of Table~\ref{tab:branched} and ten that branch from states with skipped
frames, from box-first units, at stair entry and exit, around handovers
into or out of SONIC dances, and during box carrying, or have fully random
two-step children. Table~\ref{tab:training_recipe} gives the batch
composition. Each child takes its own first action, holds it, and
continues as listed in Table~\ref{tab:branched}; successful and failed
children are both kept. A segment's native tracker is the one from whose
motion library it comes. With probability 0.7, a handover-matrix source
episode receives one perturbation before the handover: a pose offset, a
push of 0.1--0.6\,m/s in any direction, a backward drag of
0.3--1.0\,m/s, a progress perturbation, or a combination.

\begin{table}[t]
\centering
\caption{Branched rollouts. Holds are in decisions (0.2\,s) or seconds,
and rewind offsets in reference frames.}
\label{tab:branched}
\small
\renewcommand{\arraystretch}{1.12}
\begin{tabularx}{\textwidth}{@{}>{\raggedright\arraybackslash}p{0.95in}
>{\raggedright\arraybackslash}X >{\raggedright\arraybackslash}X r@{}}
\toprule
Set & Source episodes and branch points & Children of each branch
point & Transitions\\
\midrule
Handover matrix &
234 units of an earlier training pool, each run once with its native
trackers, once by the privileged hard switch, and once by random
switching. Two branch points per source: one 1--25 steps after the
pre-handover perturbation time, one at a uniform time. &
2 stay; 3 switch to the other trackers without rewind; 4 take each
tracker with an offset drawn uniformly from 0--150. Hold 2--15
decisions, then the native trackers for native sources and the hard
switch otherwise. & 253,755\\
Dance handovers &
404 episodes of dance-first units, 97 with perturbed starts. Half
are run by the hard switch, a quarter by the hard switch with a delayed
handover, and a quarter by the native trackers; SONIC always dances.
808 branch points uniform within $\pm2$\,s of the handover. &
2 stay; 3 take one random action (a tracker and an offset of 0--150);
3 take two in sequence. Each action is held 2--25 decisions, then the
native trackers for native sources and the hard switch otherwise. &
208,740\\
Long switches &
1,000 episodes of the hard switch on training units, 262 with perturbed
starts. Two branch points per source at random times inside a segment. &
2 stay; 6 take a random tracker, half of them with an offset of
5--150. Hold 1--8\,s (at most to the segment end), then the hard
switch. & 610,998\\
Short switches &
1,000 episodes of training units with a dance segment of at least 5\,s or
a stair descent, run by the offline-pretrained network. Two branch points per
source inside that segment, at random times at least 1\,s from its
ends. &
1 stays; 3 switch without rewind to a random tracker other than SONIC
(other than SceneBot on a stair descent), hold it 0.2--1.0\,s or
1--3\,s, switch back, and return control to the source's network; with
probability 1/3, a branch point adds one child that switches away
twice. &
378,481\\
\bottomrule
\end{tabularx}
\end{table}

\subsection{Q-Learning and Buffer}
\label{app:learner}
Each Q-network $Q_i$ is an MLP with layers 197--256--256--124 and ReLU
hidden units; its target network $\overline Q_i$ follows it by Polyak
averaging with rate 0.005 after every gradient step. With $R_d$ the sum of
the raw control-step rewards of decision $d$, a training target spans
$m\leq5$ decisions:
\begin{align}
a^* &=
\arg\max_a \tfrac{1}{2}\bigl[Q_1(\mathbf{z}_{d+m},a)+Q_2(\mathbf{z}_{d+m},a)\bigr],
\qquad
\widehat V=\min_{i\in\{1,2\}}\overline Q_i(\mathbf{z}_{d+m},a^*),\nonumber\\
y_d &= 0.01\sum_{j=0}^{m-1}R_{d+j}
+b_d\min\!\left\{\operatorname{clip}(\widehat V,-21,13),
                   0.009N^{\mathrm{new}}_{d+m}\right\},
\label{eq:tdtarget}
\end{align}
where $b_d=0$ after a terminal, including successful completion, and
$N^{\mathrm{new}}_{d+m}$ counts all still-unvisited reference frames.
Online windows stop before the next non-greedy decision (exploration or an
action imposed by the collection schedule), whereas offline branched windows are not
truncated.

Each $Q_i$ minimizes a Huber TD loss on $y_d$ plus
$0.01\,[\log\sum_a\exp Q_i(\mathbf{z}_d,a)-Q_i(\mathbf{z}_d,a_d)]$, the
conservative penalty of CQL~\citep{kumar2020cql} with temperature 1,
where $a_d$ is the stored action. Adam optimizes the sum of both networks'
losses with learning rate $3\times10^{-4}$, weight decay $10^{-4}$, batch
size 512, and gradient-norm clipping at 10, keeping its state across
rounds. Offline pretraining adds a large-margin demonstration
term~\citep{hester2018dqfd} with margin 0.05 in the learner's scaled units
and coefficient 1 (zero in all online rounds). Its demonstrations are
4,341 stays at branch points where both staying children succeeded, capped
at half of the set; 761 recoveries where both staying children failed,
each the first action of the lowest-cost successful
child; and 4,987 handover decisions from successful source episodes of the
privileged hard switch. Stay and hard-switch demonstrations apply only to
samples that keep the original one-hot weights, recovery demonstrations
under all sampled weights.

\begin{table}[t]
\centering
\caption{Batch composition, out of 512 transitions per update. Another
scheduler: online transitions collected by a separately trained scheduler
on the training units.}
\label{tab:training_recipe}
\small
\begin{tabular}{@{}lrrrrrr@{}}
\toprule
Stage & \shortstack{Dance\\handovers} & \shortstack{Long\\switches} &
\shortstack{Short\\switches} & \shortstack{Two latest\\rounds} &
\shortstack{Another\\scheduler} & \shortstack{Whole\\buffer}\\
\midrule
Pretraining     &0 &77&0 &0  &0  &435\\
Online stage 1  &77&77&0 &179&0  &179\\
Online stage 2  &77&77&51&153&0  &154\\
Online stage 3  &77&77&51&153&77 &77\\
Online stage 4  &77&77&51&128&128&51\\
\bottomrule
\end{tabular}
\end{table}

\subsection{Training Units, Starts, and Online Collection}
\label{app:collection}
The reference pool has 524 training and 195 held-out two-segment units;
the training units cover all 37 feasible ordered pairs of seven clip types
(SONIC walking, SONIC pose or dance, \mbox{HERO-S} walking, \mbox{HERO-S} box,
GAC tabletop hand motion, SceneBot stair ascent, and SceneBot stair descent). The two
segments of a unit are joined by a 25-frame pose blend that belongs to the
later one. Source clips are assigned to training or held-out sources by
hashed actor identifier (SONIC walking and pose clips), hashed dance group
(SONIC dance clips), hashed trajectory (GAC), take (SceneBot stairs), or
motion family (\mbox{HERO-S}); both segments of a held-out unit come from
held-out sources.

Regular online collection starts three times from each of the 330 units
whose front segment is walking, SONIC pose or dance, or GAC tabletop hand motion,
and once, from a clean state, from each of the other 194 units, which open
with stairs or a box: 1,184 planned episodes per round. Walking, SONIC
pose, and GAC tabletop hand-motion fronts start with a random pelvis offset whose
magnitude is drawn from measured SONIC dance drift, rescaled to a median
of 0.437\,m, and redrawn above 2.0\,m; its yaw offset lies within
$\pm10^\circ$, its linear speed at most 0.2\,m/s, and its yaw rate within
$\pm0.2$\,rad/s. On walking and tabletop hand-motion fronts, SONIC drives
the front segment until 1\,s before the handover.

From the third online stage on, each round adds 450 curriculum episodes:
three clean starts per unit with a stair descent (62 units), one clean
start per other unit that opens with stairs or a box (132), and one
randomized start per unit that opens with SONIC pose or dance motion
(132). The final rounds add 817 push episodes each, one for every second
regular or curriculum episode. A push episode receives one horizontal
root-velocity increment without a pose change, with direction uniform over
$[-\pi,\pi]$, magnitude uniform over $[0.3,2.0]$\,m/s, and time uniform
over the steps at least 25 steps after the start, after any earlier
perturbation, and after MATCHA takes over, and at least 100 steps
before the reference ends. Regular episodes use exploration probability
0.01, and curriculum and push episodes 0.05. An exploration event chooses
a same-tracker rewind, a different tracker without rewind, or a different
tracker with rewind with probabilities 0.5, 0.3, and 0.2, draws its rewind
offset uniformly from the 30 nonzero values, and holds the action for five
decisions.

\subsection{Weight Sampling}
\label{app:weights}
Collection draws one weight table per episode. With probability 0.20, the
entire reference keeps its original one-hot weights. Otherwise, each
segment after the first copies its predecessor's weights with probability
0.20, and a newly drawn segment uses the mixture in
Table~\ref{tab:weight_sampler}. Where the weights change, the boundary
moves with probability 0.30 by a nonzero offset drawn uniformly from
$\pm1,\ldots,\pm50$ frames, provided that interior segments keep at least
150 frames and the first and last segments at least 50. Learning redraws
the table for every sampled transition, recomputing its weighted return
from the stored first-visit tracking scores.

\begin{table}[t]
\centering
\caption{Distribution of a newly drawn segment weight.
$\mathbf{e}_k$ is a simplex corner and $k_{\mathrm{task}}$ is the
segment's original objective.}
\label{tab:weight_sampler}
\small
\begin{tabularx}{\textwidth}{@{}r X@{}}
\toprule
Probability & Weight\\
\midrule
0.10 & $\mathbf{e}_{k_{\mathrm{task}}}$.\\
0.15 & A corner for another objective.\\
0.25 & $(1-\epsilon)\mathbf{e}_{k}+\epsilon\mathbf{u}$,
$\epsilon\sim U(0,0.3)$, $\mathbf{u}\sim\mathrm{Dirichlet}(1,1,1,1)$;
$k=k_{\mathrm{task}}$ with probability 0.6.\\
0.15 & $\lambda\mathbf{e}_i+(1-\lambda)\mathbf{e}_j$,
$\lambda\sim U(0.1,0.9)$; the pair includes
$k_{\mathrm{task}}$ with probability 0.6.\\
0.20 & $\mathrm{Dirichlet}(1,1,1,1)$.\\
0.10 & $\mathrm{Dirichlet}(0.3,0.3,0.3,0.3)$.\\
0.05 & $(0.25,0.25,0.25,0.25)$.\\
\bottomrule
\end{tabularx}
\end{table}

\subsection{Tracker Adapters}
\label{app:adapters}
Each tracker has an adapter that converts its output into joint-position targets and PD
gains. In all simulation runs, the adapters switch joint targets, action scales,
default poses, and PD gains in the same control step, without
interpolation. SONIC also runs, its output discarded, while another tracker is in
control, so its history stays current; \mbox{HERO-S}, GAC, and SceneBot start
from an empty history at each takeover, and a same-tracker rewind keeps the tracker's internal state.
Besides the wrist targets and walking command of Sec.~\ref{sec:library}, GAC receives a pelvis-height command, the clipped world height of the reference pelvis. In simulation, its
legs follow an internal 1.5\,s gait clock.

\makeatletter
\let\@textbottom\appmethodSavedTextBottom
\let\@texttop\appmethodSavedTextTop
\makeatother

  \section{Evaluation Protocol and Additional Comparisons}
\label{app:evaluation}

\subsection{Task Collections}
\label{app:datasets}
All simulation evaluation references are stitched from clips in the
trackers' own libraries (Table~\ref{tab:datasets}). A perturbed start
places the robot at an empirical offset from the first reference pose; no
episode in these collections is pushed. Physics runs at 500\,Hz in
IsaacSim and 1\,kHz in MuJoCo. Table~\ref{tab:nopush} gives whole-task
completion on these collections, and Table~\ref{tab:ho_full} gives every method on the
held-out collections with one-hot and random weights.

\begin{table*}[t]
\centering
\caption{Whole-task completion without external pushes (\%, $\uparrow$).}
\label{tab:nopush}
\comparisonstyle
\setlength{\tabcolsep}{3pt}
\begin{tabularx}{\textwidth}{p{1.62in}*{5}{N}p{0pt}*{5}{N}}
\toprule
\textbf{Method / Task set} &
\multicolumn{5}{c}{\textbf{IsaacSim}} & &
\multicolumn{5}{c}{\textbf{MuJoCo}} \\
\cmidrule(lr){2-6}\cmidrule(l){8-12}
& \footnotesize Long &
\makebox[\linewidth][r]{\footnotesize\shortstack{Handover}} &
\makebox[\linewidth][r]{\footnotesize\shortstack{Handover\\random}} &
\footnotesize Box & \footnotesize Stairs & &
\footnotesize Long &
\makebox[\linewidth][r]{\footnotesize\shortstack{Handover}} &
\makebox[\linewidth][r]{\footnotesize\shortstack{Handover\\random}} &
\footnotesize Box & \footnotesize Stairs \\
\midrule
\tablepanel{12}{(a) Baseline comparisons}
SONIC only & 7.2\,{\footnotesize\textpm0.1} & 7.8\,{\footnotesize\textpm0.1} & \repeatedcell{7.8\,{\footnotesize\textpm0.1}} & 0.1\,{\footnotesize\textpm0.1} & 0.3\,{\footnotesize\textpm0.3} &  & 6.9\,{\footnotesize\textpm0.1} & 7.5\,{\footnotesize\textpm0.2} & \repeatedcell{7.5\,{\footnotesize\textpm0.2}} & 0.0\,{\footnotesize\textpm0.0} & 0.1\,{\footnotesize\textpm0.1} \\
HERO-S only & 17.3\,{\footnotesize\textpm0.3} & 22.1\,{\footnotesize\textpm0.2} & \repeatedcell{22.1\,{\footnotesize\textpm0.2}} & 51.7\,{\footnotesize\textpm1.0} & 4.2\,{\footnotesize\textpm0.6} &  & 14.9\,{\footnotesize\textpm0.2} & 20.7\,{\footnotesize\textpm0.8} & \repeatedcell{20.7\,{\footnotesize\textpm0.8}} & 40.3\,{\footnotesize\textpm1.5} & 2.1\,{\footnotesize\textpm0.5} \\
GAC only & 2.6\,{\footnotesize\textpm0.4} & 3.8\,{\footnotesize\textpm0.8} & \repeatedcell{3.8\,{\footnotesize\textpm0.8}} & 0.0\,{\footnotesize\textpm0.0} & 0.0\,{\footnotesize\textpm0.0} &  & 2.5\,{\footnotesize\textpm0.1} & 3.8\,{\footnotesize\textpm0.6} & \repeatedcell{3.8\,{\footnotesize\textpm0.6}} & 0.0\,{\footnotesize\textpm0.0} & 0.0\,{\footnotesize\textpm0.0} \\
SceneBot only & 37.6\,{\footnotesize\textpm0.2} & 42.6\,{\footnotesize\textpm1.2} & \repeatedcell{42.6\,{\footnotesize\textpm1.2}} & 0.0\,{\footnotesize\textpm0.0} & 35.9\,{\footnotesize\textpm1.0} &  & 35.3\,{\footnotesize\textpm0.8} & 39.6\,{\footnotesize\textpm0.2} & \repeatedcell{39.6\,{\footnotesize\textpm0.2}} & 0.0\,{\footnotesize\textpm0.0} & 42.6\,{\footnotesize\textpm0.6} \\
\addlinespace[2pt]
Privileged hard switch & 58.1\,{\footnotesize\textpm0.2} & 73.4\,{\footnotesize\textpm1.2} & \repeatedcell{73.4\,{\footnotesize\textpm1.2}} & 69.3\,{\footnotesize\textpm0.2} & 42.5\,{\footnotesize\textpm1.3} &  & 54.3\,{\footnotesize\textpm0.2} & 64.7\,{\footnotesize\textpm0.9} & \repeatedcell{64.7\,{\footnotesize\textpm0.9}} & 62.2\,{\footnotesize\textpm1.9} & 53.5\,{\footnotesize\textpm0.7} \\
Privileged weight blend & 58.5\,{\footnotesize\textpm0.3} & 72.5\,{\footnotesize\textpm0.2} & 5.8\,{\footnotesize\textpm1.0} & 71.4\,{\footnotesize\textpm0.9} & 41.3\,{\footnotesize\textpm1.1} &  & 54.5\,{\footnotesize\textpm1.2} & 65.5\,{\footnotesize\textpm1.5} & 6.4\,{\footnotesize\textpm1.4} & 63.3\,{\footnotesize\textpm0.6} & 55.3\,{\footnotesize\textpm1.1} \\
\addlinespace[2pt]
BAT~\citep{baek2026bat} + weights & 48.9\,{\footnotesize\textpm1.8} & 63.9\,{\footnotesize\textpm1.7} & 61.4\,{\footnotesize\textpm0.8} & 61.3\,{\footnotesize\textpm1.6} & 25.7\,{\footnotesize\textpm0.6} &  & 41.9\,{\footnotesize\textpm0.7} & 56.0\,{\footnotesize\textpm0.9} & 48.7\,{\footnotesize\textpm0.5} & 51.5\,{\footnotesize\textpm1.7} & 27.9\,{\footnotesize\textpm1.5} \\
SF + GPI~\citep{barreto2017successor} & 57.3\,{\footnotesize\textpm0.7} & 79.3\,{\footnotesize\textpm0.4} & 79.9\,{\footnotesize\textpm1.3} & 65.4\,{\footnotesize\textpm1.1} & 59.0\,{\footnotesize\textpm1.4} &  & 43.5\,{\footnotesize\textpm1.4} & 75.9\,{\footnotesize\textpm1.3} & 73.6\,{\footnotesize\textpm0.4} & 27.3\,{\footnotesize\textpm0.6} & 52.6\,{\footnotesize\textpm1.1} \\
Liu \& Hodgins~\citep{liu2017scheduler} & 33.5\,{\footnotesize\textpm0.5} & 41.9\,{\footnotesize\textpm1.1} & 44.4\,{\footnotesize\textpm0.6} & 0.0\,{\footnotesize\textpm0.0} & 33.1\,{\footnotesize\textpm0.4} &  & 30.5\,{\footnotesize\textpm0.5} & 37.9\,{\footnotesize\textpm0.9} & 38.9\,{\footnotesize\textpm0.6} & 0.0\,{\footnotesize\textpm0.0} & 39.4\,{\footnotesize\textpm0.3} \\
\addlinespace[2pt]
\referencerow
MATCHA & \textbf{77.8}\,{\footnotesize\textpm0.2} & \textbf{87.8}\,{\footnotesize\textpm0.8} & \textbf{85.9}\,{\footnotesize\textpm1.7} & \textbf{82.6}\,{\footnotesize\textpm1.7} & \textbf{73.5}\,{\footnotesize\textpm1.0} &  & \textbf{67.2}\,{\footnotesize\textpm0.4} & \textbf{84.6}\,{\footnotesize\textpm0.4} & \textbf{81.3}\,{\footnotesize\textpm1.6} & \textbf{66.8}\,{\footnotesize\textpm3.3} & \textbf{69.5}\,{\footnotesize\textpm1.0} \\
\addlinespace[6pt]
\tablepanel{12}{(b) MATCHA ablations}
No rewind & 71.9\,{\footnotesize\textpm0.7} & 86.0\,{\footnotesize\textpm0.6} & 85.4\,{\footnotesize\textpm0.7} & 80.2\,{\footnotesize\textpm0.6} & 64.5\,{\footnotesize\textpm0.9} &  & 59.0\,{\footnotesize\textpm0.7} & 82.5\,{\footnotesize\textpm1.6} & \textbf{82.7}\,{\footnotesize\textpm1.0} & 66.9\,{\footnotesize\textpm2.7} & 64.7\,{\footnotesize\textpm1.6} \\
No weight randomization & 73.3\,{\footnotesize\textpm0.7} & 84.7\,{\footnotesize\textpm0.5} & 53.8\,{\footnotesize\textpm0.3} & 81.9\,{\footnotesize\textpm0.4} & 72.0\,{\footnotesize\textpm1.7} &  & 63.1\,{\footnotesize\textpm0.6} & 80.5\,{\footnotesize\textpm1.1} & 47.7\,{\footnotesize\textpm3.0} & 65.3\,{\footnotesize\textpm0.5} & 65.8\,{\footnotesize\textpm1.8} \\
No future/lag features & 62.0\,{\footnotesize\textpm1.3} & 81.7\,{\footnotesize\textpm0.2} & 82.9\,{\footnotesize\textpm1.4} & 68.0\,{\footnotesize\textpm0.6} & 40.6\,{\footnotesize\textpm0.7} &  & 56.1\,{\footnotesize\textpm1.7} & 76.5\,{\footnotesize\textpm0.7} & 74.4\,{\footnotesize\textpm0.3} & 54.8\,{\footnotesize\textpm0.4} & 41.5\,{\footnotesize\textpm1.3} \\
No branched rollouts & 70.1\,{\footnotesize\textpm0.4} & 85.0\,{\footnotesize\textpm0.3} & 83.5\,{\footnotesize\textpm0.4} & \textbf{83.0}\,{\footnotesize\textpm0.3} & 72.3\,{\footnotesize\textpm0.4} &  & 59.3\,{\footnotesize\textpm0.2} & 79.3\,{\footnotesize\textpm1.6} & 77.7\,{\footnotesize\textpm0.7} & \textbf{67.0}\,{\footnotesize\textpm1.7} & \textbf{69.5}\,{\footnotesize\textpm0.3} \\
\addlinespace[2pt]
\referencerow
MATCHA & \textbf{77.8}\,{\footnotesize\textpm0.2} & \textbf{87.8}\,{\footnotesize\textpm0.8} & \textbf{85.9}\,{\footnotesize\textpm1.7} & 82.6\,{\footnotesize\textpm1.7} & \textbf{73.5}\,{\footnotesize\textpm1.0} &  & \textbf{67.2}\,{\footnotesize\textpm0.4} & \textbf{84.6}\,{\footnotesize\textpm0.4} & 81.3\,{\footnotesize\textpm1.6} & 66.8\,{\footnotesize\textpm3.3} & \textbf{69.5}\,{\footnotesize\textpm1.0} \\
\bottomrule
\end{tabularx}
\par\vspace{4pt}
\parbox{\textwidth}{\footnotesize
Weights are one-hot per segment except in random Handover, which uses
$\operatorname{Dirichlet}(1,1,1,1)$ draws; methods that ignore the weights
repeat their one-hot result there (gray).
Shading marks MATCHA; bold marks the best value in each column of each panel.
Means $\pm$ sample standard deviations over three evaluation seeds.
Liu \& Hodgins runs SceneBot alone, the one of its four single-tracker versions
with the highest long-task completion; Table~\ref{tab:nopush_full} gives
all four.}
\end{table*}

\begin{table*}[t]
\centering
\caption{Whole-task completion on new chains of held-out clips: all methods, with one-hot and random weights (\%, $\uparrow$).}
\label{tab:ho_full}
\comparisonstyle
\setlength{\tabcolsep}{3pt}
\begin{tabularx}{\textwidth}{p{1.62in}*{5}{N}p{0pt}*{5}{N}}
\toprule
\textbf{Method / Task set} &
\multicolumn{5}{c}{\textbf{IsaacSim}} & &
\multicolumn{5}{c}{\textbf{MuJoCo}} \\
\cmidrule(lr){2-6}\cmidrule(l){8-12}
& \footnotesize Long &
\makebox[\linewidth][r]{\footnotesize\shortstack{Handover}} &
\makebox[\linewidth][r]{\footnotesize\shortstack{Handover\\random}} &
\footnotesize Box & \footnotesize Stairs & &
\footnotesize Long &
\makebox[\linewidth][r]{\footnotesize\shortstack{Handover}} &
\makebox[\linewidth][r]{\footnotesize\shortstack{Handover\\random}} &
\footnotesize Box & \footnotesize Stairs \\
\midrule
\tablepanel{12}{(a) Single trackers and comparison methods}
SONIC only & 8.3\,{\footnotesize\textpm0.1} & 16.0\,{\footnotesize\textpm0.1} & \repeatedcell{16.0\,{\footnotesize\textpm0.1}} & 0.1\,{\footnotesize\textpm0.1} & 0.0\,{\footnotesize\textpm0.0} &  & 7.2\,{\footnotesize\textpm0.2} & 17.1\,{\footnotesize\textpm0.1} & \repeatedcell{17.1\,{\footnotesize\textpm0.1}} & 0.1\,{\footnotesize\textpm0.1} & 0.0\,{\footnotesize\textpm0.0} \\
HERO-S only & 21.9\,{\footnotesize\textpm0.1} & 32.5\,{\footnotesize\textpm0.7} & \repeatedcell{32.5\,{\footnotesize\textpm0.7}} & 64.0\,{\footnotesize\textpm0.4} & 5.0\,{\footnotesize\textpm0.9} &  & 21.7\,{\footnotesize\textpm0.6} & 33.6\,{\footnotesize\textpm0.3} & \repeatedcell{33.6\,{\footnotesize\textpm0.3}} & 50.1\,{\footnotesize\textpm0.8} & 3.3\,{\footnotesize\textpm0.3} \\
GAC only & 2.9\,{\footnotesize\textpm0.4} & 10.7\,{\footnotesize\textpm1.0} & \repeatedcell{10.7\,{\footnotesize\textpm1.0}} & 0.0\,{\footnotesize\textpm0.0} & 0.0\,{\footnotesize\textpm0.0} &  & 3.4\,{\footnotesize\textpm0.4} & 8.5\,{\footnotesize\textpm0.7} & \repeatedcell{8.5\,{\footnotesize\textpm0.7}} & 0.0\,{\footnotesize\textpm0.0} & 0.0\,{\footnotesize\textpm0.0} \\
SceneBot only & 46.5\,{\footnotesize\textpm0.8} & 66.5\,{\footnotesize\textpm1.1} & \repeatedcell{66.5\,{\footnotesize\textpm1.1}} & 0.0\,{\footnotesize\textpm0.0} & 39.0\,{\footnotesize\textpm2.4} &  & 40.8\,{\footnotesize\textpm0.5} & 63.2\,{\footnotesize\textpm1.0} & \repeatedcell{63.2\,{\footnotesize\textpm1.0}} & 0.0\,{\footnotesize\textpm0.0} & 45.2\,{\footnotesize\textpm1.3} \\
\addlinespace[2pt]
Privileged hard switch & 67.3\,{\footnotesize\textpm1.3} & 70.0\,{\footnotesize\textpm0.6} & \repeatedcell{70.0\,{\footnotesize\textpm0.6}} & 78.3\,{\footnotesize\textpm1.0} & 43.8\,{\footnotesize\textpm0.5} &  & 60.9\,{\footnotesize\textpm1.1} & 69.0\,{\footnotesize\textpm0.8} & \repeatedcell{69.0\,{\footnotesize\textpm0.8}} & 64.4\,{\footnotesize\textpm1.3} & 56.8\,{\footnotesize\textpm1.2} \\
Privileged weight blend & 71.2\,{\footnotesize\textpm1.0} & 66.8\,{\footnotesize\textpm0.8} & 13.6\,{\footnotesize\textpm1.1} & 78.8\,{\footnotesize\textpm0.5} & 43.3\,{\footnotesize\textpm0.7} &  & 60.6\,{\footnotesize\textpm0.8} & 68.3\,{\footnotesize\textpm0.5} & 12.6\,{\footnotesize\textpm0.4} & \textbf{68.1}\,{\footnotesize\textpm0.6} & 55.6\,{\footnotesize\textpm1.1} \\
\addlinespace[2pt]
BAT~\citep{baek2026bat} + weights & 55.8\,{\footnotesize\textpm1.2} & 52.1\,{\footnotesize\textpm0.4} & 63.9\,{\footnotesize\textpm1.3} & 68.3\,{\footnotesize\textpm1.2} & 26.1\,{\footnotesize\textpm1.6} &  & 49.2\,{\footnotesize\textpm0.6} & 51.1\,{\footnotesize\textpm1.4} & 61.4\,{\footnotesize\textpm0.9} & 57.4\,{\footnotesize\textpm2.2} & 24.7\,{\footnotesize\textpm0.5} \\
SF + GPI~\citep{barreto2017successor} & 57.8\,{\footnotesize\textpm0.9} & 69.2\,{\footnotesize\textpm2.2} & 63.9\,{\footnotesize\textpm1.7} & 73.5\,{\footnotesize\textpm1.8} & 56.9\,{\footnotesize\textpm1.1} &  & 41.1\,{\footnotesize\textpm0.6} & 59.6\,{\footnotesize\textpm0.5} & 58.9\,{\footnotesize\textpm1.3} & 18.5\,{\footnotesize\textpm1.8} & 48.8\,{\footnotesize\textpm2.8} \\
Liu \& Hodgins~\citep{liu2017scheduler} & 34.7\,{\footnotesize\textpm0.2} & 56.9\,{\footnotesize\textpm1.4} & 57.1\,{\footnotesize\textpm0.4} & 0.0\,{\footnotesize\textpm0.0} & 33.8\,{\footnotesize\textpm1.0} &  & 30.3\,{\footnotesize\textpm1.0} & 53.6\,{\footnotesize\textpm0.6} & 51.7\,{\footnotesize\textpm1.1} & 0.0\,{\footnotesize\textpm0.0} & 41.5\,{\footnotesize\textpm1.3} \\
\addlinespace[2pt]
\referencerow
MATCHA & \textbf{84.1}\,{\footnotesize\textpm0.4} & \textbf{87.7}\,{\footnotesize\textpm0.8} & \textbf{85.5}\,{\footnotesize\textpm1.1} & \textbf{92.0}\,{\footnotesize\textpm0.9} & \textbf{84.5}\,{\footnotesize\textpm0.6} &  & \textbf{68.5}\,{\footnotesize\textpm0.8} & \textbf{77.7}\,{\footnotesize\textpm0.3} & \textbf{79.3}\,{\footnotesize\textpm1.9} & 66.7\,{\footnotesize\textpm0.6} & \textbf{76.5}\,{\footnotesize\textpm1.8} \\
\addlinespace[6pt]
\tablepanel{12}{(b) MATCHA ablations}
No rewind & 75.4\,{\footnotesize\textpm0.6} & 83.6\,{\footnotesize\textpm1.5} & 82.1\,{\footnotesize\textpm0.8} & 87.5\,{\footnotesize\textpm2.1} & 76.3\,{\footnotesize\textpm0.1} &  & 58.9\,{\footnotesize\textpm0.6} & 76.0\,{\footnotesize\textpm0.1} & 75.4\,{\footnotesize\textpm1.2} & 65.9\,{\footnotesize\textpm0.4} & 68.5\,{\footnotesize\textpm1.4} \\
No weight randomization & 78.5\,{\footnotesize\textpm0.5} & 86.7\,{\footnotesize\textpm0.7} & 58.8\,{\footnotesize\textpm1.0} & \textbf{92.2}\,{\footnotesize\textpm0.5} & 81.3\,{\footnotesize\textpm0.8} &  & 66.1\,{\footnotesize\textpm0.9} & \textbf{80.5}\,{\footnotesize\textpm0.8} & 55.3\,{\footnotesize\textpm0.9} & \textbf{71.6}\,{\footnotesize\textpm2.0} & 70.8\,{\footnotesize\textpm0.8} \\
No future/lag features & 68.4\,{\footnotesize\textpm0.7} & 74.4\,{\footnotesize\textpm1.5} & 77.6\,{\footnotesize\textpm0.3} & 73.6\,{\footnotesize\textpm1.1} & 39.9\,{\footnotesize\textpm1.0} &  & 60.0\,{\footnotesize\textpm1.3} & 74.0\,{\footnotesize\textpm1.1} & 75.0\,{\footnotesize\textpm1.0} & 57.9\,{\footnotesize\textpm0.4} & 39.4\,{\footnotesize\textpm1.8} \\
No branched rollouts & 75.5\,{\footnotesize\textpm0.8} & 81.9\,{\footnotesize\textpm1.0} & 81.2\,{\footnotesize\textpm0.9} & 89.1\,{\footnotesize\textpm1.4} & 77.4\,{\footnotesize\textpm0.7} &  & 59.6\,{\footnotesize\textpm0.9} & 75.5\,{\footnotesize\textpm0.8} & 74.9\,{\footnotesize\textpm0.8} & 67.7\,{\footnotesize\textpm1.5} & 71.6\,{\footnotesize\textpm0.7} \\
\addlinespace[2pt]
\referencerow
MATCHA & \textbf{84.1}\,{\footnotesize\textpm0.4} & \textbf{87.7}\,{\footnotesize\textpm0.8} & \textbf{85.5}\,{\footnotesize\textpm1.1} & 92.0\,{\footnotesize\textpm0.9} & \textbf{84.5}\,{\footnotesize\textpm0.6} &  & \textbf{68.5}\,{\footnotesize\textpm0.8} & 77.7\,{\footnotesize\textpm0.3} & \textbf{79.3}\,{\footnotesize\textpm1.9} & 66.7\,{\footnotesize\textpm0.6} & \textbf{76.5}\,{\footnotesize\textpm1.8} \\
\bottomrule
\end{tabularx}
\par\vspace{4pt}
\parbox{\textwidth}{\footnotesize
No chain appears in any test set of Table~\ref{tab:nopush}; no pushes. Weights are one-hot per segment except in random Handover, which uses $\operatorname{Dirichlet}(1,1,1,1)$ draws; methods that ignore the weights repeat their one-hot result there (gray). Shading marks MATCHA; bold marks the best value in each column of each panel. Means $\pm$ sample standard deviations over three evaluation seeds.}
\end{table*}

\begin{table}[htbp]
\centering
\caption{Composition of the standard evaluation collections.}
\label{tab:datasets}
\small
\begin{tabularx}{\textwidth}{@{}p{1.55in}p{1.0in}L@{}}
\toprule
Collection & Episodes & Construction \\
\midrule
Long tasks (5--6 segments) & 628 &
Ten evaluated blocks (157 chains) from a 400-chain library. Chains last
22.8--55.5\,s and use four perturbed starts each. Of the full library,
276 chains use held-out clip sources. \\
Long tasks (4--8 segments) & 512 &
128 chains lasting 20.2--58.1\,s. Each has one clean start and three
small empirical offsets. 47 chains use training clip sources. \\
Handover & 622 &
446 episodes from long compositions of training clips and 176 from
26 dance-to-stair-ascent units. Each episode contains one designated
handover.
Most starts are unperturbed. \\
Box & 604 planned &
151 chains with three to five segments and four perturbed starts.
101 chains use held-out clip sources and 50 use training clips. \\
Stairs & 632 &
158 chains with three to five segments and four perturbed starts.
Activities include approaching ascent, ascent-to-descent, leaving
descent, and box-to-ascent. \\
\bottomrule
\end{tabularx}
\end{table}

The two long-task collections are pooled by adding completed and evaluated
episodes rather than by averaging their percentages. In 39 Box-set chains, a walking segment was inserted before the box
to connect an activity performed in place to the grasp location. The
Stairs set includes 98 chains on the model of the physical staircase, with
levels at 0.20, 0.40, and 0.60\,m, and 60 chains on scanned stairs.

Each method excludes the episodes that its own run flags as numerically
exploded. In the Box set this leaves 591, 595, and 595 IsaacSim and 590,
594, and 593 MuJoCo episodes for MATCHA in the three evaluation
seeds. In
addition, in each seed, a terrain guard rejected the intended initial pose
offset for 4.5--5.3\% of the Box and Stairs starts (2.0--3.5\% of Box and
7.0--7.3\% of Stairs starts, at similar rates in both simulators); these
episodes received only the velocity part of the offset, 1\,s after the
start. Methods therefore count slightly
different Box episodes, and paired comparisons use the episodes that both
count.

\begin{table}[htbp]
\centering
\caption{Completion (\%) on chains of the standard collections built only from held-out or only from training clip sources, and paired differences of MATCHA in percentage points with 95\% intervals that resample chains; $^{*}$: $p<0.001$ (exact paired test).}
\label{tab:source_split}
\comparisonstyle\footnotesize
\setlength{\tabcolsep}{3pt}
\ifdefined\ivw\else\newlength{\ivw}\fi
\settowidth{\ivw}{[$-$1.5, 15.8]}
\begin{tabularx}{\textwidth}{@{}llr>{\columncolor{tablerefbg}\raggedleft\arraybackslash}X*{2}{N}@{\hspace{10pt}}*{2}{>{\raggedleft\arraybackslash}p{1.12in}}@{}}
\toprule
& & & \multicolumn{3}{c}{Completion (\%)} & \multicolumn{2}{c}{MATCHA minus} \\
\cmidrule(lr){4-6}\cmidrule(l){7-8}
Set & Clip sources & Chains (starts) & \textbf{MATCHA} & \shortstack{Hard\\switch} & \shortstack{Strongest\\single} & Hard switch & Strongest single \\
\midrule
\multicolumn{3}{@{}l}{\footnotesize\textbf{IsaacSim$^{\dagger}$}} & & & & & \\[2pt]
Long & Held-out & 194 (776) & 76.6\,{\scriptsize\textpm0.6} & 55.1\,{\scriptsize\textpm0.8} & 40.1\,{\scriptsize\textpm0.3} & +21.5{\scriptsize\,\textpm0.8}\sig\,\makebox[\ivw][l]{[15.7, 28.5]} & +36.6{\scriptsize\,\textpm0.8}\sig\,\makebox[\ivw][l]{[29.8, 42.4]} \\
 & Training & 91 (364) & 80.3\,{\scriptsize\textpm1.0} & 64.5\,{\scriptsize\textpm1.0} & 32.2\,{\scriptsize\textpm0.7} & +15.8{\scriptsize\,\textpm1.6}\sig\,\makebox[\ivw][l]{[7.4, 22.3]} & +48.1{\scriptsize\,\textpm1.6}\sig\,\makebox[\ivw][l]{[38.5, 57.7]} \\
Box & Held-out & 99 (394)$^{\S}$ & 78.2\,{\scriptsize\textpm1.6} & 62.4\,{\scriptsize\textpm0.5} & 45.5\,{\scriptsize\textpm1.5} & +15.9{\scriptsize\,\textpm1.8}\sig\,\makebox[\ivw][l]{[8.6, 26.5]} & +31.7{\scriptsize\,\textpm2.1}\sig\,\makebox[\ivw][l]{[25.3, 43.2]} \\
 & Training & 50 (197)$^{\S}$ & 91.3\,{\scriptsize\textpm1.9} & 83.2\,{\scriptsize\textpm0.7} & 64.0\,{\scriptsize\textpm1.8} & +8.1{\scriptsize\,\textpm1.4}\nosig\,\makebox[\ivw][l]{[2.5, 18.0]} & +26.7{\scriptsize\,\textpm3.2}\sig\,\makebox[\ivw][l]{[18.0, 42.4]} \\
Stairs & Held-out & 128 (512) & 75.8\,{\scriptsize\textpm0.7} & 42.1\,{\scriptsize\textpm1.4} & 35.4\,{\scriptsize\textpm0.7} & +33.7{\scriptsize\,\textpm0.8}\sig\,\makebox[\ivw][l]{[26.4, 42.2]} & +40.5{\scriptsize\,\textpm0.9}\sig\,\makebox[\ivw][l]{[32.4, 48.4]} \\
 & Training & 30 (120) & 63.6\,{\scriptsize\textpm2.1} & 43.9\,{\scriptsize\textpm2.5} & 38.3\,{\scriptsize\textpm3.0} & +19.7{\scriptsize\,\textpm2.9}\nosig\,\makebox[\ivw][l]{[3.3, 36.7]} & +25.3{\scriptsize\,\textpm1.3}\sig\,\makebox[\ivw][l]{[10.8, 42.5]} \\[3pt]
\multicolumn{3}{@{}l}{\footnotesize\textbf{MuJoCo}} & & & & & \\[2pt]
Long & Held-out & 194 (776) & 64.7\,{\scriptsize\textpm1.1} & 51.8\,{\scriptsize\textpm0.1} & 37.9\,{\scriptsize\textpm1.0} & +12.9{\scriptsize\,\textpm1.2}\sig\,\makebox[\ivw][l]{[7.9, 20.1]} & +26.8{\scriptsize\,\textpm0.3}\sig\,\makebox[\ivw][l]{[21.0, 32.6]} \\
 & Training & 91 (364)$^{\S}$ & 72.4\,{\scriptsize\textpm1.4} & 59.6\,{\scriptsize\textpm0.8} & 29.7\,{\scriptsize\textpm1.4} & +12.8{\scriptsize\,\textpm2.1}\sig\,\makebox[\ivw][l]{[2.5, 18.4]} & +42.7{\scriptsize\,\textpm2.0}\sig\,\makebox[\ivw][l]{[30.8, 50.5]} \\
Box & Held-out & 99 (394)$^{\S}$ & 62.6\,{\scriptsize\textpm3.4} & 58.6\,{\scriptsize\textpm1.4} & 35.8\,{\scriptsize\textpm2.4} & +4.0{\scriptsize\,\textpm3.7}\nosig\,\makebox[\ivw][l]{[1.0, 15.3]} & +26.0{\scriptsize\,\textpm1.7}\sig\,\makebox[\ivw][l]{[18.0, 36.6]} \\
 & Training & 49 (196)$^{\S}$ & 75.3\,{\scriptsize\textpm3.0} & 69.6\,{\scriptsize\textpm3.4} & 49.5\,{\scriptsize\textpm1.0} & +5.8{\scriptsize\,\textpm1.9}\nosig\,\makebox[\ivw][l]{[$-$1.5, 15.8]} & +25.0{\scriptsize\,\textpm2.6}\sig\,\makebox[\ivw][l]{[17.3, 39.3]} \\
Stairs & Held-out & 128 (512) & 71.0\,{\scriptsize\textpm1.7} & 54.4\,{\scriptsize\textpm1.2} & 40.4\,{\scriptsize\textpm1.2} & +16.6{\scriptsize\,\textpm2.8}\sig\,\makebox[\ivw][l]{[12.1, 27.0]} & +30.6{\scriptsize\,\textpm0.6}\sig\,\makebox[\ivw][l]{[23.8, 38.7]} \\
 & Training & 30 (120) & 62.8\,{\scriptsize\textpm2.7} & 49.4\,{\scriptsize\textpm2.5} & 51.9\,{\scriptsize\textpm3.9} & +13.3{\scriptsize\,\textpm5.1}\nosig\,\makebox[\ivw][l]{[$-$4.2, 25.8]} & +10.8{\scriptsize\,\textpm3.6}\nosig\,\makebox[\ivw][l]{[$-$3.3, 30.0]} \\
\bottomrule
\end{tabularx}
\par\vspace{4pt}
\parbox{\textwidth}{\footnotesize
Chains and starts are those counted for MATCHA. The strongest single tracker is SceneBot on Long and Stairs and \mbox{HERO-S} on Box. Completion counts each method's own evaluated starts and differences the starts evaluated for both, which differ only for \mbox{HERO-S} on the Box set. Values are means $\pm$ sample standard deviations over three evaluation seeds (the original run and two re-runs with new start perturbations and noise seeds). Differences are means $\pm$ standard deviations of the per-seed paired differences; $^{*}$: $p<0.001$ in the exact paired test in each of the three seeds. The 95\% intervals are those of the original run. $^{\dagger}$: the original IsaacSim runs of the hard switch and the single trackers used L4 GPUs and all other IsaacSim runs L40S GPUs. $^{\S}$: starts differ between seeds (original run/re-runs): Box held-out in IsaacSim 394/396/396; Box training in IsaacSim 197/199/199; Long training in MuJoCo 364/364/363; Box held-out in MuJoCo 394/396/396; Box training in MuJoCo 196/198/197 (chains 49/50/50).}
\end{table}

\paragraph{Held-out and training clip sources}
Table~\ref{tab:source_split} splits the standard long-task, Box, and Stairs
collections by clip source: every evaluated chain takes all of its clips from held-out
sources or all of them from training sources. Held-out clips occur in none
of the 524 training units and in none of the 37,062 episodes of the twelve
offline branched sets or of the long- and short-switch sets.

\paragraph{Held-out collections}
The held-out collections of Tables~\ref{tab:ho_single}, \ref{tab:ho_baselines}, and~\ref{tab:ho_ablations} give MATCHA 736, 483, and 496 episodes in the long, Box, and Stairs
columns of the original IsaacSim run and 736, 481, and 496 in MuJoCo;
in the re-runs, MATCHA's Box columns count 480 and 483 episodes in IsaacSim
and 481 and 483 in MuJoCo. The Handover columns count 535 episodes for
every method and run, 414 from 77 long compositions and 121 from 18
dance-to-stair-ascent units, built as in the standard Handover set but
only from held-out clips; each episode contains one designated handover,
and most starts are unperturbed.

\subsection{Task Predicates and Score Aggregation}
\label{app:metrics}
Simulation uses the coverage, fall, and segment predicates of
Appendix~\ref{app:reward}. Each segment is checked when its last reference
frame is first reached. Revisiting frames is permitted, but a forward jump
would fail coverage. Intermediate walking segments only require that the
robot not fall; the final walking segment also requires accurate arrival.
Dance and wrist-accuracy predicates are disabled. The episode must also
avoid box drops, stalled reference progress, and the 4,000-step cap.

Table~\ref{tab:weights_full} scores all $622\times4$ one-segment
interventions in each simulator and keeps every attempt. Each episode has
one randomly selected target segment of at least 150 frames. The locomotion
group contains 289 Global targets (109 walking, 38 approach, 142 stairs);
the other groups contain 250 Posture, 40 Wrist, and 43 Object targets. For
target $i$ with original objective $k_i$, planned interval $[a_i,b_i)$,
and assigned objective $u$, we report
\begin{equation}
 S_i(u)=\frac{1}{b_i-a_i}
 \sum_{f\in F_i(u)} T_{k_i}\!\left(x^{(u)}_{i,f}\right).
 \label{eq:intervention_score}
\end{equation}
$F_i(u)$ contains the target frames first visited before a failure
terminal, and $x^{(u)}_{i,f}$ is the state on that first visit. The
terminal frame of a completed episode is included. Revisited frames and the
failure terminal add no credit, and the fixed denominator assigns zero to
unvisited frames. Cells average $S_i$ equally over targets, including
targets that were never reached. The four $T$ terms are those of
Appendix~\ref{app:reward}. The score is the tracking term of the original
objective, not that of the assigned weights or the full training return;
it omits switching, rewind, and terminal penalties.

Failures use the recorded fall, drop, segment-predicate, stall, or timeout
terminal. Let $H$ be the largest reference frame reached through
termination. A failure is before the target if $H<a_i$, within it if
$a_i\leq H<b_i$, and after it otherwise; for a final target, every failure
with $H\geq a_i$ counts as within the target. All rates divide by the full
group size. Table~\ref{tab:segment_failures} reports both within-target and
whole-episode failure rates.

The physical-error analyses in Tables~\ref{tab:weights_survivor}
and~\ref{tab:source_errors} are conditional on common completion. The
pelvis xy error is the horizontal pelvis displacement, the joint error is
the mean absolute joint-angle error, and wrist errors average both wrists. These errors are
measured independently of the assigned weights and count every executed
visit.

\subsection{Seeds and Paired Tests}
\label{app:selection}
Each method is represented by one fixed checkpoint or configuration, and each is
evaluated with three evaluation seeds on the same references and task
predicates: the original run (the first evaluation seed) and two re-runs that draw new start
perturbations and noise seeds for the same networks. Within a seed, all
methods share the starts and noise seeds. In IsaacSim, the original run
of the single trackers, the privileged hard switch, the BAT-style
variants, successor features, the SceneBot version of Liu--Hodgins-style
scheduling, and the no-rewind and no-future/lag
ablations used L4 GPUs (for the two ablations, every set except random
Handover), and all re-runs used L40S GPUs. The only exception to one checkpoint per method is the
matched-seed comparison of Appendix~\ref{app:push_seeds}, which averages
earlier models over training seeds. When we compare the completion of two
methods or settings on the same starts, we pair outcomes by episode
within a seed and test the difference with an exact two-sided McNemar
test; we call a difference clear
only when $p<0.001$ in every evaluation seed.

\begin{table}[htbp]
\centering
\caption{Paired completion differences for the main comparisons, in percentage points with 95\% intervals that resample reference chains; $^{*}$: $p<0.001$ (exact paired test).}
\label{tab:paired}
\comparisonstyle\footnotesize
\setlength{\tabcolsep}{3pt}
\ifdefined\ivw\else\newlength{\ivw}\fi
\settowidth{\ivw}{\scriptsize[14.6, 24.7]}
\begin{tabularx}{\textwidth}{@{}p{1.20in}l*{5}{N}@{}}
\toprule
Comparison & & Long & \shortstack{Handover\\one-hot} & \shortstack{Handover\\random} & Box & Stairs \\
\midrule
\tablegroup{7}{(a) MATCHA minus each of five methods of Table~\ref{tab:nopush}}
Privileged hard switch & IsaacSim$^{\dagger}$ & +19.7{\scriptsize\,\textpm0.1}\sig\,\makebox[\ivw][l]{{\scriptsize[14.6, 24.7]}} & +14.4{\scriptsize\,\textpm0.5}\sig\,\makebox[\ivw][l]{{\scriptsize[8.6, 21.5]}} & +12.4{\scriptsize\,\textpm2.5}\sig\,\makebox[\ivw][l]{{\scriptsize[4.5, 18.8]}} & +13.3{\scriptsize\,\textpm1.6}\sig\,\makebox[\ivw][l]{{\scriptsize[8.6, 21.5]}} & +31.1{\scriptsize\,\textpm0.4}\sig\,\makebox[\ivw][l]{{\scriptsize[24.2, 38.8]}} \\
 & MuJoCo & +12.9{\scriptsize\,\textpm0.4}\sig\,\makebox[\ivw][l]{{\scriptsize[7.9, 17.6]}} & +19.8{\scriptsize\,\textpm1.2}\sig\,\makebox[\ivw][l]{{\scriptsize[14.1, 28.8]}} & +16.6{\scriptsize\,\textpm2.4}\sig\,\makebox[\ivw][l]{{\scriptsize[12.0, 27.0]}} & +4.6{\scriptsize\,\textpm2.9}\nosig\,\makebox[\ivw][l]{{\scriptsize[2.0, 13.3]}} & +16.0{\scriptsize\,\textpm1.7}\sig\,\makebox[\ivw][l]{{\scriptsize[11.2, 24.7]}} \\
\addlinespace[2pt]
SceneBot only & IsaacSim$^{\dagger}$ & +40.2{\scriptsize\,\textpm0.4}\sig\,\makebox[\ivw][l]{{\scriptsize[34.5, 45.2]}} & +45.2{\scriptsize\,\textpm1.4}\sig\,\makebox[\ivw][l]{{\scriptsize[38.2, 55.3]}} & +43.3{\scriptsize\,\textpm1.2}\sig\,\makebox[\ivw][l]{{\scriptsize[34.5, 52.2]}} & +82.6{\scriptsize\,\textpm1.7}\sig\,\makebox[\ivw][l]{{\scriptsize[79.2, 89.4]}} & +37.6{\scriptsize\,\textpm0.8}\sig\,\makebox[\ivw][l]{{\scriptsize[30.5, 45.1]}} \\
 & MuJoCo & +31.9{\scriptsize\,\textpm0.8}\sig\,\makebox[\ivw][l]{{\scriptsize[26.1, 36.4]}} & +45.0{\scriptsize\,\textpm0.2}\sig\,\makebox[\ivw][l]{{\scriptsize[36.7, 53.9]}} & +41.7{\scriptsize\,\textpm1.3}\sig\,\makebox[\ivw][l]{{\scriptsize[35.4, 51.6]}} & +66.8{\scriptsize\,\textpm3.3}\sig\,\makebox[\ivw][l]{{\scriptsize[64.5, 76.4]}} & +26.8{\scriptsize\,\textpm1.0}\sig\,\makebox[\ivw][l]{{\scriptsize[21.2, 34.7]}} \\
\addlinespace[2pt]
Privileged weight blend & IsaacSim & +19.4{\scriptsize\,\textpm0.4}\sig\,\makebox[\ivw][l]{{\scriptsize[14.0, 24.1]}} & +15.3{\scriptsize\,\textpm0.8}\sig\,\makebox[\ivw][l]{{\scriptsize[8.4, 22.3]}} & +80.0{\scriptsize\,\textpm0.8}\sig\,\makebox[\ivw][l]{{\scriptsize[74.1, 84.5]}} & +11.2{\scriptsize\,\textpm1.5}\sig\,\makebox[\ivw][l]{{\scriptsize[6.9, 19.0]}} & +32.2{\scriptsize\,\textpm0.8}\sig\,\makebox[\ivw][l]{{\scriptsize[25.0, 40.2]}} \\
 & MuJoCo & +12.7{\scriptsize\,\textpm1.5}\sig\,\makebox[\ivw][l]{{\scriptsize[8.0, 17.8]}} & +19.0{\scriptsize\,\textpm1.6}\sig\,\makebox[\ivw][l]{{\scriptsize[13.1, 27.2]}} & +74.9{\scriptsize\,\textpm1.9}\sig\,\makebox[\ivw][l]{{\scriptsize[71.4, 81.5]}} & +3.6{\scriptsize\,\textpm3.0}\nosig\,\makebox[\ivw][l]{{\scriptsize[0.5, 13.0]}} & +14.2{\scriptsize\,\textpm1.8}\sig\,\makebox[\ivw][l]{{\scriptsize[9.3, 22.8]}} \\
\addlinespace[2pt]
BAT~\citep{baek2026bat} + weights & IsaacSim$^{\dagger}$ & +28.9{\scriptsize\,\textpm1.8}\sig\,\makebox[\ivw][l]{{\scriptsize[23.7, 33.4]}} & +23.9{\scriptsize\,\textpm1.1}\sig\,\makebox[\ivw][l]{{\scriptsize[15.5, 30.6]}} & +24.5{\scriptsize\,\textpm1.8}\sig\,\makebox[\ivw][l]{{\scriptsize[16.8, 31.0]}} & +21.3{\scriptsize\,\textpm1.5}\sig\,\makebox[\ivw][l]{{\scriptsize[16.3, 29.1]}} & +47.8{\scriptsize\,\textpm1.5}\sig\,\makebox[\ivw][l]{{\scriptsize[39.9, 53.5]}} \\
 & MuJoCo & +25.2{\scriptsize\,\textpm1.0}\sig\,\makebox[\ivw][l]{{\scriptsize[20.4, 29.7]}} & +28.6{\scriptsize\,\textpm1.1}\sig\,\makebox[\ivw][l]{{\scriptsize[22.3, 36.1]}} & +32.6{\scriptsize\,\textpm2.0}\sig\,\makebox[\ivw][l]{{\scriptsize[28.2, 41.7]}} & +15.3{\scriptsize\,\textpm3.1}\sig\,\makebox[\ivw][l]{{\scriptsize[12.2, 25.1]}} & +41.6{\scriptsize\,\textpm0.6}\sig\,\makebox[\ivw][l]{{\scriptsize[34.7, 47.3]}} \\
\addlinespace[2pt]
SF + GPI~\citep{barreto2017successor} & IsaacSim$^{\dagger}$ & +20.6{\scriptsize\,\textpm0.7}\sig\,\makebox[\ivw][l]{{\scriptsize[16.2, 24.5]}} & +8.5{\scriptsize\,\textpm0.8}\sig\,\makebox[\ivw][l]{{\scriptsize[2.9, 13.4]}} & +5.9{\scriptsize\,\textpm0.6}\nosig\,\makebox[\ivw][l]{{\scriptsize[0.2, 10.3]}} & +17.2{\scriptsize\,\textpm1.2}\sig\,\makebox[\ivw][l]{{\scriptsize[12.6, 23.4]}} & +14.5{\scriptsize\,\textpm1.1}\sig\,\makebox[\ivw][l]{{\scriptsize[9.3, 21.2]}} \\
 & MuJoCo & +23.7{\scriptsize\,\textpm1.5}\sig\,\makebox[\ivw][l]{{\scriptsize[21.3, 29.6]}} & +8.7{\scriptsize\,\textpm1.5}\sig\,\makebox[\ivw][l]{{\scriptsize[4.8, 15.8]}} & +7.7{\scriptsize\,\textpm1.6}\nosig\,\makebox[\ivw][l]{{\scriptsize[4.7, 14.1]}} & +39.5{\scriptsize\,\textpm3.9}\sig\,\makebox[\ivw][l]{{\scriptsize[36.7, 50.9]}} & +16.9{\scriptsize\,\textpm1.9}\sig\,\makebox[\ivw][l]{{\scriptsize[12.3, 25.5]}} \\
\midrule
\tablegroup{7}{(b) Weights from the LLM agent minus the LLM agent that directly selects the trackers (Table~\ref{tab:planner})}
& & Long & Handover & & Box & Stairs \\[1pt]
& IsaacSim & +24.3{\scriptsize\,\textpm0.3}\sig\,\makebox[\ivw][l]{{\scriptsize[19.2, 29.5]}} & +19.5{\scriptsize\,\textpm1.0}\sig\,\makebox[\ivw][l]{{\scriptsize[11.9, 26.4]}} &  & +19.9{\scriptsize\,\textpm2.2}\sig\,\makebox[\ivw][l]{{\scriptsize[14.8, 28.1]}} & +33.9{\scriptsize\,\textpm2.1}\sig\,\makebox[\ivw][l]{{\scriptsize[24.1, 38.8]}} \\
& MuJoCo & +16.3{\scriptsize\,\textpm0.5}\sig\,\makebox[\ivw][l]{{\scriptsize[11.5, 21.5]}} & +26.6{\scriptsize\,\textpm0.2}\sig\,\makebox[\ivw][l]{{\scriptsize[19.8, 33.8]}} &  & +4.1{\scriptsize\,\textpm2.3}\nosig\,\makebox[\ivw][l]{{\scriptsize[0.0, 13.3]}} & +17.8{\scriptsize\,\textpm0.8}\sig\,\makebox[\ivw][l]{{\scriptsize[10.9, 23.7]}} \\
\midrule
Pairs (chains) & IsaacSim & 1,140 (285) & 622 (105) & 622 (105) & 591 (149)$^{\S}$ & 632 (158) \\
 & MuJoCo & 1,140 (285)$^{\S}$ & 622 (105) & 622 (105) & 590 (148)$^{\S}$ & 632 (158) \\
\bottomrule
\end{tabularx}
\par\vspace{4pt}
\parbox{\textwidth}{\footnotesize
Pairs are the episodes that both methods count, matched by reference chain, start draw, and seed. Intervals are those of the original run and resample whole reference chains (10,000 resamples); the exact paired test is McNemar's test. In the random Handover column, the hard switch and SceneBot, which ignore the weights, contribute their one-hot episodes. Values are means $\pm$ sample standard deviations over three evaluation seeds (the original run and two re-runs with new start perturbations and noise seeds). Differences are means $\pm$ standard deviations of the per-seed paired differences; $^{*}$: $p<0.001$ in the exact paired test in each of the three seeds. $^{\dagger}$: the original IsaacSim run of the compared method used L4 GPUs and all other IsaacSim runs L40S GPUs. $^{\S}$: pairs differ between seeds as the episodes of MATCHA in Table~\ref{tab:nopush_full} (Box chains in MuJoCo 148/149/149).}
\end{table}

\paragraph{Paired uncertainty of the main comparisons}
In Table~\ref{tab:paired}, all 50 original-run intervals of panel (a)
exclude zero, and every long-task test of panel (a) gives $p<10^{-9}$ in
every seed. On the held-out long tasks of Tables~\ref{tab:ho_single}
and~\ref{tab:ho_baselines}, the paired tests of MATCHA against every
single tracker, the privileged hard switch and weight blend, BAT + weights,
and SF + GPI give $p<0.001$ in every seed in both simulators. Against the
hard switch, MATCHA completes on average 168 and 139 episodes per seed that
the hard switch fails, while the reverse occurs in 45 and 83 episodes;
resampling the 184 chains gives 95\% intervals of $[11.7,23.8]$ and
$[1.4,12.4]$ percentage points for the completion advantage.

\paragraph{Ablations}
The no-rewind ablation is trained from scratch with a four-action head
that selects trackers without rewinding. The no-weight-randomization
ablation uses each segment's one-hot weight, without randomization, in
collection and learning. The no-branching ablation replaces every
branched-rollout transition, offline and online, with transitions from
ordinary rollouts on the same training units, matched in number, and
drops the demonstrations taken from branches. The no-future/lag ablation masks the 32
future-reference, future-weight, and reference-lag features
(Table~\ref{tab:observation}).

\subsection{Privileged Hard Switch}
\label{app:hardswitch}
The privileged hard switch knows the annotated segment plan of every
reference and runs each segment with the tracker that its capability table
assigns to the segment type (Table~\ref{tab:capability}). The table assigns
trackers by activity rather than by the library a clip comes from; walking
clips from SONIC's library, for example, also go to \mbox{HERO-S}. A stair segment
is a whole SceneBot stair clip.

\begin{table}[htbp]
\centering
\caption{Capability table of the privileged hard switch: the one-hot weight
of each segment type and the tracker that runs it.}
\label{tab:capability}
\small
\begin{tabular}{@{}lll@{}}
\toprule
Segment type & One-hot weight & Tracker\\
\midrule
Walking & Global & HERO-S\\
Approach to the box & Global & HERO-S\\
Box carrying & Object & HERO-S\\
Stairs & Global & SceneBot\\
Dance & Posture & SONIC\\
Tabletop hand motion & Wrist & GAC\\
\bottomrule
\end{tabular}
\end{table}

The hard switch decides on the same 0.2\,s grid as MATCHA and
changes tracker at the decision closest to each annotated boundary, so
every handover lies within 0.1\,s of the boundary. The incoming tracker
starts as it does when MATCHA selects it (Appendix~\ref{app:adapters}). The hard
switch never rewinds. Both methods begin every episode with the tracker
that the table assigns to the first segment, and MATCHA may hand
over at its first decision.

\subsection{External Baseline Adaptations}
\label{app:external_baselines}
\begin{table}[htbp]
\centering
\caption{Whole-task completion without pushes: all baseline variants (\%, $\uparrow$).}
\label{tab:nopush_full}
\comparisonstyle
\setlength{\tabcolsep}{3pt}
\begin{tabularx}{\textwidth}{p{1.62in}*{5}{N}p{0pt}*{5}{N}}
\toprule
\textbf{Method / Task set} &
\multicolumn{5}{c}{\textbf{IsaacSim}} & &
\multicolumn{5}{c}{\textbf{MuJoCo}} \\
\cmidrule(lr){2-6}\cmidrule(l){8-12}
& \footnotesize Long &
\makebox[\linewidth][r]{\footnotesize\shortstack{Handover\\one-hot}} &
\makebox[\linewidth][r]{\footnotesize\shortstack{Handover\\random}} &
\footnotesize Box & \footnotesize Stairs & &
\footnotesize Long &
\makebox[\linewidth][r]{\footnotesize\shortstack{Handover\\one-hot}} &
\makebox[\linewidth][r]{\footnotesize\shortstack{Handover\\random}} &
\footnotesize Box & \footnotesize Stairs \\
\midrule
SONIC only$^{\dagger}$ & 7.2\,{\footnotesize\textpm0.1} & 7.8\,{\footnotesize\textpm0.1} & \repeatedcell{7.8\,{\footnotesize\textpm0.1}} & 0.1\,{\footnotesize\textpm0.1} & 0.3\,{\footnotesize\textpm0.3} &  & 6.9\,{\footnotesize\textpm0.1} & 7.5\,{\footnotesize\textpm0.2} & \repeatedcell{7.5\,{\footnotesize\textpm0.2}} & 0.0\,{\footnotesize\textpm0.0} & 0.1\,{\footnotesize\textpm0.1} \\
HERO-S only$^{\dagger}$ & 17.3\,{\footnotesize\textpm0.3} & 22.1\,{\footnotesize\textpm0.2} & \repeatedcell{22.1\,{\footnotesize\textpm0.2}} & 51.7\,{\footnotesize\textpm1.0} & 4.2\,{\footnotesize\textpm0.6} &  & 14.9\,{\footnotesize\textpm0.2} & 20.7\,{\footnotesize\textpm0.8} & \repeatedcell{20.7\,{\footnotesize\textpm0.8}} & 40.3\,{\footnotesize\textpm1.5} & 2.1\,{\footnotesize\textpm0.5} \\
GAC only$^{\dagger}$ & 2.6\,{\footnotesize\textpm0.4} & 3.8\,{\footnotesize\textpm0.8} & \repeatedcell{3.8\,{\footnotesize\textpm0.8}} & 0.0\,{\footnotesize\textpm0.0} & 0.0\,{\footnotesize\textpm0.0} &  & 2.5\,{\footnotesize\textpm0.1} & 3.8\,{\footnotesize\textpm0.6} & \repeatedcell{3.8\,{\footnotesize\textpm0.6}} & 0.0\,{\footnotesize\textpm0.0} & 0.0\,{\footnotesize\textpm0.0} \\
SceneBot only$^{\dagger}$ & 37.6\,{\footnotesize\textpm0.2} & 42.6\,{\footnotesize\textpm1.2} & \repeatedcell{42.6\,{\footnotesize\textpm1.2}} & 0.0\,{\footnotesize\textpm0.0} & 35.9\,{\footnotesize\textpm1.0} &  & 35.3\,{\footnotesize\textpm0.8} & 39.6\,{\footnotesize\textpm0.2} & \repeatedcell{39.6\,{\footnotesize\textpm0.2}} & 0.0\,{\footnotesize\textpm0.0} & 42.6\,{\footnotesize\textpm0.6} \\
\addlinespace[2pt]
Privileged hard switch$^{\dagger}$ & 58.1\,{\footnotesize\textpm0.2} & 73.4\,{\footnotesize\textpm1.2} & \repeatedcell{73.4\,{\footnotesize\textpm1.2}} & 69.3\,{\footnotesize\textpm0.2} & 42.5\,{\footnotesize\textpm1.3} &  & 54.3\,{\footnotesize\textpm0.2} & 64.7\,{\footnotesize\textpm0.9} & \repeatedcell{64.7\,{\footnotesize\textpm0.9}} & 62.2\,{\footnotesize\textpm1.9} & 53.5\,{\footnotesize\textpm0.7} \\
Privileged weight blend & 58.5\,{\footnotesize\textpm0.3} & 72.5\,{\footnotesize\textpm0.2} & 5.8\,{\footnotesize\textpm1.0} & 71.4\,{\footnotesize\textpm0.9} & 41.3\,{\footnotesize\textpm1.1} &  & 54.5\,{\footnotesize\textpm1.2} & 65.5\,{\footnotesize\textpm1.5} & 6.4\,{\footnotesize\textpm1.4} & 63.3\,{\footnotesize\textpm0.6} & 55.3\,{\footnotesize\textpm1.1} \\
\addlinespace[2pt]
BAT~\citep{baek2026bat}$^{\dagger}$ & 33.4\,{\footnotesize\textpm1.1} & 49.7\,{\footnotesize\textpm0.8} & \repeatedcell{49.7\,{\footnotesize\textpm0.8}} & 60.3\,{\footnotesize\textpm0.2} & 25.5\,{\footnotesize\textpm0.9} &  & 31.4\,{\footnotesize\textpm0.7} & 47.1\,{\footnotesize\textpm1.2} & \repeatedcell{47.1\,{\footnotesize\textpm1.2}} & 49.1\,{\footnotesize\textpm1.1} & 26.4\,{\footnotesize\textpm0.3} \\
BAT + router$^{\dagger}$ & 39.9\,{\footnotesize\textpm0.8} & 56.0\,{\footnotesize\textpm0.7} & \repeatedcell{56.0\,{\footnotesize\textpm0.7}} & 59.9\,{\footnotesize\textpm0.5} & 26.7\,{\footnotesize\textpm0.7} &  & 35.7\,{\footnotesize\textpm0.5} & 49.7\,{\footnotesize\textpm0.7} & \repeatedcell{49.7\,{\footnotesize\textpm0.7}} & 48.3\,{\footnotesize\textpm0.8} & 29.5\,{\footnotesize\textpm1.0} \\
BAT + weights$^{\dagger}$ & 48.9\,{\footnotesize\textpm1.8} & 63.9\,{\footnotesize\textpm1.7} & 61.4\,{\footnotesize\textpm0.8} & 61.3\,{\footnotesize\textpm1.6} & 25.7\,{\footnotesize\textpm0.6} &  & 41.9\,{\footnotesize\textpm0.7} & 56.0\,{\footnotesize\textpm0.9} & 48.7\,{\footnotesize\textpm0.5} & 51.5\,{\footnotesize\textpm1.7} & 27.9\,{\footnotesize\textpm1.5} \\
SF + GPI~\citep{barreto2017successor}$^{\dagger}$ & 57.3\,{\footnotesize\textpm0.7} & 79.3\,{\footnotesize\textpm0.4} & 79.9\,{\footnotesize\textpm1.3} & 65.4\,{\footnotesize\textpm1.1} & 59.0\,{\footnotesize\textpm1.4} &  & 43.5\,{\footnotesize\textpm1.4} & 75.9\,{\footnotesize\textpm1.3} & 73.6\,{\footnotesize\textpm0.4} & 27.3\,{\footnotesize\textpm0.6} & 52.6\,{\footnotesize\textpm1.1} \\
Liu \& Hodgins~\citep{liu2017scheduler} (SONIC) & 6.1\,{\footnotesize\textpm0.4} & 8.7\,{\footnotesize\textpm0.2} & 8.9\,{\footnotesize\textpm0.4} & 0.1\,{\footnotesize\textpm0.1} & 0.1\,{\footnotesize\textpm0.1} &  & 5.7\,{\footnotesize\textpm0.0} & 7.7\,{\footnotesize\textpm0.1} & 7.5\,{\footnotesize\textpm0.2} & 0.1\,{\footnotesize\textpm0.1} & 0.1\,{\footnotesize\textpm0.1} \\
Liu \& Hodgins (HERO-S) & 13.9\,{\footnotesize\textpm0.2} & 14.8\,{\footnotesize\textpm0.8} & 14.5\,{\footnotesize\textpm0.3} & 42.5\,{\footnotesize\textpm0.6} & 1.2\,{\footnotesize\textpm0.2} &  & 11.8\,{\footnotesize\textpm0.3} & 13.8\,{\footnotesize\textpm0.9} & 13.8\,{\footnotesize\textpm0.9} & 35.4\,{\footnotesize\textpm0.6} & 1.1\,{\footnotesize\textpm0.3} \\
Liu \& Hodgins (GAC) & 2.6\,{\footnotesize\textpm0.2} & 3.0\,{\footnotesize\textpm0.5} & 2.7\,{\footnotesize\textpm0.6} & 0.0\,{\footnotesize\textpm0.0} & 0.0\,{\footnotesize\textpm0.0} &  & 2.5\,{\footnotesize\textpm0.1} & 2.5\,{\footnotesize\textpm0.1} & 2.7\,{\footnotesize\textpm0.4} & 0.0\,{\footnotesize\textpm0.0} & 0.1\,{\footnotesize\textpm0.1} \\
Liu \& Hodgins (SceneBot)$^{\dagger}$ & 33.5\,{\footnotesize\textpm0.5} & 41.9\,{\footnotesize\textpm1.1} & 44.4\,{\footnotesize\textpm0.6} & 0.0\,{\footnotesize\textpm0.0} & 33.1\,{\footnotesize\textpm0.4} &  & 30.5\,{\footnotesize\textpm0.5} & 37.9\,{\footnotesize\textpm0.9} & 38.9\,{\footnotesize\textpm0.6} & 0.0\,{\footnotesize\textpm0.0} & 39.4\,{\footnotesize\textpm0.3} \\
\addlinespace[2pt]
\referencerow
MATCHA & \textbf{77.8}\,{\footnotesize\textpm0.2} & \textbf{87.8}\,{\footnotesize\textpm0.8} & \textbf{85.9}\,{\footnotesize\textpm1.7} & \textbf{82.6}\,{\footnotesize\textpm1.7} & \textbf{73.5}\,{\footnotesize\textpm1.0} &  & \textbf{67.2}\,{\footnotesize\textpm0.4} & \textbf{84.6}\,{\footnotesize\textpm0.4} & \textbf{81.3}\,{\footnotesize\textpm1.6} & \textbf{66.8}\,{\footnotesize\textpm3.3} & \textbf{69.5}\,{\footnotesize\textpm1.0} \\
\midrule
Episodes, MATCHA & 1,140 & 622 & 622 & 591$^{\S}$ & 632 & &
1,140$^{\S}$ & 622 & 622 & 590$^{\S}$ & 632 \\
\bottomrule
\end{tabularx}
\par\vspace{4pt}
\parbox{\textwidth}{\footnotesize
Protocol follows Table~\ref{tab:nopush}. Bold marks the best value in
each column. Means $\pm$ sample standard deviations over three evaluation seeds. $^{\dagger}$: the original IsaacSim run used L4 GPUs and the two re-runs L40S GPUs. $^{\S}$: episodes differ between seeds (original run/re-runs): Box in IsaacSim 591/595/595; Long in MuJoCo 1,140/1,140/1,139; Box in MuJoCo 590/594/593.}
\end{table}

The weight-responsive external configurations receive the same
objective weights as MATCHA. All learned external configurations train on the same two-segment units as
MATCHA. Table~\ref{tab:nopush} keeps one BAT-style variant,
the one with objective-weight input; Table~\ref{tab:nopush_full} adds its router
and switcher-only forms.

\paragraph{BAT-style switching}
The switcher selects among our four frozen trackers every 0.2\,s from
recent robot state and the current reference, without rewinding. The router
variant adds the motion-token branch and familiarity router to the same
switcher. The weights variant instead adds the four current objective
weights and trains with randomized weights. Training uses behavior cloning
and PPO on our two-segment units and task reward in IsaacSim.

\paragraph{Successor features and GPI}
The policy library consists of committing to each frozen tracker. Every
0.2\,s, GPI selects the tracker with the highest value over library
policies, computed from successor features and the current and
one-second-ahead objective weights. It does not rewind.

\paragraph{Liu--Hodgins-style reference scheduling}
This baseline schedules a single tracker: a Q-network chooses every
0.2\,s among 61 reference offsets in $[-3,3]$\,s at 0.1\,s spacing and pays
3.6 raw reward units per out-of-order decision. We train one version for
each of the four trackers, all with our observations, learner, and update
schedule and the same action set and out-of-order penalty.
Tables~\ref{tab:nopush} and~\ref{tab:ho_baselines} show the SceneBot
version, which has the highest long-task completion of the four;
Table~\ref{tab:nopush_full} gives all four, and the push sets use the SONIC
version (Table~\ref{tab:push}).

\paragraph{Privileged weight blend}
The blend keeps all four trackers active and mixes their PD torques,
giving each tracker the sum of the objective weights that the capability table
routes to it: Posture to SONIC, Wrist to GAC, Object to \mbox{HERO-S}, and Global
to SceneBot on stair segments and to \mbox{HERO-S} elsewhere. Like the hard
switch, it needs the segment types and never rewinds.

\subsection{Test-Time Ablations}
\label{app:testtime}
These ablations change one setting of the frozen MATCHA network at test
time and rerun the test sets of
Tables~\ref{tab:nopush} and~\ref{tab:push} with the same starts. The interval conditions decide every 0.1,
0.4, or 1.0\,s; between decisions the active tracker is kept and the
reference pointer advances one frame per control step.
The rewind grids of 0.2, 0.5, and 1\,s restrict the offsets to multiples
of 10, 25, or 50 frames, and the 1\,s cap allows offsets of at most 50
frames in the original 5-frame steps. Each tracker-removal condition masks
the 31 actions of one tracker. Disallowed actions receive $-\infty$ before
the maximization. An episode that starts with a removed tracker hands over to the
best remaining action at its first decision, so the removed tracker never
acts. Under pushes we test the 0.4 and 1.0\,s intervals, the 0.2 and
0.5\,s grids, and the 1\,s cap; in MuJoCo, the two grid conditions cover
the even-numbered half of the push starts and are compared with the
default on the same half.

The hand-written tracker mask, tested without pushes, masks the
actions with the capability table of the privileged hard switch
(Table~\ref{tab:capability}). Let $a(g)$ be the tracker that the table
assigns to reference frame $g$. An action $(\pi_d,\rho_d)$ is allowed
only if $\pi_d=a(g)$ for some $g$ within 1\,s (50 frames) of its start
frame $p_d=\max(c_d-\rho_d,0)$ (Eq.~\eqref{eq:start_frame}), so both
neighboring trackers are allowed for 1\,s on each side of a segment boundary. Episodes start with the table's tracker for the first segment.
Like the hard switch, this mask needs the annotated segment boundaries and types.

Tables~\ref{tab:tt_nopush} and~\ref{tab:tt_push} compare each condition
with the default setting in the same seed. Differences are paired by episode over
the starts counted under both settings and tested as in
Appendix~\ref{app:selection}.

\begin{table*}[t]
\centering
\caption{Completion (\%) of MATCHA on the standard evaluation collections
(Table~\ref{tab:nopush}) under one-hot weights without pushes, with one
setting changed at test time; by default MATCHA decides every 0.2\,s and
may rewind up to 3\,s. Means $\pm$ sample standard deviations over three
evaluation seeds; $^{*}$: clear loss (exact paired McNemar test, $p<0.001$
in every seed; Table~\ref{tab:tt_nopush}); bold marks each column's best value.}
\label{tab:tt_main}
\comparisonstyle
\setlength{\tabcolsep}{3pt}
\begin{tabularx}{\textwidth}{p{1.62in}*{4}{N}p{0pt}*{4}{N}}
\toprule
\textbf{Condition / Task set} &
\multicolumn{4}{c}{\textbf{IsaacSim}} & &
\multicolumn{4}{c}{\textbf{MuJoCo}} \\
\cmidrule(lr){2-5}\cmidrule(l){7-10}
& \footnotesize Long & \footnotesize Handover & \footnotesize Box & \footnotesize Stairs & & \footnotesize Long & \footnotesize Handover & \footnotesize Box & \footnotesize Stairs \\
\midrule
\referencerow
MATCHA, decide every 0.2\,s & 77.8\,{\footnotesize\textpm0.2}\nosig & 87.8\,{\footnotesize\textpm0.8}\nosig & \textbf{82.6}\,{\footnotesize\textpm1.7}\nosig & 73.5\,{\footnotesize\textpm1.0}\nosig & & 67.2\,{\footnotesize\textpm0.4}\nosig & \textbf{84.6}\,{\footnotesize\textpm0.4}\nosig & \textbf{66.8}\,{\footnotesize\textpm3.3}\nosig & 69.5\,{\footnotesize\textpm1.0}\nosig \\
Decide every 1.0\,s & 65.1\,{\footnotesize\textpm1.2}\sig & 80.1\,{\footnotesize\textpm0.7}\sig & 74.6\,{\footnotesize\textpm1.2}\sig & 60.3\,{\footnotesize\textpm1.5}\sig & & 57.0\,{\footnotesize\textpm1.7}\sig & 77.6\,{\footnotesize\textpm0.6}\sig & 62.8\,{\footnotesize\textpm1.3}\nosig & 54.9\,{\footnotesize\textpm0.8}\sig \\
Without SONIC & 72.3\,{\footnotesize\textpm1.2}\nosig & 84.6\,{\footnotesize\textpm0.9}\nosig & 77.1\,{\footnotesize\textpm1.5}\nosig & 71.8\,{\footnotesize\textpm0.4}\nosig & & 57.4\,{\footnotesize\textpm1.3}\sig & 75.6\,{\footnotesize\textpm0.9}\sig & 62.1\,{\footnotesize\textpm2.4}\nosig & 68.5\,{\footnotesize\textpm1.3}\nosig \\
Without HERO-S & 41.4\,{\footnotesize\textpm0.7}\sig & 52.1\,{\footnotesize\textpm0.9}\sig & 0.5\,{\footnotesize\textpm0.3}\sig & 40.9\,{\footnotesize\textpm0.6}\sig & & 39.0\,{\footnotesize\textpm0.3}\sig & 42.6\,{\footnotesize\textpm1.1}\sig & 0.1\,{\footnotesize\textpm0.1}\sig & 45.4\,{\footnotesize\textpm0.6}\sig \\
Without GAC & \textbf{78.4}\,{\footnotesize\textpm0.7}\nosig & \textbf{88.3}\,{\footnotesize\textpm0.1}\nosig & 82.1\,{\footnotesize\textpm1.2}\nosig & \textbf{75.0}\,{\footnotesize\textpm1.0}\nosig & & \textbf{67.4}\,{\footnotesize\textpm0.9}\nosig & 84.0\,{\footnotesize\textpm0.4}\nosig & 66.4\,{\footnotesize\textpm1.8}\nosig & 69.5\,{\footnotesize\textpm1.1}\nosig \\
Without SceneBot & 20.9\,{\footnotesize\textpm0.1}\sig & 26.8\,{\footnotesize\textpm0.2}\sig & 58.3\,{\footnotesize\textpm1.4}\sig & 2.8\,{\footnotesize\textpm0.3}\sig & & 19.0\,{\footnotesize\textpm0.3}\sig & 26.0\,{\footnotesize\textpm0.7}\sig & 46.8\,{\footnotesize\textpm2.1}\sig & 1.2\,{\footnotesize\textpm0.2}\sig \\
Hand-written tracker mask & 62.9\,{\footnotesize\textpm0.4}\sig & 77.9\,{\footnotesize\textpm1.0}\sig & 81.9\,{\footnotesize\textpm0.4}\nosig & 69.4\,{\footnotesize\textpm1.2}\nosig & & 58.3\,{\footnotesize\textpm1.0}\sig & 70.0\,{\footnotesize\textpm0.6}\sig & 66.2\,{\footnotesize\textpm2.1}\nosig & \textbf{72.0}\,{\footnotesize\textpm0.3}\nosig \\
\bottomrule
\end{tabularx}
\end{table*}

\begin{table}[htbp]
\centering
\caption{Test-time changes to MATCHA without pushes on the standard
evaluation collections. Completion (\%)
and, in parentheses, the paired difference from MATCHA in percentage
points; $^{*}$: $p<0.001$ (exact paired test).}
\label{tab:tt_nopush}
\comparisonstyle
\setlength{\tabcolsep}{2.5pt}
\begin{tabularx}{\textwidth}{p{1.42in}*{5}{N}}
\toprule
Condition & \multicolumn{1}{c}{Long} & \multicolumn{1}{c}{\shortstack{Handover\\one-hot}} &
\multicolumn{1}{c}{\shortstack{Handover\\random}} & \multicolumn{1}{c}{Box} & \multicolumn{1}{c}{Stairs} \\
\midrule
\tablepanel{6}{IsaacSim}
\referencerow
MATCHA & 77.8{\scriptsize\,\textpm0.2}\hphantom{\enspace{\footnotesize($-$00.0{\scriptsize\,\textpm0.0})}}\nosig & 87.8{\scriptsize\,\textpm0.8}\hphantom{\enspace{\footnotesize($-$00.0{\scriptsize\,\textpm0.0})}}\nosig & 85.9{\scriptsize\,\textpm1.7}\hphantom{\enspace{\footnotesize($-$00.0{\scriptsize\,\textpm0.0})}}\nosig & 82.6{\scriptsize\,\textpm1.7}\hphantom{\enspace{\footnotesize($-$00.0{\scriptsize\,\textpm0.0})}}\nosig & 73.5{\scriptsize\,\textpm1.0}\hphantom{\enspace{\footnotesize($-$00.0{\scriptsize\,\textpm0.0})}}\nosig \\
Decide every 0.1\,s & 77.3{\scriptsize\,\textpm0.3}\enspace{\footnotesize\hphantom{0}($-$0.5{\scriptsize\,\textpm0.5})}\nosig & 87.1{\scriptsize\,\textpm1.4}\enspace{\footnotesize\hphantom{0}($-$0.7{\scriptsize\,\textpm0.6})}\nosig & 85.0{\scriptsize\,\textpm0.7}\enspace{\footnotesize\hphantom{0}($-$0.8{\scriptsize\,\textpm1.1})}\nosig & 81.7{\scriptsize\,\textpm2.2}\enspace{\footnotesize\hphantom{0}($-$0.9{\scriptsize\,\textpm0.9})}\nosig & 71.6{\scriptsize\,\textpm1.2}\enspace{\footnotesize\hphantom{0}($-$1.9{\scriptsize\,\textpm1.8})}\nosig \\
Decide every 0.4\,s & 77.1{\scriptsize\,\textpm0.6}\enspace{\footnotesize\hphantom{0}($-$0.7{\scriptsize\,\textpm0.8})}\nosig & 86.3{\scriptsize\,\textpm0.3}\enspace{\footnotesize\hphantom{0}($-$1.5{\scriptsize\,\textpm0.8})}\nosig & 87.0{\scriptsize\,\textpm0.8}\enspace{\footnotesize\hphantom{0}($+$1.1{\scriptsize\,\textpm1.7})}\nosig & 82.5{\scriptsize\,\textpm1.6}\enspace{\footnotesize\hphantom{0}($-$0.1{\scriptsize\,\textpm2.8})}\nosig & 71.4{\scriptsize\,\textpm0.1}\enspace{\footnotesize\hphantom{0}($-$2.1{\scriptsize\,\textpm1.0})}\nosig \\
Decide every 1.0\,s & 65.1{\scriptsize\,\textpm1.2}\enspace{\footnotesize($-$12.7{\scriptsize\,\textpm1.0})}\sig & 80.1{\scriptsize\,\textpm0.7}\enspace{\footnotesize\hphantom{0}($-$7.7{\scriptsize\,\textpm0.9})}\sig & 79.7{\scriptsize\,\textpm0.8}\enspace{\footnotesize\hphantom{0}($-$6.2{\scriptsize\,\textpm1.8})}\nosig & 74.6{\scriptsize\,\textpm1.2}\enspace{\footnotesize\hphantom{0}($-$8.0{\scriptsize\,\textpm0.7})}\sig & 60.3{\scriptsize\,\textpm1.5}\enspace{\footnotesize($-$13.2{\scriptsize\,\textpm2.4})}\sig \\
Rewind grid of 0.2\,s & 78.9{\scriptsize\,\textpm1.2}\enspace{\footnotesize\hphantom{0}($+$1.1{\scriptsize\,\textpm1.4})}\nosig & 87.9{\scriptsize\,\textpm0.7}\enspace{\footnotesize\hphantom{0}($+$0.2{\scriptsize\,\textpm1.1})}\nosig & 86.4{\scriptsize\,\textpm0.6}\enspace{\footnotesize\hphantom{0}($+$0.5{\scriptsize\,\textpm1.2})}\nosig & 82.7{\scriptsize\,\textpm1.6}\enspace{\footnotesize\hphantom{0}($+$0.1{\scriptsize\,\textpm0.8})}\nosig & 73.6{\scriptsize\,\textpm1.2}\enspace{\footnotesize\hphantom{0}($+$0.1{\scriptsize\,\textpm0.6})}\nosig \\
Rewind grid of 0.5\,s & 79.0{\scriptsize\,\textpm1.1}\enspace{\footnotesize\hphantom{0}($+$1.2{\scriptsize\,\textpm1.3})}\nosig & 86.8{\scriptsize\,\textpm0.8}\enspace{\footnotesize\hphantom{0}($-$1.0{\scriptsize\,\textpm1.3})}\nosig & 87.1{\scriptsize\,\textpm1.1}\enspace{\footnotesize\hphantom{0}($+$1.2{\scriptsize\,\textpm0.6})}\nosig & 82.7{\scriptsize\,\textpm2.0}\enspace{\footnotesize\hphantom{0}($+$0.1{\scriptsize\,\textpm0.6})}\nosig & 74.3{\scriptsize\,\textpm1.4}\enspace{\footnotesize\hphantom{0}($+$0.7{\scriptsize\,\textpm0.5})}\nosig \\
Rewind grid of 1\,s & 78.5{\scriptsize\,\textpm1.1}\enspace{\footnotesize\hphantom{0}($+$0.6{\scriptsize\,\textpm1.4})}\nosig & 88.9{\scriptsize\,\textpm0.7}\enspace{\footnotesize\hphantom{0}($+$1.1{\scriptsize\,\textpm1.0})}\nosig & 87.3{\scriptsize\,\textpm1.5}\enspace{\footnotesize\hphantom{0}($+$1.4{\scriptsize\,\textpm0.7})}\nosig & 83.0{\scriptsize\,\textpm1.8}\enspace{\footnotesize\hphantom{0}($+$0.4{\scriptsize\,\textpm0.5})}\nosig & 73.2{\scriptsize\,\textpm1.2}\enspace{\footnotesize\hphantom{0}($-$0.3{\scriptsize\,\textpm0.3})}\nosig \\
Rewinds $\leq$\,1\,s & 78.4{\scriptsize\,\textpm0.5}\enspace{\footnotesize\hphantom{0}($+$0.6{\scriptsize\,\textpm0.7})}\nosig & 87.6{\scriptsize\,\textpm0.1}\enspace{\footnotesize\hphantom{0}($-$0.2{\scriptsize\,\textpm0.8})}\nosig & 86.7{\scriptsize\,\textpm1.4}\enspace{\footnotesize\hphantom{0}($+$0.8{\scriptsize\,\textpm1.2})}\nosig & 82.7{\scriptsize\,\textpm1.9}\enspace{\footnotesize\hphantom{0}($+$0.1{\scriptsize\,\textpm0.6})}\nosig & 73.6{\scriptsize\,\textpm0.9}\enspace{\footnotesize\hphantom{0}($+$0.1{\scriptsize\,\textpm0.1})}\nosig \\
Without SONIC & 72.3{\scriptsize\,\textpm1.2}\enspace{\footnotesize\hphantom{0}($-$5.5{\scriptsize\,\textpm1.4})}\nosig & 84.6{\scriptsize\,\textpm0.9}\enspace{\footnotesize\hphantom{0}($-$3.2{\scriptsize\,\textpm0.9})}\nosig & 84.2{\scriptsize\,\textpm0.7}\enspace{\footnotesize\hphantom{0}($-$1.7{\scriptsize\,\textpm2.5})}\nosig & 77.1{\scriptsize\,\textpm1.5}\enspace{\footnotesize\hphantom{0}($-$5.5{\scriptsize\,\textpm1.0})}\nosig & 71.8{\scriptsize\,\textpm0.4}\enspace{\footnotesize\hphantom{0}($-$1.7{\scriptsize\,\textpm0.7})}\nosig \\
Without HERO-S & 41.4{\scriptsize\,\textpm0.7}\enspace{\footnotesize($-$36.4{\scriptsize\,\textpm0.8})}\sig & 52.1{\scriptsize\,\textpm0.9}\enspace{\footnotesize($-$35.6{\scriptsize\,\textpm0.2})}\sig & 50.7{\scriptsize\,\textpm0.7}\enspace{\footnotesize($-$35.2{\scriptsize\,\textpm2.3})}\sig & \hphantom{0}0.5{\scriptsize\,\textpm0.3}\enspace{\footnotesize($-$82.1{\scriptsize\,\textpm1.4})}\sig & 40.9{\scriptsize\,\textpm0.6}\enspace{\footnotesize($-$32.6{\scriptsize\,\textpm1.4})}\sig \\
Without GAC & 78.4{\scriptsize\,\textpm0.7}\enspace{\footnotesize\hphantom{0}($+$0.6{\scriptsize\,\textpm0.8})}\nosig & 88.3{\scriptsize\,\textpm0.1}\enspace{\footnotesize\hphantom{0}($+$0.5{\scriptsize\,\textpm0.9})}\nosig & 86.7{\scriptsize\,\textpm1.3}\enspace{\footnotesize\hphantom{0}($+$0.8{\scriptsize\,\textpm0.8})}\nosig & 82.1{\scriptsize\,\textpm1.2}\enspace{\footnotesize\hphantom{0}($-$0.5{\scriptsize\,\textpm0.5})}\nosig & 75.0{\scriptsize\,\textpm1.0}\enspace{\footnotesize\hphantom{0}($+$1.5{\scriptsize\,\textpm0.8})}\nosig \\
Without SceneBot & 20.9{\scriptsize\,\textpm0.1}\enspace{\footnotesize($-$56.9{\scriptsize\,\textpm0.2})}\sig & 26.8{\scriptsize\,\textpm0.2}\enspace{\footnotesize($-$60.9{\scriptsize\,\textpm0.6})}\sig & 27.1{\scriptsize\,\textpm0.5}\enspace{\footnotesize($-$58.8{\scriptsize\,\textpm1.3})}\sig & 58.3{\scriptsize\,\textpm1.4}\enspace{\footnotesize($-$23.2{\scriptsize\,\textpm1.4})}\sig & \hphantom{0}2.8{\scriptsize\,\textpm0.3}\enspace{\footnotesize($-$70.7{\scriptsize\,\textpm1.2})}\sig \\
Hand-written tracker mask & 62.9{\scriptsize\,\textpm0.4}\enspace{\footnotesize($-$14.9{\scriptsize\,\textpm0.3})}\sig & 77.9{\scriptsize\,\textpm1.0}\enspace{\footnotesize\hphantom{0}($-$9.9{\scriptsize\,\textpm0.4})}\sig & 77.0{\scriptsize\,\textpm0.9}\enspace{\footnotesize\hphantom{0}($-$8.9{\scriptsize\,\textpm2.2})}\sig & 81.9{\scriptsize\,\textpm0.4}\enspace{\footnotesize\hphantom{0}($-$0.7{\scriptsize\,\textpm1.9})}\nosig & 69.4{\scriptsize\,\textpm1.2}\enspace{\footnotesize\hphantom{0}($-$4.1{\scriptsize\,\textpm2.1})}\nosig \\
\addlinespace[6pt]
\tablepanel{6}{MuJoCo}
\referencerow
MATCHA & 67.2{\scriptsize\,\textpm0.4}\hphantom{\enspace{\footnotesize($-$00.0{\scriptsize\,\textpm0.0})}}\nosig & 84.6{\scriptsize\,\textpm0.4}\hphantom{\enspace{\footnotesize($-$00.0{\scriptsize\,\textpm0.0})}}\nosig & 81.3{\scriptsize\,\textpm1.6}\hphantom{\enspace{\footnotesize($-$00.0{\scriptsize\,\textpm0.0})}}\nosig & 66.8{\scriptsize\,\textpm3.3}\hphantom{\enspace{\footnotesize($-$00.0{\scriptsize\,\textpm0.0})}}\nosig & 69.5{\scriptsize\,\textpm1.0}\hphantom{\enspace{\footnotesize($-$00.0{\scriptsize\,\textpm0.0})}}\nosig \\
Decide every 0.1\,s & 67.9{\scriptsize\,\textpm1.4}\enspace{\footnotesize\hphantom{0}($+$0.7{\scriptsize\,\textpm1.1})}\nosig & 84.2{\scriptsize\,\textpm0.1}\enspace{\footnotesize\hphantom{0}($-$0.4{\scriptsize\,\textpm0.4})}\nosig & 79.6{\scriptsize\,\textpm0.5}\enspace{\footnotesize\hphantom{0}($-$1.7{\scriptsize\,\textpm1.5})}\nosig & 66.7{\scriptsize\,\textpm1.6}\enspace{\footnotesize\hphantom{0}($-$0.1{\scriptsize\,\textpm2.2})}\nosig & 68.0{\scriptsize\,\textpm1.1}\enspace{\footnotesize\hphantom{0}($-$1.5{\scriptsize\,\textpm2.0})}\nosig \\
Decide every 0.4\,s & 64.1{\scriptsize\,\textpm1.3}\enspace{\footnotesize\hphantom{0}($-$3.0{\scriptsize\,\textpm0.9})}\nosig & 84.1{\scriptsize\,\textpm0.9}\enspace{\footnotesize\hphantom{0}($-$0.4{\scriptsize\,\textpm1.3})}\nosig & 82.7{\scriptsize\,\textpm1.3}\enspace{\footnotesize\hphantom{0}($+$1.4{\scriptsize\,\textpm1.5})}\nosig & 67.0{\scriptsize\,\textpm2.1}\enspace{\footnotesize\hphantom{0}($+$0.2{\scriptsize\,\textpm1.3})}\nosig & 68.4{\scriptsize\,\textpm0.6}\enspace{\footnotesize\hphantom{0}($-$1.1{\scriptsize\,\textpm0.5})}\nosig \\
Decide every 1.0\,s & 57.0{\scriptsize\,\textpm1.7}\enspace{\footnotesize($-$10.2{\scriptsize\,\textpm2.0})}\sig & 77.6{\scriptsize\,\textpm0.6}\enspace{\footnotesize\hphantom{0}($-$7.0{\scriptsize\,\textpm0.6})}\sig & 76.8{\scriptsize\,\textpm0.1}\enspace{\footnotesize\hphantom{0}($-$4.5{\scriptsize\,\textpm1.7})}\nosig & 62.8{\scriptsize\,\textpm1.3}\enspace{\footnotesize\hphantom{0}($-$4.0{\scriptsize\,\textpm2.8})}\nosig & 54.9{\scriptsize\,\textpm0.8}\enspace{\footnotesize($-$14.6{\scriptsize\,\textpm0.9})}\sig \\
Rewind grid of 0.2\,s & 68.0{\scriptsize\,\textpm0.6}\enspace{\footnotesize\hphantom{0}($+$0.8{\scriptsize\,\textpm0.7})}\nosig & 84.4{\scriptsize\,\textpm0.2}\enspace{\footnotesize\hphantom{0}($-$0.2{\scriptsize\,\textpm0.3})}\nosig & 81.5{\scriptsize\,\textpm1.3}\enspace{\footnotesize\hphantom{0}($+$0.2{\scriptsize\,\textpm0.3})}\nosig & 66.2{\scriptsize\,\textpm2.5}\enspace{\footnotesize\hphantom{0}($-$0.6{\scriptsize\,\textpm0.9})}\nosig & 69.6{\scriptsize\,\textpm0.8}\enspace{\footnotesize\hphantom{0}($+$0.2{\scriptsize\,\textpm0.2})}\nosig \\
Rewind grid of 0.5\,s & 67.5{\scriptsize\,\textpm0.6}\enspace{\footnotesize\hphantom{0}($+$0.4{\scriptsize\,\textpm0.4})}\nosig & 84.0{\scriptsize\,\textpm0.1}\enspace{\footnotesize\hphantom{0}($-$0.5{\scriptsize\,\textpm0.4})}\nosig & 81.6{\scriptsize\,\textpm0.6}\enspace{\footnotesize\hphantom{0}($+$0.3{\scriptsize\,\textpm1.1})}\nosig & 66.4{\scriptsize\,\textpm2.9}\enspace{\footnotesize\hphantom{0}($-$0.5{\scriptsize\,\textpm0.4})}\nosig & 69.4{\scriptsize\,\textpm1.3}\enspace{\footnotesize\hphantom{0}($-$0.1{\scriptsize\,\textpm0.6})}\nosig \\
Rewind grid of 1\,s & 67.7{\scriptsize\,\textpm0.9}\enspace{\footnotesize\hphantom{0}($+$0.6{\scriptsize\,\textpm0.7})}\nosig & 84.4{\scriptsize\,\textpm0.3}\enspace{\footnotesize\hphantom{0}($-$0.2{\scriptsize\,\textpm0.2})}\nosig & 81.6{\scriptsize\,\textpm1.1}\enspace{\footnotesize\hphantom{0}($+$0.3{\scriptsize\,\textpm0.5})}\nosig & 66.3{\scriptsize\,\textpm2.8}\enspace{\footnotesize\hphantom{0}($-$0.5{\scriptsize\,\textpm0.5})}\nosig & 69.3{\scriptsize\,\textpm1.2}\enspace{\footnotesize\hphantom{0}($-$0.2{\scriptsize\,\textpm0.6})}\nosig \\
Rewinds $\leq$\,1\,s & 67.6{\scriptsize\,\textpm0.6}\enspace{\footnotesize\hphantom{0}($+$0.4{\scriptsize\,\textpm0.3})}\nosig & 84.4{\scriptsize\,\textpm0.3}\enspace{\footnotesize\hphantom{0}($-$0.2{\scriptsize\,\textpm0.3})}\nosig & 81.0{\scriptsize\,\textpm1.5}\enspace{\footnotesize\hphantom{0}($-$0.3{\scriptsize\,\textpm0.5})}\nosig & 66.9{\scriptsize\,\textpm3.2}\enspace{\footnotesize\hphantom{0}($+$0.1{\scriptsize\,\textpm0.1})}\nosig & 69.5{\scriptsize\,\textpm1.1}\enspace{\footnotesize\hphantom{$+$0}(0.0{\scriptsize\,\textpm0.2})}\nosig \\
Without SONIC & 57.4{\scriptsize\,\textpm1.3}\enspace{\footnotesize\hphantom{0}($-$9.7{\scriptsize\,\textpm1.1})}\sig & 75.6{\scriptsize\,\textpm0.9}\enspace{\footnotesize\hphantom{0}($-$9.0{\scriptsize\,\textpm1.3})}\sig & 74.2{\scriptsize\,\textpm2.4}\enspace{\footnotesize\hphantom{0}($-$7.1{\scriptsize\,\textpm3.8})}\nosig & 62.1{\scriptsize\,\textpm2.4}\enspace{\footnotesize\hphantom{0}($-$4.7{\scriptsize\,\textpm2.0})}\nosig & 68.5{\scriptsize\,\textpm1.3}\enspace{\footnotesize\hphantom{0}($-$1.0{\scriptsize\,\textpm0.7})}\nosig \\
Without HERO-S & 39.0{\scriptsize\,\textpm0.3}\enspace{\footnotesize($-$28.1{\scriptsize\,\textpm0.6})}\sig & 42.6{\scriptsize\,\textpm1.1}\enspace{\footnotesize($-$42.0{\scriptsize\,\textpm1.5})}\sig & 40.2{\scriptsize\,\textpm0.9}\enspace{\footnotesize($-$41.1{\scriptsize\,\textpm2.2})}\sig & \hphantom{0}0.1{\scriptsize\,\textpm0.1}\enspace{\footnotesize($-$66.7{\scriptsize\,\textpm3.3})}\sig & 45.4{\scriptsize\,\textpm0.6}\enspace{\footnotesize($-$24.1{\scriptsize\,\textpm0.9})}\sig \\
Without GAC & 67.4{\scriptsize\,\textpm0.9}\enspace{\footnotesize\hphantom{0}($+$0.2{\scriptsize\,\textpm0.7})}\nosig & 84.0{\scriptsize\,\textpm0.4}\enspace{\footnotesize\hphantom{0}($-$0.6{\scriptsize\,\textpm0.6})}\nosig & 81.4{\scriptsize\,\textpm1.5}\enspace{\footnotesize\hphantom{0}($+$0.1{\scriptsize\,\textpm0.4})}\nosig & 66.4{\scriptsize\,\textpm1.8}\enspace{\footnotesize\hphantom{0}($-$0.5{\scriptsize\,\textpm1.5})}\nosig & 69.5{\scriptsize\,\textpm1.1}\enspace{\footnotesize\hphantom{$+$0}(0.0{\scriptsize\,\textpm0.9})}\nosig \\
Without SceneBot & 19.0{\scriptsize\,\textpm0.3}\enspace{\footnotesize($-$48.1{\scriptsize\,\textpm0.6})}\sig & 26.0{\scriptsize\,\textpm0.7}\enspace{\footnotesize($-$58.5{\scriptsize\,\textpm0.3})}\sig & 25.7{\scriptsize\,\textpm0.7}\enspace{\footnotesize($-$55.6{\scriptsize\,\textpm1.2})}\sig & 46.8{\scriptsize\,\textpm2.1}\enspace{\footnotesize($-$19.1{\scriptsize\,\textpm1.0})}\sig & \hphantom{0}1.2{\scriptsize\,\textpm0.2}\enspace{\footnotesize($-$68.2{\scriptsize\,\textpm0.8})}\sig \\
Hand-written tracker mask & 58.3{\scriptsize\,\textpm1.0}\enspace{\footnotesize\hphantom{0}($-$8.9{\scriptsize\,\textpm1.4})}\sig & 70.0{\scriptsize\,\textpm0.6}\enspace{\footnotesize($-$14.6{\scriptsize\,\textpm0.9})}\sig & 68.5{\scriptsize\,\textpm0.6}\enspace{\footnotesize($-$12.8{\scriptsize\,\textpm1.1})}\sig & 66.2{\scriptsize\,\textpm2.1}\enspace{\footnotesize\hphantom{0}($-$0.6{\scriptsize\,\textpm1.2})}\nosig & 72.0{\scriptsize\,\textpm0.3}\enspace{\footnotesize\hphantom{0}($+$2.5{\scriptsize\,\textpm1.0})}\nosig \\
\midrule
Episodes, MATCHA & 1,140 / 1,140$^{\S}$ & 622 / 622 & 622 / 622 & 591$^{\S}$ / 590$^{\S}$ & 632 / 632 \\
\bottomrule
\end{tabularx}
\par\vspace{4pt}
\parbox{\textwidth}{\footnotesize
MATCHA decides every 0.2\,s and may rewind up to 3\,s in steps of
0.1\,s. Each condition excludes its own numerically exploded episodes;
differences pair the episodes counted under both conditions.
Values are means $\pm$ sample standard deviations over three evaluation seeds (the original run and two re-runs with new start perturbations and noise seeds).
Differences are means $\pm$ standard deviations of the per-seed paired differences; $^{*}$: $p<0.001$ in the exact paired test in each of the three seeds. $^{\S}$: episodes differ between seeds as in Table~\ref{tab:nopush_full}.}
\end{table}

\providecommand{\diffstack}[2]{\begin{tabular}[t]{@{}r@{}}#1\\[-1pt]{\footnotesize#2}\end{tabular}}
\begin{table}[htbp]
\centering
\caption{Test-time changes to MATCHA under backward pushes (push sets defined
in Appendix~\ref{app:push_sets}). Completion
(\%) and, below it in parentheses, the paired difference from MATCHA in
percentage points; $^{*}$: $p<0.001$ (exact paired test).}
\label{tab:tt_push}
\comparisonstyle
\begin{tabularx}{\textwidth}{p{1.95in}*{6}{N}}
\toprule
& \multicolumn{3}{c}{Original chains} & \multicolumn{3}{c}{New combinations} \\
\cmidrule(lr){2-4}\cmidrule(l){5-7}
Condition & \multicolumn{1}{c}{\shortstack{Stairs\\2.0}} & \multicolumn{1}{c}{\shortstack{Stairs\\2.5}} &
\multicolumn{1}{c}{\shortstack{Dance\\2.0}} & \multicolumn{1}{c}{\shortstack{Stairs\\2.0}} &
\multicolumn{1}{c}{\shortstack{Stairs\\2.5}} & \multicolumn{1}{c}{\shortstack{Dance\\2.0}} \\
\midrule
\tablepanel{7}{IsaacSim}
\referencerow
MATCHA & 40.4\,{\footnotesize\textpm3.1}\nosig & 21.1\,{\footnotesize\textpm1.2}\nosig & 54.5\,{\footnotesize\textpm1.1}\nosig & 34.1\,{\footnotesize\textpm0.7}\nosig & 18.8\,{\footnotesize\textpm0.3}\nosig & 50.6\,{\footnotesize\textpm1.3}\nosig \\
Decide every 0.4\,s & \diffstack{41.3\,{\footnotesize\textpm2.6}\nosig}{($+$0.9\,\textpm\,0.7)\nosig} & \diffstack{17.7\,{\footnotesize\textpm0.7}\nosig}{($-$3.4\,\textpm\,0.8)\nosig} & \diffstack{52.5\,{\footnotesize\textpm0.4}\nosig}{($-$1.6\,\textpm\,1.6)\nosig} & \diffstack{32.2\,{\footnotesize\textpm1.2}\nosig}{($-$1.9\,\textpm\,1.7)\nosig} & \diffstack{17.8\,{\footnotesize\textpm0.6}\nosig}{($-$1.1\,\textpm\,0.6)\nosig} & \diffstack{47.7\,{\footnotesize\textpm1.3}\nosig}{($-$2.7\,\textpm\,2.3)\nosig} \\
Decide every 1.0\,s & \diffstack{25.3\,{\footnotesize\textpm2.6}\sig}{($-$15.1\,\textpm\,1.5)\nosig} & \diffstack{8.5\,{\footnotesize\textpm1.4}\sig}{($-$12.6\,\textpm\,0.6)\nosig} & \diffstack{43.7\,{\footnotesize\textpm1.4}\sig}{($-$10.9\,\textpm\,0.8)\nosig} & \diffstack{25.8\,{\footnotesize\textpm1.0}\sig}{($-$8.4\,\textpm\,1.3)\nosig} & \diffstack{11.6\,{\footnotesize\textpm0.9}\sig}{($-$7.4\,\textpm\,0.9)\nosig} & \diffstack{35.1\,{\footnotesize\textpm1.4}\sig}{($-$15.6\,\textpm\,1.2)\nosig} \\
Rewind grid of 0.2\,s & \diffstack{40.9\,{\footnotesize\textpm3.1}\nosig}{($+$0.5\,\textpm\,0.5)\nosig} & \diffstack{20.6\,{\footnotesize\textpm1.1}\nosig}{($-$0.5\,\textpm\,0.1)\nosig} & \diffstack{55.2\,{\footnotesize\textpm1.3}\nosig}{($+$0.8\,\textpm\,1.6)\nosig} & \diffstack{35.1\,{\footnotesize\textpm0.6}\nosig}{($+$0.8\,\textpm\,1.2)\nosig} & \diffstack{20.6\,{\footnotesize\textpm1.7}\nosig}{($+$1.8\,\textpm\,1.6)\nosig} & \diffstack{49.7\,{\footnotesize\textpm2.2}\nosig}{($-$0.8\,\textpm\,1.0)\nosig} \\
Rewind grid of 0.5\,s & \diffstack{41.6\,{\footnotesize\textpm1.7}\nosig}{($+$1.2\,\textpm\,1.9)\nosig} & \diffstack{21.5\,{\footnotesize\textpm0.9}\nosig}{($+$0.4\,\textpm\,0.3)\nosig} & \diffstack{57.7\,{\footnotesize\textpm0.7}\nosig}{($+$3.3\,\textpm\,0.3)\nosig} & \diffstack{33.4\,{\footnotesize\textpm1.5}\nosig}{($-$0.9\,\textpm\,1.4)\nosig} & \diffstack{21.3\,{\footnotesize\textpm0.2}\nosig}{($+$2.5\,\textpm\,0.1)\nosig} & \diffstack{52.4\,{\footnotesize\textpm1.2}\nosig}{($+$1.8\,\textpm\,0.3)\nosig} \\
Rewinds $\leq$\,1\,s & \diffstack{36.3\,{\footnotesize\textpm0.9}\nosig}{($-$4.2\,\textpm\,2.3)\nosig} & \diffstack{14.3\,{\footnotesize\textpm1.1}\sig}{($-$6.8\,\textpm\,0.8)\nosig} & \diffstack{50.0\,{\footnotesize\textpm3.0}\nosig}{($-$4.4\,\textpm\,2.0)\nosig} & \diffstack{29.3\,{\footnotesize\textpm0.9}\nosig}{($-$4.8\,\textpm\,1.6)\nosig} & \diffstack{12.4\,{\footnotesize\textpm0.8}\sig}{($-$6.4\,\textpm\,0.9)\nosig} & \diffstack{47.0\,{\footnotesize\textpm0.7}\nosig}{($-$3.5\,\textpm\,1.8)\nosig} \\
\addlinespace[6pt]
\tablepanel{7}{MuJoCo}
\referencerow
MATCHA & 30.3\,{\footnotesize\textpm1.2}\nosig & 17.0\,{\footnotesize\textpm0.5}\nosig & 43.2\,{\footnotesize\textpm1.7}\nosig & 21.2\,{\footnotesize\textpm0.6}\nosig & 12.3\,{\footnotesize\textpm0.3}\nosig & 41.8\,{\footnotesize\textpm3.2}\nosig \\
MATCHA (even starts) & 28.6\,{\footnotesize\textpm1.5}\nosig & 17.3\,{\footnotesize\textpm0.5}\nosig & 43.9\,{\footnotesize\textpm2.5}\nosig & 20.4\,{\footnotesize\textpm0.3}\nosig & 12.4\,{\footnotesize\textpm1.5}\nosig & 41.5\,{\footnotesize\textpm3.1}\nosig \\
Decide every 0.4\,s & \diffstack{28.0\,{\footnotesize\textpm1.2}\nosig}{($-$2.3\,\textpm\,1.3)\nosig} & \diffstack{13.4\,{\footnotesize\textpm0.2}\nosig}{($-$3.6\,\textpm\,0.7)\nosig} & \diffstack{41.1\,{\footnotesize\textpm1.0}\nosig}{($-$2.1\,\textpm\,0.5)\nosig} & \diffstack{19.9\,{\footnotesize\textpm1.0}\nosig}{($-$1.3\,\textpm\,0.3)\nosig} & \diffstack{10.6\,{\footnotesize\textpm0.7}\nosig}{($-$1.6\,\textpm\,1.1)\nosig} & \diffstack{39.9\,{\footnotesize\textpm0.4}\nosig}{($-$1.9\,\textpm\,3.1)\nosig} \\
Decide every 1.0\,s & \diffstack{18.0\,{\footnotesize\textpm0.2}\sig}{($-$12.2\,\textpm\,1.4)\nosig} & \diffstack{7.0\,{\footnotesize\textpm1.0}\sig}{($-$10.0\,\textpm\,0.6)\nosig} & \diffstack{36.9\,{\footnotesize\textpm1.4}\nosig}{($-$6.5\,\textpm\,2.5)\nosig} & \diffstack{15.3\,{\footnotesize\textpm1.8}\nosig}{($-$6.0\,\textpm\,2.0)\nosig} & \diffstack{7.7\,{\footnotesize\textpm0.7}\nosig}{($-$4.8\,\textpm\,0.5)\nosig} & \diffstack{29.0\,{\footnotesize\textpm1.5}\sig}{($-$12.9\,\textpm\,2.0)\nosig} \\
Rewind grid of 0.2\,s (even starts) & \diffstack{28.5\,{\footnotesize\textpm2.1}\nosig}{($-$0.1\,\textpm\,0.8)\nosig} & \diffstack{17.7\,{\footnotesize\textpm1.6}\nosig}{($+$0.4\,\textpm\,1.6)\nosig} & \diffstack{45.7\,{\footnotesize\textpm2.2}\nosig}{($+$1.9\,\textpm\,0.7)\nosig} & \diffstack{22.1\,{\footnotesize\textpm1.6}\nosig}{($+$1.7\,\textpm\,1.5)\nosig} & \diffstack{13.6\,{\footnotesize\textpm0.2}\nosig}{($+$1.3\,\textpm\,1.2)\nosig} & \diffstack{40.8\,{\footnotesize\textpm2.9}\nosig}{($-$0.6\,\textpm\,1.2)\nosig} \\
Rewind grid of 0.5\,s (even starts) & \diffstack{28.8\,{\footnotesize\textpm1.6}\nosig}{($+$0.1\,\textpm\,1.2)\nosig} & \diffstack{16.4\,{\footnotesize\textpm2.0}\nosig}{($-$0.9\,\textpm\,1.8)\nosig} & \diffstack{47.9\,{\footnotesize\textpm1.8}\nosig}{($+$4.0\,\textpm\,0.9)\nosig} & \diffstack{20.8\,{\footnotesize\textpm2.0}\nosig}{($+$0.6\,\textpm\,1.7)\nosig} & \diffstack{12.6\,{\footnotesize\textpm0.4}\nosig}{($+$0.3\,\textpm\,1.0)\nosig} & \diffstack{43.9\,{\footnotesize\textpm2.1}\nosig}{($+$2.4\,\textpm\,2.1)\nosig} \\
Rewinds $\leq$\,1\,s & \diffstack{27.2\,{\footnotesize\textpm1.3}\nosig}{($-$3.1\,\textpm\,0.4)\nosig} & \diffstack{10.7\,{\footnotesize\textpm0.4}\sig}{($-$6.3\,\textpm\,0.2)\nosig} & \diffstack{36.6\,{\footnotesize\textpm0.8}\nosig}{($-$6.6\,\textpm\,1.6)\nosig} & \diffstack{17.1\,{\footnotesize\textpm0.6}\nosig}{($-$4.2\,\textpm\,0.4)\nosig} & \diffstack{6.6\,{\footnotesize\textpm1.1}\sig}{($-$5.7\,\textpm\,1.0)\nosig} & \diffstack{37.4\,{\footnotesize\textpm2.2}\nosig}{($-$4.4\,\textpm\,1.0)\nosig} \\
\midrule
Episodes, MATCHA & 512 / 512 & 512 / 512 & 616$^{\S}$ / 601$^{\S}$ & 834$^{\S}$ / 810$^{\S}$ & 833$^{\S}$ / 810$^{\S}$ & 630$^{\S}$ / 608$^{\S}$ \\
\bottomrule
\end{tabularx}
\par\vspace{4pt}
\parbox{\textwidth}{\footnotesize
Velocities are in m/s; the push precedes the first stair ascent or falls
within the first dance segment, as in Table~\ref{tab:push}. In MuJoCo, the
rows marked ``even starts'' use the even-numbered half of the starts and
are compared with MATCHA on that half.
Values are means $\pm$ sample standard deviations over three evaluation seeds (the original run and two re-runs with new start perturbations and noise seeds).
Differences are means $\pm$ standard deviations of the per-seed paired differences; $^{*}$: $p<0.001$ in the exact paired test in each of the three seeds. $^{\S}$: episodes differ between seeds as in Table~\ref{tab:push}.}
\end{table}

\paragraph{Wrist precision without GAC}
Removing GAC changes completion by $-0.6$ to $+1.5$ points, with no clear
cell. To measure its effect on precision in the original run, we pair every tabletop
hand-motion segment of the default run with the same segment of the run
without GAC, over the one-hot cells of Table~\ref{tab:nopush}: both
long-task collections, the one-hot Handover set, Box, and Stairs, 1,718
segments per simulator. In both simulators, GAC executes 84\% of the
control steps of these segments in the default run, and \mbox{HERO-S} executes
99\% of them when GAC is removed. Errors follow the common-completion
protocol of Table~\ref{tab:weights_survivor} and scores follow
Eq.~\eqref{eq:intervention_score}. On the 1,580 IsaacSim and 1,499 MuJoCo
segments completed in both runs, wrist orientation error rises from
$3.2^\circ$ to $7.9^\circ$ and from $3.4^\circ$ to $7.9^\circ$. Over all
1,718 segments, the wrist score falls from 0.622 to 0.411 and from 0.573 to
0.386. Fewer than 1\% of the segments fail within the segment in either
run, and the two runs leave similar numbers of segments unreached (113 and
104 in IsaacSim, 203 in each MuJoCo run), so the lower score reflects
precision rather than additional failures.

\subsection{Additional Weight Interventions}
\label{app:weight_interventions}
For Table~\ref{tab:weights_full}, differences pair assignments on the same
target within a seed, and SE is the sample standard deviation of the
differences divided by $\sqrt{n}$. The original objective has the highest
mean in five of eight group--simulator rows. In each seed, of the 24
comparisons with other objectives, 14--16 favor the original objective by
more than two SE, one favors the other objective, five to seven are within
two SE, and two are exactly equal. For dance, Posture has on average 1.0
and 2.7 within-target failures in 250 attempts per simulator, against 5.3
and 16.0 under Global. For box carrying, \mbox{HERO-S} keeps 98--100\% of control,
and every Object-versus-alternative score difference is within two paired
SE or exactly zero in every seed.
\begin{table}[htbp]
\centering
\caption{Full one-segment intervention scores ($0$--$1$, $\uparrow$).
Each row is scored under its segment's original objective.
Bold marks the highest mean.
Means $\pm$ sample standard deviations over three evaluation seeds.}
\label{tab:weights_full}
\small
\setlength{\tabcolsep}{8pt}
\renewcommand{\arraystretch}{1.12}
\begin{tabular}{@{}lrrrr@{}}
\toprule
& \multicolumn{4}{c}{Assigned one-hot objective} \\
\cmidrule(lr){2-5}
Segment (original objective) & Global & Posture & Wrist & Object \\
\midrule
\tablegroup{5}{IsaacSim}
Locomotion (Global) & \textbf{0.743}\,{\footnotesize\textpm0.001} & 0.724\,{\footnotesize\textpm0.005} & 0.711\,{\footnotesize\textpm0.005} & 0.728\,{\footnotesize\textpm0.004} \\
Dance (Posture) & \textbf{0.558}\,{\footnotesize\textpm0.002} & 0.546\,{\footnotesize\textpm0.002} & 0.519\,{\footnotesize\textpm0.003} & 0.539\,{\footnotesize\textpm0.002} \\
Tabletop hand motion (Wrist) & 0.382\,{\footnotesize\textpm0.010} & 0.345\,{\footnotesize\textpm0.018} & \textbf{0.620}\,{\footnotesize\textpm0.022} & 0.368\,{\footnotesize\textpm0.014} \\
Box carry (Object) & 0.315\,{\footnotesize\textpm0.025} & 0.309\,{\footnotesize\textpm0.013} & 0.303\,{\footnotesize\textpm0.014} & \textbf{0.316}\,{\footnotesize\textpm0.022} \\
\addlinespace[6pt]
\tablegroup{5}{MuJoCo}
Locomotion (Global) & \textbf{0.712}\,{\footnotesize\textpm0.006} & 0.696\,{\footnotesize\textpm0.003} & 0.693\,{\footnotesize\textpm0.007} & 0.703\,{\footnotesize\textpm0.005} \\
Dance (Posture) & \textbf{0.540}\,{\footnotesize\textpm0.002} & 0.537\,{\footnotesize\textpm0.002} & 0.494\,{\footnotesize\textpm0.002} & 0.528\,{\footnotesize\textpm0.003} \\
Tabletop hand motion (Wrist) & 0.340\,{\footnotesize\textpm0.008} & 0.309\,{\footnotesize\textpm0.002} & \textbf{0.516}\,{\footnotesize\textpm0.044} & 0.320\,{\footnotesize\textpm0.010} \\
Box carry (Object) & 0.203\,{\footnotesize\textpm0.003} & 0.203\,{\footnotesize\textpm0.003} & \textbf{0.204}\,{\footnotesize\textpm0.003} & 0.203\,{\footnotesize\textpm0.003} \\
\bottomrule
\end{tabular}
\end{table}

\begin{table}[t]
\centering
\caption{Failures in the one-segment interventions of Table~\ref{tab:weights_full}.
Rates (\%, $\downarrow$) retain all $n$ attempts per assignment.
Bold marks the lowest rate in each row and failure category; ties are
not marked.}
\label{tab:segment_failures}
\small
\setlength{\tabcolsep}{4pt}
\renewcommand{\arraystretch}{1.10}
\begin{tabular*}{\textwidth}{@{\extracolsep{\fill}}lrrrrr@{\hspace{1.5em}}rrrr@{}}
\toprule
& & \multicolumn{4}{c}{Within target segment}
& \multicolumn{4}{c}{Whole episode} \\
\cmidrule(lr){3-6}\cmidrule(lr){7-10}
Segment (original objective) & $n$ & Global & Posture & Wrist & Object
& Global & Posture & Wrist & Object \\
\midrule
\tablegroup{10}{IsaacSim}
Locomotion (Global) & 289 & \textbf{5.1}\,{\footnotesize\textpm0.7} & 7.6\,{\footnotesize\textpm1.2} & 7.6\,{\footnotesize\textpm0.9} & 6.1\,{\footnotesize\textpm0.7} & \textbf{14.1}\,{\footnotesize\textpm0.2} & 16.1\,{\footnotesize\textpm2.2} & 17.6\,{\footnotesize\textpm0.6} & 15.9\,{\footnotesize\textpm0.3} \\
Dance (Posture) & 250 & 2.1\,{\footnotesize\textpm0.5} & \textbf{0.4}\,{\footnotesize\textpm0.4} & 2.3\,{\footnotesize\textpm0.8} & 0.5\,{\footnotesize\textpm0.6} & 10.7\,{\footnotesize\textpm0.8} & 9.9\,{\footnotesize\textpm0.6} & \textbf{9.5}\,{\footnotesize\textpm2.3} & 10.4\,{\footnotesize\textpm1.8} \\
Tabletop hand motion (Wrist) & 40 & 0.0\,{\footnotesize\textpm0.0} & 0.0\,{\footnotesize\textpm0.0} & 0.0\,{\footnotesize\textpm0.0} & 0.0\,{\footnotesize\textpm0.0} & 9.2\,{\footnotesize\textpm3.8} & 5.8\,{\footnotesize\textpm1.4} & 5.8\,{\footnotesize\textpm2.9} & 8.3\,{\footnotesize\textpm1.4} \\
Box carry (Object) & 43 & 3.1\,{\footnotesize\textpm2.7} & 2.3\,{\footnotesize\textpm2.3} & \textbf{0.8}\,{\footnotesize\textpm1.3} & 1.6\,{\footnotesize\textpm1.3} & 12.4\,{\footnotesize\textpm6.7} & 13.2\,{\footnotesize\textpm3.6} & 14.0\,{\footnotesize\textpm2.3} & 12.4\,{\footnotesize\textpm5.9} \\
\addlinespace[6pt]
\tablegroup{10}{MuJoCo}
Locomotion (Global) & 289 & \textbf{5.8}\,{\footnotesize\textpm0.4} & 7.5\,{\footnotesize\textpm0.5} & 6.7\,{\footnotesize\textpm1.4} & 6.1\,{\footnotesize\textpm1.1} & \textbf{17.2}\,{\footnotesize\textpm0.7} & 18.2\,{\footnotesize\textpm1.0} & 17.5\,{\footnotesize\textpm1.1} & 17.8\,{\footnotesize\textpm0.7} \\
Dance (Posture) & 250 & 6.4\,{\footnotesize\textpm1.1} & \textbf{1.1}\,{\footnotesize\textpm1.2} & 7.9\,{\footnotesize\textpm2.2} & 2.4\,{\footnotesize\textpm0.7} & 15.1\,{\footnotesize\textpm1.6} & 12.0\,{\footnotesize\textpm0.4} & 18.4\,{\footnotesize\textpm2.0} & 12.0\,{\footnotesize\textpm1.2} \\
Tabletop hand motion (Wrist) & 40 & 0.0\,{\footnotesize\textpm0.0} & 0.0\,{\footnotesize\textpm0.0} & 0.0\,{\footnotesize\textpm0.0} & 0.0\,{\footnotesize\textpm0.0} & 15.8\,{\footnotesize\textpm1.4} & 17.5\,{\footnotesize\textpm2.5} & 15.8\,{\footnotesize\textpm3.8} & \textbf{15.0}\,{\footnotesize\textpm0.0} \\
Box carry (Object) & 43 & 0.0\,{\footnotesize\textpm0.0} & 0.0\,{\footnotesize\textpm0.0} & 0.0\,{\footnotesize\textpm0.0} & 0.0\,{\footnotesize\textpm0.0} & 23.3\,{\footnotesize\textpm2.3} & 23.3\,{\footnotesize\textpm2.3} & 24.0\,{\footnotesize\textpm1.3} & 23.3\,{\footnotesize\textpm2.3} \\
\bottomrule
\end{tabular*}
\par\vspace{4pt}
\parbox{\textwidth}{\footnotesize
Columns assign one one-hot objective.
Failure definitions are given in Appendix~\ref{app:metrics}.
Values are means $\pm$ sample standard deviations over three evaluation seeds (the original run and two re-runs with new start perturbations and noise seeds).}
\end{table}

\providecommand{\pairstack}[4]{\expandafter\let\expandafter\pairstacksave\csname CT@row@color\endcsname{\expandafter\let\csname CT@row@color\endcsname\relax\begin{tabular}[t]{@{}r@{\,/\,}r@{}}#1&#2\\[-1.5pt]{\scriptsize#3}&{\scriptsize#4}\end{tabular}}\expandafter\global\expandafter\let\csname CT@row@color\endcsname\pairstacksave}
\begin{table}[htbp]
\centering
\caption{Common-completion tracking errors.
Values are IsaacSim / MuJoCo; lower is better.
Bold marks unique minima (ties are not marked); italics mark each
segment's original objective.
These errors exclude failed segments.
Means $\pm$ sample standard deviations over three evaluation seeds.}
\label{tab:weights_survivor}
\small
\begin{tabularx}{\textwidth}{@{}l*{5}{Y}@{}}
\toprule
Assigned one-hot &
\shortstack{Walk/stairs\\Pelvis xy (cm)} &
\shortstack{Dance\\Joints (rad)} &
\shortstack{Tabletop\\Wrist angle ($^\circ$)} &
\shortstack{Tabletop\\Wrist position (cm)} &
\shortstack{Box carry\\Box position (cm)} \\
\midrule
Global & \pairstack{\textbf{\origobj{6.1}}}{\textbf{\origobj{8.4}}}{\textpm0.5}{\textpm0.7} & \pairstack{\textbf{0.119}}{\textbf{0.122}}{\textpm0.000}{\textpm0.000} & \pairstack{8.7}{\hphantom{0}8.7}{\textpm0.1}{\textpm0.1} & \pairstack{\textbf{2.5}}{\textbf{2.5}}{\textpm0.1}{\textpm0.1} & \pairstack{13.2}{6.3}{\textpm0.2}{\textpm0.2} \\
Posture & \pairstack{7.4}{9.1}{\textpm0.5}{\textpm0.7} & \pairstack{\origobj{0.126}}{\origobj{0.128}}{\textpm0.000}{\textpm0.001} & \pairstack{9.8}{10.0}{\textpm0.2}{\textpm0.2} & \pairstack{3.4}{3.6}{\textpm0.4}{\textpm0.0} & \pairstack{13.4}{6.3}{\textpm0.2}{\textpm0.2} \\
Wrist & \pairstack{6.9}{9.3}{\textpm0.7}{\textpm0.7} & \pairstack{0.133}{0.138}{\textpm0.001}{\textpm0.001} & \pairstack{\textbf{\origobj{3.1}}}{\hphantom{0}\textbf{\origobj{3.4}}}{\textpm0.1}{\textpm0.1} & \pairstack{\origobj{2.6}}{\origobj{2.8}}{\textpm0.1}{\textpm0.3} & \pairstack{13.4}{6.4}{\textpm0.2}{\textpm0.2} \\
Object & \pairstack{7.3}{8.8}{\textpm0.6}{\textpm0.7} & \pairstack{0.130}{0.133}{\textpm0.000}{\textpm0.000} & \pairstack{9.3}{\hphantom{0}9.3}{\textpm0.3}{\textpm0.3} & \pairstack{3.4}{3.2}{\textpm0.2}{\textpm0.2} & \pairstack{\origobj{13.2}}{\origobj{6.3}}{\textpm0.1}{\textpm0.2} \\
\midrule
Common segments$^{\S}$ & 195 / 216 & 238 / 196 & 38 / 35 & 38 / 35 & 34 / 34 \\
\bottomrule
\end{tabularx}
\par\vspace{4pt}
\parbox{\textwidth}{\footnotesize
$^{\S}$: segments of the original run; per column (original run/re-runs), 195/202/201, 238/235/231, 38/39/37, 38/39/37, 34/35/35 in IsaacSim and 216/212/215, 196/208/213, 35/35/33, 35/35/33, 34/33/33 in MuJoCo.}
\end{table}

Table~\ref{tab:weights_survivor} reports the conditional physical-error
analysis. In the original run,
restricting MuJoCo box error to reference-lifted frames gives 6.3\,cm under
all four assignments at the displayed precision.

\begin{table}[htbp]
\centering
\caption{Graded weights on one target segment, $\mathbf{w}=(1-\beta)\,\mathbf{e}_k+\beta\,\mathbf{e}_{\mathrm{G}}$ for its original objective $k$: tracker share, scores ($0$--$1$), and paired score differences from $\beta=0$.}
\label{tab:weight_sweep}
\comparisonstyle\footnotesize
\setlength{\tabcolsep}{3pt}
\begin{tabularx}{\textwidth}{@{}llrr*{2}{N}@{\hspace{10pt}}rr*{2}{N}r@{}}
\toprule
& & \multicolumn{4}{c}{Tabletop targets (40; $k$ = Wrist)} & \multicolumn{5}{c}{Dance targets (250; $k$ = Posture)} \\
\cmidrule(lr){3-6}\cmidrule(l){7-11}
& $\beta$ & GAC (\%) & Wrist & $\Delta$Wrist & $\Delta$Global & SONIC (\%) & Posture & $\Delta$Posture & $\Delta$Global & Failures \\
\midrule
\tablegroup{11}{IsaacSim}
& 0.00 & 91\,{\scriptsize\textpm0} & 0.620\,{\scriptsize\textpm0.022} & --- & --- & 69\,{\scriptsize\textpm0} & 0.546\,{\scriptsize\textpm0.002} & --- & --- & 1.0\,{\scriptsize\textpm1.0} \\
& 0.25 & 63\,{\scriptsize\textpm4} & 0.596\,{\scriptsize\textpm0.029} & $-$0.024\,$\pm$\,0.027 & +0.035\,$\pm$\,0.014 & 61\,{\scriptsize\textpm0} & 0.552\,{\scriptsize\textpm0.000} & +0.006\,$\pm$\,0.002 & +0.030\,$\pm$\,0.002 & 3.3\,{\scriptsize\textpm1.5} \\
& 0.50 & 16\,{\scriptsize\textpm1} & 0.442\,{\scriptsize\textpm0.017} & $-$0.178\,$\pm$\,0.008 & +0.049\,$\pm$\,0.004 & 53\,{\scriptsize\textpm0} & 0.552\,{\scriptsize\textpm0.001} & +0.006\,$\pm$\,0.002 & +0.040\,$\pm$\,0.004 & 3.3\,{\scriptsize\textpm0.6} \\
& 0.75 & 3\,{\scriptsize\textpm1} & 0.393\,{\scriptsize\textpm0.011} & $-$0.226\,$\pm$\,0.013 & +0.042\,$\pm$\,0.011 & 49\,{\scriptsize\textpm0} & 0.554\,{\scriptsize\textpm0.001} & +0.008\,$\pm$\,0.002 & +0.056\,$\pm$\,0.003 & 2.7\,{\scriptsize\textpm0.6} \\
& 1.00 & 0\,{\scriptsize\textpm0} & 0.386\,{\scriptsize\textpm0.007} & $-$0.234\,$\pm$\,0.015 & +0.044\,$\pm$\,0.011 & 45\,{\scriptsize\textpm0} & 0.557\,{\scriptsize\textpm0.001} & +0.011\,$\pm$\,0.002 & +0.073\,$\pm$\,0.003 & 6.0\,{\scriptsize\textpm0.0} \\
\addlinespace[3pt]
\tablegroup{11}{MuJoCo}
& 0.00 & 88\,{\scriptsize\textpm1} & 0.516\,{\scriptsize\textpm0.044} & --- & --- & 70\,{\scriptsize\textpm0} & 0.537\,{\scriptsize\textpm0.002} & --- & --- & 2.7\,{\scriptsize\textpm3.1} \\
& 0.25 & 66\,{\scriptsize\textpm2} & 0.514\,{\scriptsize\textpm0.024} & $-$0.002\,$\pm$\,0.020 & +0.030\,$\pm$\,0.011 & 61\,{\scriptsize\textpm0} & 0.539\,{\scriptsize\textpm0.003} & +0.002\,$\pm$\,0.002 & +0.024\,$\pm$\,0.004 & 5.0\,{\scriptsize\textpm2.6} \\
& 0.50 & 15\,{\scriptsize\textpm0} & 0.384\,{\scriptsize\textpm0.013} & $-$0.132\,$\pm$\,0.035 & +0.037\,$\pm$\,0.010 & 54\,{\scriptsize\textpm0} & 0.540\,{\scriptsize\textpm0.004} & +0.003\,$\pm$\,0.003 & +0.033\,$\pm$\,0.004 & 6.3\,{\scriptsize\textpm1.2} \\
& 0.75 & 1\,{\scriptsize\textpm2} & 0.341\,{\scriptsize\textpm0.006} & $-$0.175\,$\pm$\,0.044 & +0.044\,$\pm$\,0.021 & 50\,{\scriptsize\textpm1} & 0.533\,{\scriptsize\textpm0.002} & $-$0.004\,$\pm$\,0.003 & +0.034\,$\pm$\,0.003 & 15.3\,{\scriptsize\textpm5.1} \\
& 1.00 & 0\,{\scriptsize\textpm0} & 0.340\,{\scriptsize\textpm0.008} & $-$0.176\,$\pm$\,0.041 & +0.045\,$\pm$\,0.021 & 45\,{\scriptsize\textpm1} & 0.540\,{\scriptsize\textpm0.002} & +0.003\,$\pm$\,0.002 & +0.058\,$\pm$\,0.001 & 16.0\,{\scriptsize\textpm2.6} \\
\bottomrule
\end{tabularx}
\par\vspace{4pt}
\parbox{\textwidth}{\footnotesize
Only the target segment changes weights; $\beta$ is the share of Global. Scores follow Eq.~\eqref{eq:intervention_score} over every attempt, and $\beta=0$ is the run of Table~\ref{tab:weights_full}. Differences pair the same targets with $\beta=0$. Failures: within the target segment, out of 250; no tabletop target fails within its segment. Values are means $\pm$ sample standard deviations over three evaluation seeds (the original run and two re-runs with new start perturbations and noise seeds).}
\end{table}

\paragraph{Graded weights}
A graded sweep tests weights between two corners on the same tabletop and
dance targets (Table~\ref{tab:weight_sweep}; Fig.~\ref{fig:weight_sweep} plots the tabletop targets).
The target segment receives $(1-\beta)\,\mathbf{e}_k+\beta\,\mathbf{e}_{\mathrm{G}}$,
where $k$ is its original objective and $\beta$ the share of Global, and the
rest of the episode keeps its one-hot weights. Scores and paired
differences follow Table~\ref{tab:weights_full}; the $\Delta$Global columns use
Eq.~\eqref{eq:intervention_score} with $T_{\mathrm{G}}$ in place of $T_{k_i}$. In IsaacSim, the run at $\beta=1$ is separate from the Global column of
Table~\ref{tab:weights_full} (Wrist scores 0.386 and 0.382, dance failures 6.0
and 5.3 on average).

\subsection{LLM-Agent Weight Protocol}
\label{app:weight_source}
Each planning draw queries GPT-6 Astra at maximum reasoning effort before
execution, and all starts of a chain share the resulting fixed plan. The
task script lists segment indices, start and end times, descriptions, and
event times such as the first two-hand contact with the box. The LLM agent
returns a JSON list of increasing times, each with four nonnegative weights.
Each row must sum to within 0.02 of one and is then normalized, and times
are converted to reference frames by rounding $50t$. Invalid outputs allow up to four
attempts in total, with a uniform fallback that none of the 702 chains
needed.

The final prompt explains the four score definitions and suggests Global
for walking and stairs, Object during box contact and carrying, Posture for
dance, and Wrist for tabletop hand motion. It asks for a clear dominant
term, usually one weight vector per segment, with changes of emphasis at
segment starts or at the box-contact event, and it includes a worked
example from outside the evaluation pool. It supplies no tracker
identities, tracker counts, or capability descriptions.

The prompt of the LLM agent that directly selects the trackers adds each
tracker's name and a short description of its control task and asks for a schedule of tracker
changes; the agent receives no execution feedback. Some
hardware recordings use weights from an earlier prompt that shifts weights
ahead of upcoming events (Appendix~\ref{app:hardware}).

\paragraph{Executing the agent's tracker plan}
The ``LLM agent picks, MATCHA rewinds'' row of Table~\ref{tab:planner} gives the plan of the agent that
directly selects the trackers, from the same planning draw, to the frozen
MATCHA under uniform weights. With $a(g)$ now the tracker that the plan
names at reference frame $g$, actions are masked as for the hand-written
tracker mask of Table~\ref{tab:tt_nopush} (Appendix~\ref{app:testtime}): both trackers
are allowed within 1\,s of a plan change, every rewind up to 3\,s remains allowed, and
each episode starts with the plan's first tracker.

\begin{table}[htbp]
\centering
\caption{Tracking error under different weight sources in MuJoCo,
on segments completed under all four sources.
Lower is better; bold marks row minima.
Means $\pm$ sample standard deviations over three evaluation seeds.}
\label{tab:source_errors}
\small
\begin{tabularx}{\textwidth}{@{}p{2.1in}*{4}{Y}@{}}
\toprule
Segment and error & One-hot & Uniform & Fully random & LLM agent \\
\midrule
Walk, pelvis xy (cm) & \textbf{3.94}\,{\footnotesize\textpm0.21} & 4.35\,{\footnotesize\textpm0.12} & 4.41\,{\footnotesize\textpm0.26} & 4.04\,{\footnotesize\textpm0.15} \\
Stairs, pelvis xy (cm) & 8.81\,{\footnotesize\textpm0.13} & 8.83\,{\footnotesize\textpm0.11} & 9.02\,{\footnotesize\textpm0.06} & \textbf{8.75}\,{\footnotesize\textpm0.11} \\
Dance, joints (rad) & 0.1306\,{\footnotesize\textpm0.0001} & \textbf{0.1294}\,{\footnotesize\textpm0.0002} & 0.1298\,{\footnotesize\textpm0.0000} & 0.1297\,{\footnotesize\textpm0.0002} \\
Tabletop, wrist angle ($^\circ$) & \textbf{3.14}\,{\footnotesize\textpm0.03} & 7.04\,{\footnotesize\textpm0.05} & 6.85\,{\footnotesize\textpm0.05} & 3.41\,{\footnotesize\textpm0.05} \\
Carry, box position (cm) & 10.99\,{\footnotesize\textpm0.04} & 10.99\,{\footnotesize\textpm0.04} & 10.98\,{\footnotesize\textpm0.03} & \textbf{10.97}\,{\footnotesize\textpm0.01} \\
\bottomrule
\end{tabularx}
\end{table}

In the original run, a paired bootstrap with 2,000 episode-pair resamples
gives a four-collection mean completion difference, weights from the LLM agent
minus fully random weights, of $+0.96$ points (95\% percentile interval $[-0.31,2.31]$) in
IsaacSim and $+0.92$ ($[-0.50,2.34]$) in MuJoCo. Relative to one-hot
weights, the corresponding differences are $-0.46$ ($[-1.50,0.55]$) and
$-2.07$ ($[-3.15,-0.99]$).

  \section{Rewinding under Backward Pushes}
\label{app:push}

\subsection{Push Sets}
\label{app:push_sets}
In Table~\ref{tab:push}, each task receives one backward velocity impulse at a random time.
In the before-stairs sets, the push falls uniformly within the two seconds before the
first ascent, no earlier than frame 25; in the dance sets, it falls two to four seconds
into the first dance segment that lasts at least six seconds. Only the timing is random:
the push always points backward, with the magnitude given in each column. Pushes of 2.0 and
2.5\,m/s lie at and above the top of the training range, in which pushes of 0.3--2.0\,m/s
point in any horizontal direction (Appendix~\ref{app:collection}). Each is an instantaneous
change of the root velocity. The \emph{original chains} come from the standard collections
(Table~\ref{tab:datasets}): the Stairs-set chains with a stair ascent for the before-stairs
sets and the long tasks of five or six segments for the dance sets. The \emph{new
combinations} are chains from the 400-chain library of these long tasks that do not occur
in the corresponding original set.
\begin{table}[htbp]
\centering
\caption{Whole-task completion under backward pushes (\%, $\uparrow$).}
\label{tab:push}
\comparisonstyle\footnotesize
\setlength{\tabcolsep}{2pt}
\begin{tabularx}{\textwidth}{p{1.50in}*{6}{N}p{6pt}*{6}{N}}
\toprule
\textbf{Method / Task set} & \multicolumn{6}{c}{\textbf{IsaacSim}} & &
\multicolumn{6}{c}{\textbf{MuJoCo}} \\
\cmidrule(lr){2-7}\cmidrule(l){9-14}
& \multicolumn{3}{c}{Original chains} & \multicolumn{3}{c}{New combinations} & &
\multicolumn{3}{c}{Original chains} & \multicolumn{3}{c}{New combinations} \\
\cmidrule(lr){2-4}\cmidrule(lr){5-7}\cmidrule(lr){9-11}\cmidrule(l){12-14}
& \footnotesize\shortstack{Stairs\\2.0} & \footnotesize\shortstack{Stairs\\2.5} &
\footnotesize\shortstack{Dance\\2.0} &
\footnotesize\shortstack{Stairs\\2.0} & \footnotesize\shortstack{Stairs\\2.5} &
\footnotesize\shortstack{Dance\\2.0} & &
\footnotesize\shortstack{Stairs\\2.0} & \footnotesize\shortstack{Stairs\\2.5} &
\footnotesize\shortstack{Dance\\2.0} &
\footnotesize\shortstack{Stairs\\2.0} & \footnotesize\shortstack{Stairs\\2.5} &
\footnotesize\shortstack{Dance\\2.0} \\
\midrule
\tablepanel{14}{(a) Baseline comparisons}
SONIC only$^{\dagger}$ & 0.0\,{\scriptsize\textpm0.0} & 0.0\,{\scriptsize\textpm0.0} & 7.9\,{\scriptsize\textpm0.0} & 0.0\,{\scriptsize\textpm0.0} & 0.0\,{\scriptsize\textpm0.0} & 7.9\,{\scriptsize\textpm0.0} &  & 0.0\,{\scriptsize\textpm0.0} & 0.0\,{\scriptsize\textpm0.0} & 8.0\,{\scriptsize\textpm0.0} & 0.0\,{\scriptsize\textpm0.0} & 0.0\,{\scriptsize\textpm0.0} & 7.9\,{\scriptsize\textpm0.0} \\
HERO-S only$^{\dagger}$ & 0.1\,{\scriptsize\textpm0.1} & 0.1\,{\scriptsize\textpm0.2} & 2.1\,{\scriptsize\textpm0.1} & 0.0\,{\scriptsize\textpm0.0} & 0.0\,{\scriptsize\textpm0.0} & 5.3\,{\scriptsize\textpm0.2} &  & 0.1\,{\scriptsize\textpm0.1} & 0.0\,{\scriptsize\textpm0.0} & 1.5\,{\scriptsize\textpm0.5} & 0.0\,{\scriptsize\textpm0.0} & 0.0\,{\scriptsize\textpm0.0} & 3.4\,{\scriptsize\textpm0.6} \\
GAC only$^{\dagger}$ & 0.0\,{\scriptsize\textpm0.0} & 0.0\,{\scriptsize\textpm0.0} & 1.6\,{\scriptsize\textpm0.6} & 0.0\,{\scriptsize\textpm0.0} & 0.0\,{\scriptsize\textpm0.0} & 1.5\,{\scriptsize\textpm0.4} &  & 0.0\,{\scriptsize\textpm0.0} & 0.0\,{\scriptsize\textpm0.0} & 1.3\,{\scriptsize\textpm0.5} & 0.0\,{\scriptsize\textpm0.0} & 0.0\,{\scriptsize\textpm0.0} & 1.3\,{\scriptsize\textpm0.1} \\
SceneBot only$^{\dagger}$ & 5.7\,{\scriptsize\textpm0.6} & 2.3\,{\scriptsize\textpm0.2} & 27.6\,{\scriptsize\textpm1.0} & 6.9\,{\scriptsize\textpm0.7} & 2.0\,{\scriptsize\textpm0.5} & 30.5\,{\scriptsize\textpm1.2} &  & 6.3\,{\scriptsize\textpm0.3} & 2.1\,{\scriptsize\textpm0.3} & 26.2\,{\scriptsize\textpm1.3} & 4.8\,{\scriptsize\textpm0.8} & 2.2\,{\scriptsize\textpm0.5} & 28.2\,{\scriptsize\textpm0.3} \\
\addlinespace[2pt]
Privileged hard switch$^{\dagger}$ & 7.7\,{\scriptsize\textpm1.0} & 2.1\,{\scriptsize\textpm0.3} & 19.2\,{\scriptsize\textpm0.7} & 6.8\,{\scriptsize\textpm1.2} & 1.9\,{\scriptsize\textpm0.9} & 18.3\,{\scriptsize\textpm0.2} &  & 8.9\,{\scriptsize\textpm1.0} & 1.4\,{\scriptsize\textpm0.2} & 16.3\,{\scriptsize\textpm0.4} & 3.3\,{\scriptsize\textpm0.1} & 0.7\,{\scriptsize\textpm0.2} & 16.7\,{\scriptsize\textpm0.5} \\
Privileged weight blend & 6.7\,{\scriptsize\textpm0.3} & 2.1\,{\scriptsize\textpm0.4} & 20.7\,{\scriptsize\textpm1.0} & 6.5\,{\scriptsize\textpm0.2} & 1.5\,{\scriptsize\textpm0.1} & 19.1\,{\scriptsize\textpm1.5} &  & 8.3\,{\scriptsize\textpm0.6} & 1.4\,{\scriptsize\textpm0.1} & 17.2\,{\scriptsize\textpm1.2} & 3.4\,{\scriptsize\textpm0.7} & 1.0\,{\scriptsize\textpm0.2} & 17.4\,{\scriptsize\textpm1.0} \\
\addlinespace[2pt]
BAT~\citep{baek2026bat}$^{\dagger}$ & 3.0\,{\scriptsize\textpm1.4} & 0.9\,{\scriptsize\textpm0.1} & 9.0\,{\scriptsize\textpm0.5} & 2.6\,{\scriptsize\textpm0.4} & 0.6\,{\scriptsize\textpm0.1} & 8.7\,{\scriptsize\textpm0.8} &  & 2.9\,{\scriptsize\textpm1.1} & 0.8\,{\scriptsize\textpm0.3} & 6.5\,{\scriptsize\textpm0.2} & 2.1\,{\scriptsize\textpm0.4} & 0.4\,{\scriptsize\textpm0.1} & 6.1\,{\scriptsize\textpm0.4} \\
BAT + router$^{\dagger}$ & 4.0\,{\scriptsize\textpm1.0} & 1.6\,{\scriptsize\textpm0.2} & 5.9\,{\scriptsize\textpm0.9} & 7.4\,{\scriptsize\textpm0.8} & 1.6\,{\scriptsize\textpm0.5} & 6.4\,{\scriptsize\textpm0.3} &  & 3.6\,{\scriptsize\textpm0.5} & 0.8\,{\scriptsize\textpm0.4} & 4.1\,{\scriptsize\textpm1.0} & 4.5\,{\scriptsize\textpm0.5} & 0.6\,{\scriptsize\textpm0.1} & 4.9\,{\scriptsize\textpm0.2} \\
BAT + weights$^{\dagger}$ & 4.9\,{\scriptsize\textpm0.3} & 1.4\,{\scriptsize\textpm0.3} & 14.9\,{\scriptsize\textpm0.8} & 8.5\,{\scriptsize\textpm0.3} & 2.2\,{\scriptsize\textpm1.1} & 14.0\,{\scriptsize\textpm0.9} &  & 4.2\,{\scriptsize\textpm0.5} & 1.2\,{\scriptsize\textpm0.3} & 12.0\,{\scriptsize\textpm0.8} & 3.7\,{\scriptsize\textpm1.2} & 0.9\,{\scriptsize\textpm0.5} & 10.2\,{\scriptsize\textpm0.7} \\
SF + GPI~\citep{barreto2017successor}$^{\dagger}$ & 16.7\,{\scriptsize\textpm2.4} & 3.0\,{\scriptsize\textpm0.6} & 26.5\,{\scriptsize\textpm1.0} & 9.3\,{\scriptsize\textpm1.2} & 1.7\,{\scriptsize\textpm0.4} & 24.7\,{\scriptsize\textpm0.4} &  & 10.5\,{\scriptsize\textpm1.8} & 1.8\,{\scriptsize\textpm0.6} & 17.3\,{\scriptsize\textpm1.2} & 4.3\,{\scriptsize\textpm1.0} & 0.8\,{\scriptsize\textpm0.1} & 17.0\,{\scriptsize\textpm1.5} \\
Liu \& Hodgins~\citep{liu2017scheduler} (SONIC) & 0.0\,{\scriptsize\textpm0.0} & 0.0\,{\scriptsize\textpm0.0} & 7.6\,{\scriptsize\textpm0.0} & 0.0\,{\scriptsize\textpm0.0} & 0.0\,{\scriptsize\textpm0.0} & 7.0\,{\scriptsize\textpm0.3} &  & 0.0\,{\scriptsize\textpm0.0} & 0.0\,{\scriptsize\textpm0.0} & 7.9\,{\scriptsize\textpm0.1} & 0.0\,{\scriptsize\textpm0.0} & 0.0\,{\scriptsize\textpm0.0} & 6.6\,{\scriptsize\textpm0.2} \\
\addlinespace[2pt]
\referencerow
MATCHA & \textbf{40.4}\,{\scriptsize\textpm3.1} & \textbf{21.1}\,{\scriptsize\textpm1.2} & \textbf{54.5}\,{\scriptsize\textpm1.1} & \textbf{34.1}\,{\scriptsize\textpm0.7} & \textbf{18.8}\,{\scriptsize\textpm0.3} & \textbf{50.6}\,{\scriptsize\textpm1.3} &  & \textbf{30.3}\,{\scriptsize\textpm1.2} & \textbf{17.0}\,{\scriptsize\textpm0.5} & \textbf{43.2}\,{\scriptsize\textpm1.7} & \textbf{21.2}\,{\scriptsize\textpm0.6} & \textbf{12.3}\,{\scriptsize\textpm0.3} & \textbf{41.8}\,{\scriptsize\textpm3.2} \\
\addlinespace[6pt]
\tablepanel{14}{(b) MATCHA ablations}
No rewind$^{\dagger}$ & 22.6\,{\scriptsize\textpm1.6} & 5.3\,{\scriptsize\textpm0.9} & 40.1\,{\scriptsize\textpm0.7} & 17.7\,{\scriptsize\textpm1.3} & 3.6\,{\scriptsize\textpm0.1} & 38.0\,{\scriptsize\textpm0.7} &  & 17.8\,{\scriptsize\textpm2.1} & 1.8\,{\scriptsize\textpm0.6} & 30.5\,{\scriptsize\textpm1.3} & 7.9\,{\scriptsize\textpm0.5} & 2.0\,{\scriptsize\textpm0.3} & 28.7\,{\scriptsize\textpm1.2} \\
No weight randomization & 38.7\,{\scriptsize\textpm0.9} & 19.3\,{\scriptsize\textpm0.6} & 49.1\,{\scriptsize\textpm0.7} & 32.6\,{\scriptsize\textpm1.0} & \textbf{19.1}\,{\scriptsize\textpm0.5} & 48.3\,{\scriptsize\textpm0.3} &  & 26.9\,{\scriptsize\textpm1.4} & 14.8\,{\scriptsize\textpm1.1} & \textbf{43.7}\,{\scriptsize\textpm1.0} & 19.6\,{\scriptsize\textpm1.2} & \textbf{12.6}\,{\scriptsize\textpm1.2} & 37.1\,{\scriptsize\textpm0.6} \\
No future/lag features$^{\dagger}$ & 9.6\,{\scriptsize\textpm0.6} & 5.6\,{\scriptsize\textpm1.0} & 40.4\,{\scriptsize\textpm0.9} & 18.1\,{\scriptsize\textpm1.7} & 9.1\,{\scriptsize\textpm0.7} & 37.5\,{\scriptsize\textpm0.8} &  & 9.1\,{\scriptsize\textpm0.9} & 4.8\,{\scriptsize\textpm0.5} & 33.2\,{\scriptsize\textpm0.6} & 12.1\,{\scriptsize\textpm1.1} & 6.4\,{\scriptsize\textpm0.5} & 31.9\,{\scriptsize\textpm2.0} \\
\addlinespace[2pt]
\referencerow
MATCHA & \textbf{40.4}\,{\scriptsize\textpm3.1} & \textbf{21.1}\,{\scriptsize\textpm1.2} & \textbf{54.5}\,{\scriptsize\textpm1.1} & \textbf{34.1}\,{\scriptsize\textpm0.7} & 18.8\,{\scriptsize\textpm0.3} & \textbf{50.6}\,{\scriptsize\textpm1.3} &  & \textbf{30.3}\,{\scriptsize\textpm1.2} & \textbf{17.0}\,{\scriptsize\textpm0.5} & 43.2\,{\scriptsize\textpm1.7} & \textbf{21.2}\,{\scriptsize\textpm0.6} & 12.3\,{\scriptsize\textpm0.3} & \textbf{41.8}\,{\scriptsize\textpm3.2} \\
\midrule
Episodes, MATCHA & 512 & 512 & 616$^{\S}$ & 834$^{\S}$ & 833$^{\S}$ & 630$^{\S}$ & &
512 & 512 & 601$^{\S}$ & 810$^{\S}$ & 810$^{\S}$ & 608$^{\S}$ \\
\bottomrule
\end{tabularx}
\par\vspace{4pt}
\parbox{\textwidth}{\footnotesize
Shading marks MATCHA; bold marks the best value in each column of each panel.
Velocities are in m/s; Stairs and Dance mark pushes before the first stair
ascent and during a dance.
All configurations use per-segment one-hot weights.
Values are means $\pm$ sample standard deviations over three evaluation seeds (the original run and two re-runs with new start perturbations and noise seeds).
$^{\dagger}$: the original IsaacSim run used L4 GPUs and the two re-runs L40S GPUs. $^{\S}$: episodes differ between seeds (original run/re-runs; IsaacSim and MuJoCo): original Dance 2.0 616/611/613 and 601/597/604; new Stairs 2.0 834/835/838 and 810/806/806; new Stairs 2.5 833/835/833 and 810/806/806; new Dance 2.0 630/625/621 and 608/614/606.
}
\end{table}

The two original before-stairs sets count all 512 episodes, so an episode that fails
before its scheduled push counts as a failure. The dance sets and all new-combination sets
count only episodes in which the push was actually applied.

\subsection{Rewinds after the Push}
\label{app:push_mechanism}
A backward push leaves the robot behind its reference, and Table~\ref{tab:push_rewinds}
shows how MATCHA rewinds in the six push sets. Panel~(a) uses the runs with
rewinds capped at 1\,s (Appendix~\ref{app:testtime}): for every decision of these runs, we
recompute the arg-max of Eq.~\eqref{eq:deploy} from the logged action values without the
mask, and the cap changes the decision exactly when this unmasked choice rewinds more than
50 frames. Panel~(b) uses the step logs of the runs in Table~\ref{tab:push}; in the 3\,s
after the push, rewinds longer than 1\,s supply 91.8\% and 92.3\% of the rewound frames.
\begin{table}[htbp]
\centering
\caption{Rewinds of MATCHA after a backward push, over the six push
sets of Table~\ref{tab:push}. (a)~Rewinds capped at 1\,s: the decisions at
which the choice without the cap would rewind more than 50 frames.
(b)~No cap: the 3\,s after the push, in episodes in which the push is
applied. One frame is 0.02\,s; IQR: interquartile range. Means $\pm$ sample standard deviations over three evaluation seeds. Brackets give the means of the per-seed quartiles. $^{\S}$: episodes per seed (original run/re-runs): 3,842/3,826/3,852 in IsaacSim and 3,745/3,707/3,720 in MuJoCo.}
\label{tab:push_rewinds}
\comparisonstyle
\begin{tabular}{@{}l@{\hspace{16pt}}c@{\hspace{12pt}}c@{}}
\toprule
& IsaacSim & MuJoCo \\
\midrule
\tablegroup{3}{(a) Decisions that the 1\,s cap changes}
Decisions changed (share of all decisions) & 10,481\,{\footnotesize\textpm238} (2.3\,{\footnotesize\textpm0.1}\%) & 11,108\,{\footnotesize\textpm135} (2.8\,{\footnotesize\textpm0.0}\%) \\
Rewind without the cap, median [IQR] (frames) & 100\,{\footnotesize\textpm0} [95, 100] & 100\,{\footnotesize\textpm0} [95, 100] \\
\quad 75 frames (1.5\,s) or more & 94.9\,{\footnotesize\textpm0.1}\% & 96.2\,{\footnotesize\textpm0.1}\% \\
Changed decisions within 3\,s after the push & 53.7\,{\footnotesize\textpm1.0}\% & 54.2\,{\footnotesize\textpm0.7}\% \\
\quad All decisions within 3\,s after the push & 9.6\,{\footnotesize\textpm0.1}\% & 10.0\,{\footnotesize\textpm0.1}\% \\
Executed instead: same tracker, no rewind & 47.6\,{\footnotesize\textpm0.3}\% & 51.5\,{\footnotesize\textpm0.8}\% \\
\quad same tracker, rewind of at most 50 frames & 31.7\,{\footnotesize\textpm0.8}\% & 27.8\,{\footnotesize\textpm0.9}\% \\
\quad handover & 20.8\,{\footnotesize\textpm0.6}\% & 20.7\,{\footnotesize\textpm0.4}\% \\
Undisturbed sets of Table~\ref{tab:nopush}: decisions changed & 1,051\,{\footnotesize\textpm87} (0.2\,{\footnotesize\textpm0.0}\%) & 952\,{\footnotesize\textpm66} (0.2\,{\footnotesize\textpm0.0}\%) \\
\quad Rewind without the cap, median [IQR] (frames) & 65\,{\footnotesize\textpm0} [65, 71.7] & 65\,{\footnotesize\textpm0} [65, 95] \\
\addlinespace[6pt]
\tablegroup{3}{(b) No cap: the 3\,s after the push}
Episodes & 3,842$^{\S}$ & 3,745$^{\S}$ \\
Episodes with a rewind & 68.5\,{\footnotesize\textpm0.0}\% & 72.1\,{\footnotesize\textpm0.4}\% \\
Rewinds per episode, 3\,s before / after the push & 0.04\,{\footnotesize\textpm0.00} / 0.88\,{\footnotesize\textpm0.01} & 0.04\,{\footnotesize\textpm0.00} / 0.93\,{\footnotesize\textpm0.00} \\
Push to first rewind, median (s) & 0.63\,{\footnotesize\textpm0.01} & 0.63\,{\footnotesize\textpm0.01} \\
Rewind size, median [IQR] (frames) & 85\,{\footnotesize\textpm0} [15, 100] & 85\,{\footnotesize\textpm0} [15, 100] \\
Rewinds of 5--15 / 80--100 frames & 34.3\,{\footnotesize\textpm0.8}\% / 59.5\,{\footnotesize\textpm0.5}\% & 33.2\,{\footnotesize\textpm0.4}\% / 61.4\,{\footnotesize\textpm0.3}\% \\
Rewound frames from rewinds over 1\,s & 91.8\,{\footnotesize\textpm0.1}\% & 92.3\,{\footnotesize\textpm0.2}\% \\
Rewinds that coincide with a handover & 44.4\,{\footnotesize\textpm1.1}\% & 46.5\,{\footnotesize\textpm0.5}\% \\
Push to next handover, median [IQR] (s) & 0.73\,{\footnotesize\textpm0.01} [0.40, 1.71] & 0.70\,{\footnotesize\textpm0.00} [0.40, 1.57] \\
\bottomrule
\end{tabular}
\end{table}

\subsection{Push Magnitude}
\label{app:push_sweep}
\begin{figure}[htbp]
\centering
\includegraphics[width=0.8\textwidth]{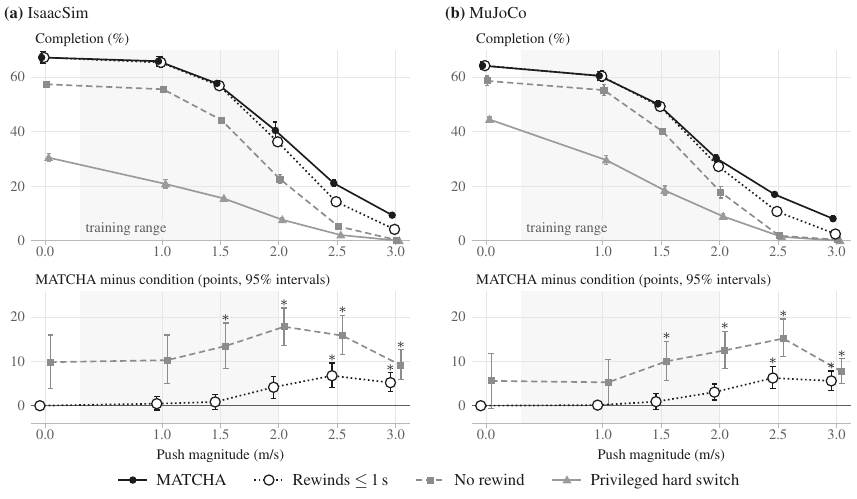}
\caption{Backward pushes of different magnitudes before the stairs, on the
same 512 episodes. Top: completion ($\pm$ one sample standard deviation);
bottom: MATCHA minus the capped and the no-rewind scheduler, with 95\%
intervals that resample reference chains with their episodes from all three
seeds; $^{*}$: $p<0.001$ (exact paired test) in each seed. Points are means
over three evaluation seeds. Shading: speeds of the random
training pushes, which point in any horizontal direction. Rewinds
$\leq$\,1\,s: MATCHA with rewinds capped at 1\,s at test time; No
rewind: the separately trained no-rewind scheduler.}
\label{fig:push_sweep}
\end{figure}

\begin{table}[htbp]
\centering
\caption{Backward pushes of different magnitudes before the stairs.
(a)~Completion (\%, $\uparrow$). (b)~MATCHA minus each other condition, in
percentage points, with 95\% intervals that resample reference chains; $^{*}$: $p<0.001$
(exact paired test).}
\label{tab:push_sweep}
\comparisonstyle
\setlength{\tabcolsep}{3pt}
\begin{tabularx}{\textwidth}{p{0.62in}>{\columncolor{tablerefbg}}N*{3}{N}p{6pt}>{\columncolor{tablerefbg}}N*{3}{N}}
\toprule
& \multicolumn{4}{c}{\textbf{IsaacSim}} & & \multicolumn{4}{c}{\textbf{MuJoCo}} \\
\cmidrule(lr){2-5}\cmidrule(l){7-10}
\footnotesize Push (m/s) & \multicolumn{1}{r}{\footnotesize\shortstack[r]{MATCHA}} & \multicolumn{1}{r}{\footnotesize\shortstack[r]{Rewinds\\$\leq$\,1\,s}} & \multicolumn{1}{r}{\footnotesize\shortstack[r]{No\\rewind}} & \multicolumn{1}{r}{\footnotesize\shortstack[r]{Privileged\\hard switch}} & & \multicolumn{1}{r}{\footnotesize\shortstack[r]{MATCHA}} & \multicolumn{1}{r}{\footnotesize\shortstack[r]{Rewinds\\$\leq$\,1\,s}} & \multicolumn{1}{r}{\footnotesize\shortstack[r]{No\\rewind}} & \multicolumn{1}{r}{\footnotesize\shortstack[r]{Privileged\\hard switch}} \\
\midrule
\tablepanel{10}{(a) Completion (\%)}
0 & 67.2\,{\footnotesize\textpm2.1}\makebox[0.36em][l]{}\makebox[0.36em][l]{} & 67.2\,{\footnotesize\textpm2.3}\makebox[0.36em][l]{}\makebox[0.36em][l]{} & 57.4\,{\footnotesize\textpm0.8}\makebox[0.36em][l]{}\makebox[0.36em][l]{} & 30.5\,{\footnotesize\textpm1.6}\makebox[0.36em][l]{}\makebox[0.36em][l]{} &  & 64.2\,{\footnotesize\textpm1.3}\makebox[0.36em][l]{}\makebox[0.36em][l]{} & 64.2\,{\footnotesize\textpm1.3}\makebox[0.36em][l]{}\makebox[0.36em][l]{} & 58.6\,{\footnotesize\textpm1.8}\makebox[0.36em][l]{}\makebox[0.36em][l]{} & 44.5\,{\footnotesize\textpm0.9}\makebox[0.36em][l]{}\makebox[0.36em][l]{} \\
1.0 & 65.8\,{\footnotesize\textpm1.8}\makebox[0.36em][l]{}\makebox[0.36em][l]{} & 65.4\,{\footnotesize\textpm2.0}\makebox[0.36em][l]{}\makebox[0.36em][l]{} & 55.5\,{\footnotesize\textpm1.1}\makebox[0.36em][l]{}\makebox[0.36em][l]{} & 20.8\,{\footnotesize\textpm1.5}\makebox[0.36em][l]{}\makebox[0.36em][l]{} &  & 60.5\,{\footnotesize\textpm1.6}\makebox[0.36em][l]{}\makebox[0.36em][l]{} & 60.4\,{\footnotesize\textpm1.9}\makebox[0.36em][l]{}\makebox[0.36em][l]{} & 55.2\,{\footnotesize\textpm2.0}\makebox[0.36em][l]{}\makebox[0.36em][l]{} & 29.6\,{\footnotesize\textpm1.7}\makebox[0.36em][l]{}\makebox[0.36em][l]{} \\
1.5 & 57.7\,{\footnotesize\textpm0.8}\makebox[0.36em][l]{}\makebox[0.36em][l]{} & 56.8\,{\footnotesize\textpm0.9}\makebox[0.36em][l]{}\makebox[0.36em][l]{} & 44.2\,{\footnotesize\textpm0.8}\makebox[0.36em][l]{}\makebox[0.36em][l]{} & 15.5\,{\footnotesize\textpm0.3}\makebox[0.36em][l]{}\makebox[0.36em][l]{} &  & 50.1\,{\footnotesize\textpm1.3}\makebox[0.36em][l]{}\makebox[0.36em][l]{} & 49.2\,{\footnotesize\textpm0.7}\makebox[0.36em][l]{}\makebox[0.36em][l]{} & 40.1\,{\footnotesize\textpm0.5}\makebox[0.36em][l]{}\makebox[0.36em][l]{} & 18.4\,{\footnotesize\textpm1.7}\makebox[0.36em][l]{}\makebox[0.36em][l]{} \\
2.0 & 40.4\,{\footnotesize\textpm3.1}\makebox[0.36em][l]{}\makebox[0.36em][l]{} & 36.3\,{\footnotesize\textpm0.9}\makebox[0.36em][l]{}\makebox[0.36em][l]{} & 22.6\,{\footnotesize\textpm1.6}\makebox[0.36em][l]{\kern-0.1em$^{\dagger}$}\makebox[0.36em][l]{} & 7.7\,{\footnotesize\textpm1.0}\makebox[0.36em][l]{\kern-0.1em$^{\dagger}$}\makebox[0.36em][l]{} &  & 30.3\,{\footnotesize\textpm1.2}\makebox[0.36em][l]{}\makebox[0.36em][l]{} & 27.2\,{\footnotesize\textpm1.3}\makebox[0.36em][l]{}\makebox[0.36em][l]{} & 17.8\,{\footnotesize\textpm2.1}\makebox[0.36em][l]{}\makebox[0.36em][l]{} & 8.9\,{\footnotesize\textpm1.0}\makebox[0.36em][l]{}\makebox[0.36em][l]{} \\
2.5 & 21.1\,{\footnotesize\textpm1.2}\makebox[0.36em][l]{}\makebox[0.36em][l]{} & 14.3\,{\footnotesize\textpm1.1}\makebox[0.36em][l]{}\makebox[0.36em][l]{} & 5.3\,{\footnotesize\textpm0.9}\makebox[0.36em][l]{\kern-0.1em$^{\dagger}$}\makebox[0.36em][l]{} & 2.1\,{\footnotesize\textpm0.3}\makebox[0.36em][l]{\kern-0.1em$^{\dagger}$}\makebox[0.36em][l]{} &  & 17.0\,{\footnotesize\textpm0.5}\makebox[0.36em][l]{}\makebox[0.36em][l]{} & 10.7\,{\footnotesize\textpm0.4}\makebox[0.36em][l]{}\makebox[0.36em][l]{} & 1.8\,{\footnotesize\textpm0.6}\makebox[0.36em][l]{}\makebox[0.36em][l]{} & 1.4\,{\footnotesize\textpm0.2}\makebox[0.36em][l]{}\makebox[0.36em][l]{} \\
3.0 & 9.4\,{\footnotesize\textpm0.9}\makebox[0.36em][l]{}\makebox[0.36em][l]{} & 4.2\,{\footnotesize\textpm0.4}\makebox[0.36em][l]{}\makebox[0.36em][l]{} & 0.3\,{\footnotesize\textpm0.1}\makebox[0.36em][l]{}\makebox[0.36em][l]{} & 0.0\,{\footnotesize\textpm0.0}\makebox[0.36em][l]{}\makebox[0.36em][l]{} &  & 8.1\,{\footnotesize\textpm1.0}\makebox[0.36em][l]{}\makebox[0.36em][l]{} & 2.5\,{\footnotesize\textpm0.8}\makebox[0.36em][l]{}\makebox[0.36em][l]{} & 0.4\,{\footnotesize\textpm0.0}\makebox[0.36em][l]{}\makebox[0.36em][l]{} & 0.0\,{\footnotesize\textpm0.0}\makebox[0.36em][l]{}\makebox[0.36em][l]{} \\
\bottomrule
\end{tabularx}
\par\vspace{8pt}
\begin{tabularx}{\textwidth}{p{0.62in}*{3}{N}p{6pt}*{3}{N}}
\toprule
\multicolumn{8}{l}{\footnotesize\textbf{(b) MATCHA minus each other condition (points)}}\\[2pt]
& \multicolumn{3}{c}{\textbf{IsaacSim}} & & \multicolumn{3}{c}{\textbf{MuJoCo}} \\
\cmidrule(lr){2-4}\cmidrule(l){6-8}
\footnotesize Push (m/s) & \multicolumn{1}{r}{\footnotesize\shortstack[r]{Rewinds\\$\leq$\,1\,s}} & \multicolumn{1}{r}{\footnotesize\shortstack[r]{No\\rewind}} & \multicolumn{1}{r}{\footnotesize\shortstack[r]{Privileged\\hard switch}} & & \multicolumn{1}{r}{\footnotesize\shortstack[r]{Rewinds\\$\leq$\,1\,s}} & \multicolumn{1}{r}{\footnotesize\shortstack[r]{No\\rewind}} & \multicolumn{1}{r}{\footnotesize\shortstack[r]{Privileged\\hard switch}} \\
\midrule
0 & \hphantom{+}0.0\,{\footnotesize\textpm0.4}\makebox[0.36em][l]{}\makebox[0.36em][l]{} & +9.8\,{\footnotesize\textpm2.3}\makebox[0.36em][l]{}\makebox[0.36em][l]{} & +36.7\,{\footnotesize\textpm3.3}\makebox[0.36em][l]{\kern-0.1em$^{*}$}\makebox[0.36em][l]{} &  & \hphantom{+}0.0\,{\footnotesize\textpm0.2}\makebox[0.36em][l]{}\makebox[0.36em][l]{} & +5.6\,{\footnotesize\textpm2.3}\makebox[0.36em][l]{}\makebox[0.36em][l]{} & +19.7\,{\footnotesize\textpm0.6}\makebox[0.36em][l]{\kern-0.1em$^{*}$}\makebox[0.36em][l]{}  \\
 & {\footnotesize[$-$0.5, 0.5]}\makebox[0.36em][l]{}\makebox[0.36em][l]{} & {\footnotesize[3.8, 16.0]}\makebox[0.36em][l]{}\makebox[0.36em][l]{} & {\footnotesize[28.6, 44.5]}\makebox[0.36em][l]{}\makebox[0.36em][l]{} &  & {\footnotesize[$-$0.2, 0.2]}\makebox[0.36em][l]{}\makebox[0.36em][l]{} & {\footnotesize[$-$0.6, 11.8]}\makebox[0.36em][l]{}\makebox[0.36em][l]{} & {\footnotesize[12.6, 26.5]}\makebox[0.36em][l]{}\makebox[0.36em][l]{}  \\[2pt]
1.0 & +0.5\,{\footnotesize\textpm0.2}\makebox[0.36em][l]{}\makebox[0.36em][l]{} & +10.3\,{\footnotesize\textpm2.1}\makebox[0.36em][l]{}\makebox[0.36em][l]{} & +45.0\,{\footnotesize\textpm3.2}\makebox[0.36em][l]{\kern-0.1em$^{*}$}\makebox[0.36em][l]{} &  & +0.1\,{\footnotesize\textpm0.3}\makebox[0.36em][l]{}\makebox[0.36em][l]{} & +5.3\,{\footnotesize\textpm1.5}\makebox[0.36em][l]{}\makebox[0.36em][l]{} & +30.9\,{\footnotesize\textpm2.7}\makebox[0.36em][l]{\kern-0.1em$^{*}$}\makebox[0.36em][l]{}  \\
 & {\footnotesize[$-$1.0, 2.0]}\makebox[0.36em][l]{}\makebox[0.36em][l]{} & {\footnotesize[4.9, 16.0]}\makebox[0.36em][l]{}\makebox[0.36em][l]{} & {\footnotesize[38.0, 51.8]}\makebox[0.36em][l]{}\makebox[0.36em][l]{} &  & {\footnotesize[$-$0.3, 0.6]}\makebox[0.36em][l]{}\makebox[0.36em][l]{} & {\footnotesize[0.2, 10.5]}\makebox[0.36em][l]{}\makebox[0.36em][l]{} & {\footnotesize[24.9, 36.8]}\makebox[0.36em][l]{}\makebox[0.36em][l]{}  \\[2pt]
1.5 & +0.8\,{\footnotesize\textpm0.1}\makebox[0.36em][l]{}\makebox[0.36em][l]{} & +13.5\,{\footnotesize\textpm1.6}\makebox[0.36em][l]{\kern-0.1em$^{*}$}\makebox[0.36em][l]{} & +42.2\,{\footnotesize\textpm1.1}\makebox[0.36em][l]{\kern-0.1em$^{*}$}\makebox[0.36em][l]{} &  & +0.9\,{\footnotesize\textpm0.6}\makebox[0.36em][l]{}\makebox[0.36em][l]{} & +10.0\,{\footnotesize\textpm1.3}\makebox[0.36em][l]{\kern-0.1em$^{*}$}\makebox[0.36em][l]{} & +31.7\,{\footnotesize\textpm1.2}\makebox[0.36em][l]{\kern-0.1em$^{*}$}\makebox[0.36em][l]{}  \\
 & {\footnotesize[$-$0.8, 2.6]}\makebox[0.36em][l]{}\makebox[0.36em][l]{} & {\footnotesize[8.3, 18.7]}\makebox[0.36em][l]{}\makebox[0.36em][l]{} & {\footnotesize[36.2, 48.0]}\makebox[0.36em][l]{}\makebox[0.36em][l]{} &  & {\footnotesize[$-$0.8, 2.7]}\makebox[0.36em][l]{}\makebox[0.36em][l]{} & {\footnotesize[5.7, 14.6]}\makebox[0.36em][l]{}\makebox[0.36em][l]{} & {\footnotesize[26.4, 37.0]}\makebox[0.36em][l]{}\makebox[0.36em][l]{}  \\[2pt]
2.0 & +4.2\,{\footnotesize\textpm2.3}\makebox[0.36em][l]{}\makebox[0.36em][l]{} & +17.8\,{\footnotesize\textpm3.6}\makebox[0.36em][l]{\kern-0.1em$^{*}$}\makebox[0.36em][l]{\kern-0.1em$^{\dagger}$} & +32.7\,{\footnotesize\textpm2.3}\makebox[0.36em][l]{\kern-0.1em$^{*}$}\makebox[0.36em][l]{\kern-0.1em$^{\dagger}$} &  & +3.1\,{\footnotesize\textpm0.4}\makebox[0.36em][l]{}\makebox[0.36em][l]{} & +12.5\,{\footnotesize\textpm1.0}\makebox[0.36em][l]{\kern-0.1em$^{*}$}\makebox[0.36em][l]{} & +21.4\,{\footnotesize\textpm2.2}\makebox[0.36em][l]{\kern-0.1em$^{*}$}\makebox[0.36em][l]{}  \\
 & {\footnotesize[1.7, 6.6]}\makebox[0.36em][l]{}\makebox[0.36em][l]{} & {\footnotesize[13.6, 22.1]}\makebox[0.36em][l]{}\makebox[0.36em][l]{} & {\footnotesize[28.1, 37.4]}\makebox[0.36em][l]{}\makebox[0.36em][l]{} &  & {\footnotesize[1.3, 4.9]}\makebox[0.36em][l]{}\makebox[0.36em][l]{} & {\footnotesize[8.4, 16.8]}\makebox[0.36em][l]{}\makebox[0.36em][l]{} & {\footnotesize[17.2, 25.7]}\makebox[0.36em][l]{}\makebox[0.36em][l]{}  \\[2pt]
2.5 & +6.8\,{\footnotesize\textpm0.8}\makebox[0.36em][l]{\kern-0.1em$^{*}$}\makebox[0.36em][l]{} & +15.8\,{\footnotesize\textpm1.8}\makebox[0.36em][l]{\kern-0.1em$^{*}$}\makebox[0.36em][l]{\kern-0.1em$^{\dagger}$} & +19.0\,{\footnotesize\textpm1.5}\makebox[0.36em][l]{\kern-0.1em$^{*}$}\makebox[0.36em][l]{\kern-0.1em$^{\dagger}$} &  & +6.3\,{\footnotesize\textpm0.2}\makebox[0.36em][l]{\kern-0.1em$^{*}$}\makebox[0.36em][l]{} & +15.2\,{\footnotesize\textpm0.6}\makebox[0.36em][l]{\kern-0.1em$^{*}$}\makebox[0.36em][l]{} & +15.6\,{\footnotesize\textpm0.7}\makebox[0.36em][l]{\kern-0.1em$^{*}$}\makebox[0.36em][l]{}  \\
 & {\footnotesize[4.2, 9.6]}\makebox[0.36em][l]{}\makebox[0.36em][l]{} & {\footnotesize[11.5, 20.4]}\makebox[0.36em][l]{}\makebox[0.36em][l]{} & {\footnotesize[14.8, 23.5]}\makebox[0.36em][l]{}\makebox[0.36em][l]{} &  & {\footnotesize[3.8, 8.9]}\makebox[0.36em][l]{}\makebox[0.36em][l]{} & {\footnotesize[11.1, 19.6]}\makebox[0.36em][l]{}\makebox[0.36em][l]{} & {\footnotesize[11.5, 20.0]}\makebox[0.36em][l]{}\makebox[0.36em][l]{}  \\[2pt]
3.0 & +5.2\,{\footnotesize\textpm0.6}\makebox[0.36em][l]{\kern-0.1em$^{*}$}\makebox[0.36em][l]{} & +9.1\,{\footnotesize\textpm0.8}\makebox[0.36em][l]{\kern-0.1em$^{*}$}\makebox[0.36em][l]{} & +9.4\,{\footnotesize\textpm0.9}\makebox[0.36em][l]{\kern-0.1em$^{*}$}\makebox[0.36em][l]{} &  & +5.6\,{\footnotesize\textpm0.8}\makebox[0.36em][l]{\kern-0.1em$^{*}$}\makebox[0.36em][l]{} & +7.7\,{\footnotesize\textpm1.0}\makebox[0.36em][l]{\kern-0.1em$^{*}$}\makebox[0.36em][l]{} & +8.1\,{\footnotesize\textpm1.0}\makebox[0.36em][l]{\kern-0.1em$^{*}$}\makebox[0.36em][l]{}  \\
 & {\footnotesize[3.1, 7.4]}\makebox[0.36em][l]{}\makebox[0.36em][l]{} & {\footnotesize[5.9, 12.6]}\makebox[0.36em][l]{}\makebox[0.36em][l]{} & {\footnotesize[6.1, 12.9]}\makebox[0.36em][l]{}\makebox[0.36em][l]{} &  & {\footnotesize[3.5, 7.8]}\makebox[0.36em][l]{}\makebox[0.36em][l]{} & {\footnotesize[5.1, 10.6]}\makebox[0.36em][l]{}\makebox[0.36em][l]{} & {\footnotesize[5.4, 11.1]}\makebox[0.36em][l]{}\makebox[0.36em][l]{}  \\
\bottomrule
\end{tabularx}
\par\vspace{4pt}
\parbox{\textwidth}{\footnotesize
Shading marks MATCHA. Rewinds $\leq$\,1\,s: MATCHA with rewinds capped at 1\,s at test time;
No rewind: the separately trained no-rewind scheduler. Every cell counts the same 512 episodes,
including failures before the push. The 2.0 and 2.5\,m/s rows are the runs of
Tables~\ref{tab:push} and~\ref{tab:tt_push}. Values are means $\pm$ sample standard deviations over three evaluation seeds (the original run and two re-runs with new start perturbations and noise seeds). Differences are means $\pm$ standard deviations of the per-seed paired differences; $^{*}$: $p<0.001$ in the exact paired test in each of the three seeds. 95\% intervals resample reference chains with their episodes from all three seeds.
$^{\dagger}$: the original IsaacSim run used L4 GPUs or is compared with such a run; all other IsaacSim runs used L40S GPUs.}
\end{table}

We extended the original before-stairs set of Table~\ref{tab:push} to pushes of 0, 1.0, 1.5,
2.0, 2.5, and 3.0\,m/s (Table~\ref{tab:push_sweep}, Fig.~\ref{fig:push_sweep}). The set
consists of the 512 Stairs-set episodes with a stair ascent, and every magnitude uses the
same push times and directions: backward along the reference path, or against the reference
heading where the reference is nearly stationary. The 95\% intervals of paired differences
resample the 128 reference chains of the set, each with its episodes from all three seeds. At 0\,m/s, the push is applied with zero
velocity but still rewrites the robot's root state in the simulator.

\subsection{Matched-Seed Comparison}
\label{app:push_seeds}
\begin{figure}[htbp]
\centering
\includegraphics[width=0.98\textwidth]{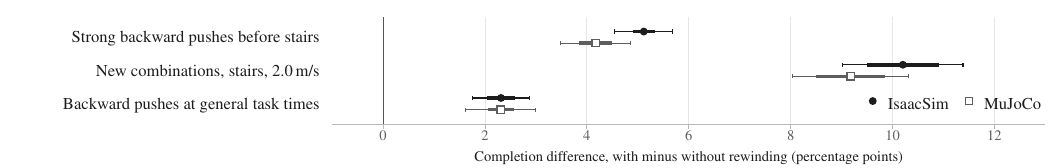}
\caption{Matched-seed comparison of rewinding. Points show the mean
completion difference over six matched training-seed pairs and three
evaluation seeds; thin error bars show one standard error across the
training-seed pairs, and thick bars $\pm$ one sample standard deviation over the evaluation seeds. The original IsaacSim evaluation used L4 GPUs and
the re-runs L40S GPUs.}
\label{fig:rewind_paired}
\end{figure}

We trained six seed pairs. Each pair consists of two schedulers trained from scratch with
the same seed, one with and one without
rewinding. Neither is trained on the push episodes of online collection
(Appendix~\ref{app:collection}); both train on the branched rollouts, whose handover-matrix
sources include pushes of 0.1--0.6\,m/s and backward drags of 0.3--1.0\,m/s
(Appendix~\ref{app:branched}). The set of strong backward pushes before stairs
pools five settings: velocity impulses of 2.0, 2.5, and 3.0\,m/s on the 512 Stairs-set
episodes with a stair ascent (Appendix~\ref{app:push_sweep}), and two mixed pose and velocity
disturbances, one on these episodes and one on the 512 episodes with a stair ascent in a
second Stairs set of 160 chains, built by the same rules from held-out clips only. Each mixed push is, with equal probability, a backward pose shift of
0.6--1.0\,m or a backward velocity impulse of 1.5--2.5\,m/s. On this set, the mean gains from
rewinding are $5.12\pm0.57$ points in IsaacSim and $4.17\pm0.69$ in MuJoCo; the scheduler with
rewinding completes more of these episodes for every seed pair in both simulators. Backward
pushes at general task times apply one or two velocity impulses of 1.5--2.5\,m/s per
episode, within $45^\circ$ of backward, at uniformly random times from 2\,s after the start
to 2\,s before the end. They are applied to five sets: the two long-task collections, the Box
set, the Stairs set, and the second Stairs set; here the gains are $2.32\pm0.56$ and $2.31\pm0.69$ points. Figure~\ref{fig:rewind_paired}
plots both push results together with 2.0\,m/s pushes before stairs on the new combinations;
each of these paired seed differences averages three evaluation seeds. The thin error bars and
the $\pm$ values of this comparison are one standard error across the six paired seed
differences.

In this comparison, dance pushes, evaluated in the original run, are scored with a stricter endpoint that also fails a rollout when the pelvis stays more than 0.5\,m from the reference pelvis at the executed frame for more than one second. Under this endpoint, rewinding gains $6.08\pm1.43$ points on the original dance set and $8.01\pm1.91$ on the new combinations, in IsaacSim. The
corresponding whole-task differences are $7.24\pm2.96$ and $7.25\pm4.02$ points.

  \section{Hardware Protocol and Demonstrations}
\label{app:hardware}

\subsection{Platform and State Estimation}
All hardware runs execute online on a real 29-joint Unitree G1. The staircase has three risers of
approximately 20\,cm with 26\,cm treads and ends at a 60\,cm platform; the box is a 30\,cm
cube weighing 1\,kg. The robot perceives neither the box, which is placed at prescribed
locations, nor the door of Fig.~\ref{fig:teaser}(b) and~(d), which a person opens in~(b).

Super Odometry~\citep{zhao2021superodometry} estimates horizontal position and yaw at
approximately 10\,Hz from the Livox Mid-360 LiDAR and inertial measurements; roll and pitch
come from the IMU. Pelvis height is the forward-kinematics height above the lower foot plus
the initial floor height on flat ground or, with the staircase or the platform, the height
of the step under the reference feet at the executed frame $p_t$ (Sec.~\ref{sec:scheduler})
once both have stayed on one level for 0.4\,s; between levels, the runtime uses the
odometry height. Motion capture registers the reference to fixed staircase landmarks before
execution, with predicted and measured step edges agreeing within 5\,cm horizontally and
2\,cm vertically, and is not used during execution.

\subsection{Runtime Settings and Safety Guards}
The trackers use the adapters of Appendix~\ref{app:adapters}, except that GAC's gait period
is shortened to 0.8\,s, the origin of GAC's ground-heading frame lies on the support surface
below the pelvis, and the joint-velocity observations of GAC's
waist and arms and of the SceneBot and \mbox{HERO-S} waists are averaged over two control steps.
SceneBot holds the measured standing pose before execution and the final pose after the
reference ends; at the start, flat-ground runs align the reference's horizontal position and
heading to the held pose, and runs with the staircase or the platform keep the registration.
Optional handover smoothing interpolates joint targets and PD gains over 25 control steps
(0.5\,s) with coefficient $\alpha(s)=10s^3-15s^4+6s^5$ of normalized progress $s$, from the
previous tracker on its previous reference after a handover or from the previous targets and
gains after a rewind. Only Fig.~\ref{fig:teaser}(c) and~(d) and a separate MATCHA run on the
stairs-down-to-box reference (Appendix~\ref{app:hardware_demos}) use it.

The robot operates with a gantry, joint torque limits, and an operator emergency stop.
Runtime guards stop a run when the pelvis height falls below 0.22\,m or, with the staircase
or the platform, the pelvis is more than 0.4\,m below the reference pelvis; when the pelvis
tilt exceeds $\max(60^\circ,\theta_{\mathrm{ref}}+25^\circ)$, with $\theta_{\mathrm{ref}}$
the largest reference pelvis tilt within $\pm0.5$\,s, or exceeds the reference tilt by more
than $30^\circ$ within 1\,s after a handover; when the pelvis is more than 1.5\,m from the
reference, or a handover to \mbox{HERO-S} would start more than 0.5\,m from it horizontally; after
six handovers within five seconds or rewinds on two consecutive decisions; and on excessive
scheduler latency or joint speed.

\subsection{Quantitative Comparison}
\begin{table}[htbp]
\centering
\caption{Online runs on the Unitree G1 per reference: successes out of three runs.}
\label{tab:hardware_refs}
\comparisonstyle
\begin{tabular}{@{}lrcc@{}}
\toprule
Reference & Length (s) & MATCHA & Privileged hard switch \\
\midrule
Walk, stairs up & 8.0 & 3/3 & 0/3 \\
Walk backward, tabletop hand motion & 9.2 & 3/3 & 2/3 \\
Walk, tabletop hand motion & 9.7 & 3/3 & 2/3 \\
Tabletop hand motion, walk & 10.0 & 3/3 & 3/3 \\
Wave, walk, stairs up & 11.7 & 2/3 & 0/3 \\
Stairs down, walk, tabletop hand motion & 12.3 & 3/3 & 3/3 \\
Tabletop hand motion, walk, stairs up & 12.9 & 3/3 & 0/3 \\
Stairs down, lift and replace a box & 17.7 & 3/3 & 1/3 \\
Stairs down, lift and replace a pail & 23.2 & 2/3 & 0/3 \\
Greeting, carry a box 0.8\,m & 26.3 & 3/3 & 3/3 \\
\midrule
Total & & 28/30 & 14/30 \\
\bottomrule
\end{tabular}
\end{table}

We run ten short references (Table~\ref{tab:hardware_refs}), each three times
online with MATCHA and three times with the privileged hard switch
of Appendix~\ref{app:hardswitch}, which hands over at the annotated
boundaries to the trackers of Table~\ref{tab:capability} and never
rewinds. Both use one-hot weights, no handover smoothing, and the same
starts and guards. A run fails if the robot falls or if its tracking error
or the object error exceeds 0.5\,m; otherwise it succeeds when it completes
its reference. MATCHA completes 28 of 30 online runs and the privileged
hard switch 14 (95\% Wilson intervals 79--98\% and 30--64\%;
Table~\ref{tab:hardware_runs}).

\subsection{Additional Demonstrations and References}
\label{app:hardware_demos}
The runs of Fig.~\ref{fig:teaser}, the objective-change and hold-back demonstrations, and
the smoothed stairs-down-to-box run are separate from the repeated comparison above. Every
MATCHA run except
Fig.~\ref{fig:teaser}(d) uses the final network of the simulation tables.
The LLM agent supplies the weights of Fig.~\ref{fig:teaser}(a)--(c) with
an earlier prompt than that of Table~\ref{tab:planner}
(Appendix~\ref{app:weight_source}). Other MATCHA runs use one-hot
weights unless their weights are explicitly varied
(Fig.~\ref{fig:hardware_weights}, Sec.~\ref{sec:hardware}). The
objective-change demonstration runs each request twice.

The stairs-down-to-box reference is a sequence validated in simulation without its final
5.5\,s of backward walking. In the smoothed run, MATCHA lifts and places the box and
finishes the reference. Other references join library clips,
adapt motion-capture sequences to the G1, or
take staircase trajectories from simulated rollouts of a separate stair-climbing policy.
Each reference of Fig.~\ref{fig:teaser}(b)--(d) is a single motion-capture recording of
the whole task adapted to the G1. The
walk--hand reference of Fig.~\ref{fig:hardware_weights} joins a library walking clip with a
hand motion obtained by inverse kinematics from a GAC training wrist command.

\subsection{Hold-Back Demonstration}
\label{app:holdback}
We compare two runs of MATCHA, with rewinding enabled or
disabled. A person restrains the robot from behind during the first 2\,s
of a dance-to-walk reference. Both runs disable the two distance guards:
the 1.5\,m reference-distance limit and the 0.5\,m horizontal-distance
limit before a handover to \mbox{HERO-S}.

With rewinding, the reference moves back by about 1.5\,s at 2.0\,s,
reducing the horizontal lag from 51.6 to 10.9\,cm.
Lag builds up again under SONIC; the robot reaches the handover to \mbox{HERO-S}
51.3\,cm behind and completes the reference. With rewinding disabled, it reaches the
same handover 130\,cm behind and the post-handover tilt guard stops the run.

\subsection{Measurement}
Hardware errors compare the robot with the reference at the executed frame until any fault,
using odometry for the pelvis and odometry with forward kinematics for the wrists. In the dance of Sec.~\ref{sec:hardware}, Posture/Wrist weights of $(1,0)$, $(0.5,0.5)$, and $(0,1)$ reduce SONIC's time in control from 4.0\,s to 3.0\,s to zero and the world-frame wrist position error from 8.35\,cm to 6.98\,cm to 5.93\,cm; the joint-angle error is 0.152\,rad under Posture and 0.145\,rad under Wrist.

\fi
\end{document}